\documentclass[twoside,11pt]{article}

\usepackage{amsmath,amsthm}
\let\manuscriptproof\proof
\let\endmanuscriptproof\endproof
\usepackage[preprint]{jmlr2e}
\let\proof\manuscriptproof
\let\endproof\endmanuscriptproof

\usepackage{nicematrix}
\usepackage{microtype,mathtools}
\usepackage{mathrsfs,dsfont}
\usepackage{xcolor,subcaption,dirtytalk,booktabs}
\usepackage[capitalize]{cleveref}

\theoremstyle{definition}

\newtheorem{assumption}{Assumption}

\makeatletter
\@for\letter:=a,b,c,d,e,g,h,i,j,k,l,m,n,o,p,q,r,s,t,u,v,w,x,y,z\do{%
  \expandafter\edef\csname b\letter\endcsname{\noexpand\mathbf{\letter}}%
}
\@for\letter:=A,B,C,D,E,F,G,H,I,J,K,L,M,N,O,P,Q,R,S,T,U,V,W,X,Y,Z\do{%
  \expandafter\edef\csname b\letter\endcsname{\noexpand\mathbf{\letter}}%
}
\@for\greek:=alpha,beta,gamma,delta,epsilon,varepsilon,zeta,theta,iota,kappa,lambda,mu,nu,xi,pi,rho,sigma,tau,upsilon,phi,chi,psi,omega\do{%
  \expandafter\edef\csname b\greek\endcsname{\noexpand\boldsymbol{\csname\greek\endcsname}}%
}
\@for\Greek:=Gamma,Delta,Theta,Lambda,Xi,Pi,Sigma,Upsilon,Phi,Psi,Omega\do{%
  \expandafter\edef\csname b\Greek\endcsname{\noexpand\boldsymbol{\csname\Greek\endcsname}}%
}
\@for\letter:=A,B,C,D,E,F,G,H,I,J,K,L,M,N,O,P,Q,R,S,T,U,V,W,X,Y,Z\do{%
  \expandafter\edef\csname m\letter\endcsname{\noexpand\mathcal{\letter}}%
}
\@for\letter:=B,E,N,R\do{%
  \expandafter\edef\csname\letter\endcsname{\noexpand\mathbb{\letter}}%
}
\makeatother

\newcommand{\rmd}{\mathrm{d}} %d for derivative in integrals

\newcommand{\mGP}{\mathcal{GP}} %Gaussian Process

\newcommand{\wbw}{\mathbf{w}}%\mathbbm{w}}

\newcommand{\YbY}{\mathbf{y}}

\newcommand{\mynegspace}{\hspace{-0.12em}}
\newcommand{\lvvvert}{\rvert\mynegspace\rvert\mynegspace\rvert}
\newcommand{\rvvvert}{\rvert\mynegspace\rvert\mynegspace\rvert}

\newcommand{\domain}{\mathcal{X}}

\newcommand{\equalizvect}{{\mE(n_0,n_1)}}

\newcommand{\Span}{\operatorname{Span}}

\newcommand{\disc}{\mD}
\newcommand{\hausdorff}[1]{\overrightarrow{#1}}
\newcommand{\mmd}{{\operatorname{MMD}}}

\newcommand{\wass}{{\mW}}
\newcommand{\ot}{\mathrm{OT}_{C,\varepsilon}}
\newcommand{\Sink}{\mathrm{S}_{C,\varepsilon}}
\newcommand{\KL}{\mathrm{KL}}
\newcommand{\cover}[1]{N\pat{#1}}
\newcommand{\brcover}[1]{N_{[]}\pat{#1}}

\newcommand{\ntest}{n_{\text{test}}}
\newcommand{\MSE}{\operatorname{MSE}}
\newcommand{\KS}{\operatorname{KS}}
\newcommand{\disp}{\operatorname{Disp}}

\newcommand{\norm}[1]{\left\lVert #1 \right\rVert}
\newcommand{\mnorm}[1]{\lvvvert #1 \rvvvert}
\newcommand{\scalar}[2]{\left\langle #1, #2 \right\rangle}

\newcommand{\conv}[2]{\xrightarrow[#1]{#2}}
\newcommand{\convas}[1]{\conv{#1}{\mathrm{a.s.}}}
\newcommand{\emP}[1]{\widehat{\mathbb{P}}_{#1}}
\newcommand{\Bi}{\mathrm{Bin}}

\newcommand{\GP}{W}
\newcommand{\cGP}{\widehat{\GP}_{\solset}}
\newcommand\independent{\protect\mathpalette{\protect\independenT}{\perp}}
\def\independenT#1#2{\mathrel{\rlap{$#1#2$}\mkern2mu{#1#2}}}

\newcommand{\solset}{\mathfrak{F}^{\delta}}

\newcommand{\modSol}{\mW^\star_\bt}

\newcommand{\pred}{\widehat{f}}

\newcommand{\predw}{{\widehat{\wbw}}}

\newcommand{\kernel}{K}

\newcommand{\krnl}{\kappa}

\newcommand{\RKHS}{{\mH_{\kernel}}}
\newcommand{\hilb}{\mH}

\DeclareMathOperator{\Prob}{\mathds{P}}
\DeclareMathOperator{\Esp}{\mathbb{E}}
\DeclareMathOperator{\var}{Var}

\DeclareMathOperator{\diag}{Diag}

\DeclareMathOperator{\supp}{supp}
\DeclareMathOperator{\Ind}{\mathds{1}}  % indicatrice
\DeclareMathOperator{\Lchi}{\text{\large{$\chi$}}} % indicator function
\DeclareMathOperator{\Ones}{\mathbf{1}} % One vector
\DeclareMathOperator*{\argmax}{arg\, \max}
\DeclareMathOperator*{\argmin}{arg\, \min}

\newcommand{\pat}[1]{\left( #1 \right)}
\newcommand{\bigpat}[1]{\bigl( #1 \bigr)}

\newcommand{\cro}[1]{\left[ #1 \right]}

\newcommand{\acc}[1]{\left\{ #1 \right\}}

\newcommand{\dua}[1]{\left< #1 \right>}

\newcommand{\abs}[1]{\left| #1 \right|}

\newcommand{\nor}[2]{\left\| {#1} \right\|_{#2}}

\newcommand{\varnor}[2]{\| {#1} \|_{#2}}

\DeclarePairedDelimiterX{\inner}[2]{\langle}{\rangle}{#1, #2}

\newif\ifrem
\remtrue  % Remarques supplémentaires
\newif\ifsuppcalc
\ShortHeadings{Gaussian Process Regression with Fairness Objectives}{Deronzier, De Lara, Bachoc, and Odin}
\firstpageno{1}

\begin{document}

\title{Gaussian Process Regression with Fairness Objectives}
\author{\name Mathis Deronzier {\normalfont\small (corresponding author)} \email mathis.deronzier@gmail.com\\
  \addr Departamento de Estadística, Universidad de Valladolid
  \AND
  \name Lucas De Lara \email delara.l@chu-toulouse.fr\\
  \addr Laboratoire de Virologie, Centre Hospitalier Universitaire de Toulouse
  \AND
  \name Fran\c{c}ois Bachoc \email francois.bachoc@univ-lille.fr\\
  \addr Laboratoire Paul Painlevé, Université de Lille\\
  Institut universitaire de France (IUF)
  \AND
  \name Elie Odin \email elie.odin@ens-rennes.fr\\
  \addr Institut de Mathématiques de Toulouse, Université de Toulouse}

\maketitle
\thispagestyle{empty}

\begin{abstract}
Algorithmic fairness has become an ethical and legal concern for artificial intelligence systems. However, while Gaussian processes underpin transparent machine-learning methods with critical applications, the literature has little studied fair Gaussian-process regression. This article contributes to bridging this gap by introducing a Gaussian-process framework that allows to intelligibly control for three objectives: accuracy, statistical parity, and no disparate treatment. Concretely, we impose statistical parity as a constraint through conditioning a Gaussian process and control for no disparate treatment via the kernel function. We develop an original Gaussian-process regression framework that handles the nonconvexity of statistical parity and propose an hyperparameter-tuning approach that takes into account the corrective nature of fairness constraints. These methods crucially differ from standard approaches in constrained GPs, tailored to convex and informative constraints (e.g., monotonicity). Regarding theory, we establish a kernel-regression equivalence with our framework, from which we derive guarantees on fairness control and statistical consistency. Regarding practice, we showcase against benchmarks the ability of our estimator to achieve competitive trade-offs between accuracy and fairness. All in all, this work provides a theoretically grounded and computationally efficient approach to fair learning with Bayesian principles that lays the foundations for new methodologies in constrained GPs.
\end{abstract}


\section{Introduction}

\subsection{Motivations}

The spread of artificial-intelligence (AI) systems has raised major concerns regarding their replication of discriminatory biases from data, as notably illustrated by IBM's facial recognition tech or Amazon's recruitment tool.\footnote{\url{https://www.bbc.com/news/technology-52978191}} \footnote{\url{https://www.bbc.com/news/technology-45809919}} This risk led to the development of \emph{algorithmic fairness}: a field of research that defines metrics of non-discrimination with respect to predetermined \emph{protected attributes} (like sex or race) and proposes methods to learn models from data while avoiding or limiting biases. The fairness literature also serves as a crucial basis for the legal regulation of AI-based products, such as the European AI Act.\footnote{\url{https://artificialintelligenceact.eu/fr/}} This highlights an ethical and legal need to design machine-learning algorithms that comply with fairness requirements.

Within the landscape of machine learning, Gaussian processes (GPs) occupy a distinctive position. Classical supervised-learning methods (like neural networks) are parametric: they restrict the model class, and then infer the (typically many) parameters of the models from training data to make point predictions on any new observations. In contrast, Gaussian process regression is a non-parametric Bayesian method: practitioners intelligibly specify a prior probability distribution over every possible regression function via the sole choice of a kernel (covariance) function, which allows them to make new probabilistic predictions directly from training data. This approach provides several appreciated features. 
First, it enables one to make transparent design choices. In particular, one can select freely a smoothness parameter to control the smoothness of the sample-paths of the GP \citep{adler1990IntroductionContinuity,stein1999interpolation,bevilacqua2019estimation,emery2025towards}. Furthermore, one can select correlation length parameters, that drive the variably across the input coordinates \citep{seeger1999bayesian,paananen2019variable,salem2019gaussian}. 
Second, by being a Bayesian probabilistic model,  a GP naturally provides a natural intrinsic uncertainty quantification from the law of its posterior distribution, while for non-Bayesian general machine learning procedures this is a source of important ongoing work, with remaining challenges as of now \citep{barber2023conformal,gupta2022nested,tibshirani2019conformal}.
Beyond confidence intervals, the full posterior distribution of GPs makes it possible to design advanced sequential strategies for optimally selecting the observation locations, in a goal-oriented way \citep{bull2011convergence,bachoc2020gaussian,garnett2023bayesian}. All the above makes GPs popular in applications where transparency and uncertainty evaluation is crucial, notably in clinical decision making \citep{liu2013modeling}. However, despite this popularity, the machine-learning literature has little studied the design of fair GPs. As such, ethical and legal requirements urge to bridge the gap between fairness and GP regression: this is precisely the aim of this article. 

More precisely, we focus on two popular and legally grounded fairness criteria:\footnote{\url{https://www.archives.gov/milestone-documents/civil-rights-act}} \emph{statistical parity} (also known as \emph{demographic parity} or \emph{no disparate impact}) and \emph{no disparate treatment}. The former demands the predictions to be independent (in the probabilistic sense) of given protected attributes. The latter requires the predictions to ignore the protected attributes, ensuring that two individuals sharing the same features but belonging to distinct protected groups receive the same treatment. Methodologies for regression and classification under statistical-parity constraints or penalties abound. They can be roughly divided into three categories: \emph{pre-processing} (removing the bias from the training set) \citep{gordaliza2019obtaining,celis2020data,plevcko2020fair}, \emph{in-processing} (adapting the learning algorithm to learn an unbiased model from biased data) \citep{zafar2017fairness}, and \emph{post-processing} (correcting the model's outputs to make them fair) \citep{lohia2019bias}.
For regression, the literature has even precisely characterized the solution to the trade-off between mean-square-error minimization and statistical parity \citep{legouic2020ProjectionFairness,chzhen2020FairRegression,chzhen2022MinimaxFramework}. Imposing no disparate treatment is straightforward: it suffices to exclude the protected attributes from the model's inputs (which justifies the alias \emph{fairness through unawareness}). Notoriously, unaware models achieve poorer trade-offs between accuracy and statistical parity than aware ones \citep{lipton2018does, divol2024DemographicParity, lince2026geometryrelaxedfairregression}. Furthermore, unaware models remain necessary when the law precludes using protected attributes as inputs.

Critically, most of these works are not tailored to GPs. Additionally, disparate treatment is generally treated as a binary condition (aware versus unaware), while relaxing the constraint could offer more flexibility. To address these issues, we propose a GP regression framework that allows controlling the deviations from statistical parity and no disparate treatment via separated parameters. First, following the literature on constrained GPs, we condition the posterior distribution to lie below a predetermined statistical-parity threshold, which lead us to develop an original approach handling non-convex constraints. Second, we show how the choice of the kernel function parametrizes the level of disparate treatment. All in all, this furnishes a transparent design procedure to build accurate models that comply with crucial fairness requirements.

%even though the target doesn't necessarily meet this condition

%One of the main objective of algorithmic fairness consists in learning predictive models that are almost free of discriminatory biases against predetermined protected attributes (like race or sex). This field of research has become prominent over the last few years due to the ethical concerns raised by some artificial-intelligence systems (for instance ) and the implementation of legal constraints such as the European AI Act.

\subsection{Related work}

To clarify our contribution, we briefly review existing work on fair GPs, fair kernel methods, and constrained GPs. 

\subsubsection{Fair GP regression and fair kernel methods}

In general, the main challenge raised by statistical parity lies in the fact that independence is not a linear constraint on the regression function. In GP-regression, some researchers have tackled this issue by adopting a relaxed criterion called \emph{statistical parity in expectation}, requiring the mean of the predictions to be independent of the protected attribute. One can then condition GPs on the criterion using linear integration constraints \citep{fitzsimons2019GeneralFrameworkFair}.

Up to our knowledge, the literature has followed two approaches to address statistical parity in kernel-based regression without relaxation. The first one consists in learning a kernel function that removes biases from its inputs \citep{tan2020LearningFair}: a strategy that more generally belongs to \emph{fair representation learning}. The second one in~\citet{perez-suay2017FairKernel}, consists in considering regression in a reproducing kernel Hilbert spaces (RKHS) and penalizing for fairness via the Hilbert–Schmidt Independence Criterion (HSIC) \citep{gretton2005MeasuringStatistical}. Note that choosing a linear kernel in the HSIC promotes statistical parity in expectation  \citep{li2019KernelDependenceRegularizers}. Interestingly, both approaches amount to correcting the covariance kernel of the prior.

Our method shares similarities with these kernel methods in the sense that it deals with non-relaxed statistical parity and corresponds to a regularized RKHS regression problem, although with a different statistical-parity metric than HSIC. It differs by formalizing the problem as a constrained-GP regression instance, where we construct of a posterior GP conditioned on the nonconvex statistical-parity constraint. As such, our approach crucially provides a Bayesian interpretation to fair kernel regression, which notably serves to guide hyperparameter optimization. Additionally, we similarly design the kernel to integrate fairness, but to control for disparate treatment rather than statistical parity. 

\subsubsection{Constrained GPs}

The GP literature has typically addressed different types of constraints than fairness ones. The most standard constraint is monotonicity \citep{DaVeiga2012GPineqconst,maatouk2017GaussianProcess,lopez2018finite,DaVeiga2020GPineqconst,bachoc2022SequentialConstruction,deronzier2025BlockAdditiveGaussian}, which serves in fields such as nuclear safety \citep{lopez2018finite}, geostatistics~\citep{maatouk2017GaussianProcess}, forestry sciences~\citep{LopezLopera2019GPCox}, econometrics~\citep{Cousin2016KrigingFinancial}, coastal flooding~\citep{LopezLopera2019lineqGPNoise,deronzier2025BlockAdditiveGaussian}, and nuclear physics~\citep{Zhou2019ProtonConstrGPs}. Other common constraints, also discussed in the previous references, are boundedness and monotonicity. These constraints are linear with respect to the functions modeled by GPs, which enables to benefit from specific optimization tools (quadratic optimization under linear constraints as in \citet{maatouk2017GaussianProcess}) and Monte Carlo procedures (Gaussian vectors truncated to polyhedra \citep{lopez2018finite}).

The statistical-parity constraint we consider falls outside the constrained GP frameworks cited above for two reasons. First, it works as a ground-truth correction: it is generally not satisfied by the observed data. Consequently, the standard approach of fitting GP hyperparameters to the data and subsequently making constrained predictions is not directly applicable: hyperparameter estimation must itself account for the fairness constraint. Second, this statistical-parity constraint is generally nonconvex, which renders the posterior mean function inappropriate as a fairness constrained regression function. In this paper, we develop strategies to account for these crucial distinctions.

\subsection{Contributions and outline of the paper}

We develop a GP regression framework under a statistical-parity constraint and including a natural control of disparate treatment through kernel design. This led us to propose original techniques, compared to standard GP-constrained frameworks, taking into account the empirical and nonconvex nature of the constraint when choosing hyperparemeters and constructing coherent regression functions. Regarding theory, we characterize our fair regression functions through constrained and penalized optimizations in an RKHS, extending classical \emph{Kimeldorf--Wahba correspondences} to the statistical-parity constraint. This notably furnishes a Bayesian interpretation of fair kernel regression, addressing a question that was left open by \citet{perez-suay2017FairKernel} and that received a first answer in the context of statistical parity in expectation~\citep{li2019KernelDependenceRegularizers}. We emphasize that the interest of this interpretation is not merely conceptual as it guides hyperparameter optimization. Building on this interpretation, we address hyperparameter estimation in constrained GPs by estimating the noise variance through conditional marginal likelihood maximization under a suitably chosen prior. For this noise variance estimator, we establish new consistency results complementing the work of~\cite{bachoc2019maxLikeli}. Additionally, this RKHS characterization allows us to establish the statistical consistency of the penalized estimators and to quantify the effects of the fairness penalty and kernel correlation on the two fairness objectives. Regarding practice, we propose an implementation of our methodology and we carry out a series of numerical experiments on synthetic and real datasets. Benchmarks against standard fair-regression techniques highlight the ability of our estimators to achieve competitive trade-off between accuracy, statistical parity and no disparate treatment. The code can be found at \url{https://github.com/MathisDeronzier/Fair-Gaussian-Predictors}. All in all, this provides a theoretically grounded and numerically efficient approach to fair regression with Bayesian principles. 

The rest of the paper is organized as follows.
\begin{itemize}
\item Section~\ref{sec:fGP:prelim} introduces the notation, the fairness criteria, and the background on GP regression and RKHSs.
\item Section~\ref{sec:fairGP} presents our design of fairness-constrained GPs that fit a training set while meeting (approximate) statistical parity, and explains how to control disparate treatment via the choice of the kernel function. It also discusses noise variance estimation and uncertainty quantification.
\item Section~\ref{sec:MAP:predictor} details how to construct a fair MAP regression from a fairness-constrained Gaussian process, by solving constrained or penalized minimization problems. 
\item Section~\ref{sec:control:fair:objective} shows the RKHS correspondence of the penalized minimization problem, and on this basis establishes theoretical guarantees on the control of the fairness objectives (statistical parity and no disparate treatment).
\item Section~\ref{sec:asymptotic:analysis} focuses on statistical guarantees, providing asymptotic consistency results of our MAP regression functions and of the constrained likelihood estimator of the variance. 
\item Section~\ref{sec:Numeric} showcases the performances of our regression functions on classical benchmarks.
\item Section~\ref{sec:conclusion3} summarizes the contributions and discusses open questions.
\end{itemize}
All the proofs are deferred to the appendix, as well as uncertainty-quantification experiments on synthetic data and supplementary figures.

\section{Preliminaries}\label{sec:fGP:prelim}

This section introduces the necessary background on fairness and GPs.

\subsection{Notation and definitions}

Let $(\Omega,\mA,\Prob)$ be an abstract probability space and $\mZ$ be a Polish space with its Borel $\sigma$-algebra $\mB(\mZ)$. We write $\mC(\mZ)$ for the set of continuous functions on $\mZ$.
The set of Borel probability measures on $\mZ$ is denoted by $\mP(\mZ)$, and for any random variable $Z:\Omega \to \mZ$ we write $\mL(Z)$ for its law (which belongs to $\mP(\mZ)$). When $Z : \Omega \to \R^d$ is a random vector such that $\mL(Z)$ is absolutely continuous with respect to the Lebesgue measure on $\R^d$, it admits a density function referred to as $\varphi_{Z}$.
We employ bold letters to write $n$-tuples of $\mZ$, like $\bz := (z_i)^n_{i=1} \in \mZ^n$. 
%Given two strictly positive integers $n_0$ and $n_1$, let $\bz^0$ and $\bz^1$ be two elements of $\mZ^{n_0}$ and $\mZ^{n_1}$. 
For any function $f:\mZ \to \R$ and kernel $K:\mZ\times\mZ \to \R$, we use the vectorial notation $f(\bz) := \pat{f(z_{i})}_{i} \in \R^{n\times 1}$ and matrix notation $K(\bz,\bz) := \pat{K(z_i,z_j)}_{i,j} \in \R^{n\times n}$. We say that $K$ is (strictly) positive definite when $K(\bz,\bz)$ is a (strictly) positive definite matrix for every $\bz \in \mZ^n$, with two by two distinct elements, $n\in \N^*$.
For any strictly positive definite matrix $\bSigma \in \R^{n\times n}$, the induced scalar product $\scalar{\cdot}{\cdot}_{\bSigma}$ is defined by $\scalar{\bx}{\bx'}_{\bSigma} := \bx^\top \bSigma \bx'$, where $\bx, \bx' \in \R^n \times \R^n$, and $\norm{\cdot}_{\bSigma}$ is the associated norm. We write $\bI_n$ for the identity matrix of $\R^{n \times n}$.
We extend any point distance $d:\mZ \times \mZ\to \R$ on sets $U,S \subset \mZ$ through the directional Haussdorff distance $\hausdorff{d}(U,S)= \sup_{u\in U} \inf_{s\in S} d(u,s)$ (note that it is not symmetric) and write $d(U,S):= \max(\hausdorff{d}(U,S),\hausdorff{d}(S,U))$ for the symmetrized Haussdorff distance. 
For any integer $r>0$, we employ $[r]$ as a shorthand for the set $\{1,\dots,r\}$. For a $r$-tuple $\bz \in \mZ^r$ and a subset $I \subset [r]$, the notation $\bz_I \in \mZ^{|I|}$ corresponds to the subtuple obtained by removing the elements of $\bz$ whose indices are not in $I$. 
For any sample size $n >0$ and observations $\bz \in \mZ^n$, we denote by $\emP{\bz} \in \mP(\mZ)$ the discrete measure $\emP{\bz} = \tfrac{1}{n}(\delta_{z_1}+\cdots +\delta_{z_n})$ where $\delta_{z_i}$ is the Dirac measure at $z_i$. When the $z_i$'s are $n$ independent identically distributed (i.i.d.) random variables of law $P$, the random measure $P_n := \emP{\bz}$ is an \emph{empirical measure} of $P$.
For a probability measure $P$ in $\mP(\mZ)$, and a measurable function $f$, we call $f_\sharp P= P\circ f^{-1}$ the \emph{push-forward} probability measure of $P$ by $f$. When $P$ is the law of a random variable $Z$, $f_\sharp P$ is simply the law of $f(Z)$.
For a random vector $Z$ with density on $\R^n$, we write $\operatorname{mod} Z \subset \R^n$ for the set of maximizers of its density, that is, $\operatorname{mod} Z := \argmax_{z \in \R^n} \varphi_Z(z)$. We call \emph{discrepancy function} over a set $\mZ$ any non-negative valued function $\disc:\mZ\times\mZ \to \R$ such that $\disc(z,z')=0$ if and only if $z=z'$. We define the function $\Lchi_C$ equal to $0$ on $C$ and $+\infty$ elsewhere. 

\subsection{Fair regression setup}

We focus on a generic fair-regression problem with a binary protected attribute. Formally, it is characterized by the joint probability distribution of a triple $(X,S,Y)$, where $X : \Omega \to \domain$ represents some \emph{covariates} in a Polish space $\mX$, $S : \Omega \to \mS$ encodes a binary \emph{protected status} with $\mS=\{0,1\}$ (e.g., males and females) such that $0 < \Prob(S=1) < 1$, and $Y : \Omega \to \R$ describes the \emph{target}. We also define $Z := (X,S)$ and $\mZ := \domain \times \mS$.

\subsubsection{Population level}

We introduce the fairness notions that we address in this paper.

\paragraph{Statistical parity.} A measurable function $f: \domain \times \mS\to \R$ satisfies \emph{statistical parity} with respect to $S$ if $f(X,S) \independent S$. Because $S$ is binary in our specific framework, the independence condition can be framed as $\mL(f(X,S) \mid S=0) = \mL(f(X,S) \mid S=1)$, that is, $f_\sharp P^0 = f_\sharp P^1$ where $P^0= \mL((X,S) | S=0)$ and $P^1 = \mL((X,S) | S=1)$. As mentioned in the introduction, statistical parity is not a convex constraint \citep{delara2025NonconvexityPushForward}. Considering statistical parity in average, $\Esp[f(X,S)|S=0] = \Esp[f(X,S)|S=1]$, furnishes a linear one, hence convex, relaxation that has frequently been addressed in the literature on fair GP for simplicity \citep{fitzsimons2019GeneralFrameworkFair,li2019KernelDependenceRegularizers}.

\paragraph{No disparate treatment.} In contrast to the above fairness condition, no disparate treatment is not a probabilistic notion. A measurable function $f: \domain \times \mS\to \R$ achieves \emph{no disparate treatment} relative to the protected attribute if $f(\cdot,0) = f(\cdot,1)$. In simple words, it requires the model to be \emph{unaware} of the protected attribute. Note that an unaware model does not meet statistical parity in general, due to $X$ and $S$ being associated. 
More generally, we emphasize that no disparate treatment and statistical parity correspond to fundamentally different discrimination effects: the former ensures that identical $x$-values are affected to the same target regardless of the value of the protected attribute; the latter equalize the distribution of the target for each population but allows identical $x$-values to be treated differently regarding the attribute.

\paragraph{Approximate fairness.} Exact fairness can be too stringent on the model's predictive power, and legal regulation often tolerates small deviations to fairness objectives. For these reasons, people frequently consider approximate versions of fairness conditions. Letting $\disc$ be a discrepancy between probability measures, we say that $f$ achieves statistical parity up to $\delta$ if $\disc(f_\sharp P^0, f_\sharp P^1) \leq \delta$, where $\delta > 0$, similar to \cite{chzhen2022MinimaxFramework}. The case $\delta=0$ corresponds to exact statistical parity. We emphasize that approximate version of nonconvex constraints remain nonconvex in general, which applies to approximate statistical parity \cite[Proposition~4.3]{delara2025NonconvexityPushForward}. Likewise, we say that $f$ satisfies no disparate treatment up to $\delta'$ if  $\norm{f(\cdot,0)-f(\cdot,1)}_\infty \leq \delta'$, where $\delta' \geq 0$. 

\subsubsection{Empirical level}
\label{ss:empirical:level}

In practice, one does not have access to a complete description of $(X,S,Y)$ but only to a finite number of realizations, namely, a dataset. Let $\{(x_i,s_i,y_i)\}^n_{i=1}$ be a collection of i.i.d. samples from $\mL((X,S,Y))$. We also write $z_i := (x_i,s_i)$ for every $i \in [n]$. 
According to the value of the protected attribute, one can divide the dataset into two subsets, $\{(x^0_i,y^0_i)\}^{n_0}_{i=1}$ and $\{(x^1_i,y^1_i)\}^{n_1}_{i=1}$, which are i.i.d.\ samples of, respectively, $\mL((X,Y)|S=0)$ and $\mL((X,Y)|S=1)$.
Note that $n_0 + n_1 = n$ and that $n_s$ follows a binomial distribution $\Bi(n, \Prob(S=s))$ when taking the sampling randomness into account. For notational convenience we form $\bx=(\bx^0,\bx^1)$, $\by:=(\by^0, \by^1)$, and $\bz := (\bz^0,\bz^1)$ with $\bx^s =(x^s_1, \cdots, x^s_{n_s}) \in \domain^{n_s}$, $\by^s =(y^s_1, \cdots, y^s_{n_s}) \in \R^{n_s}$, $\bz^s := (z^s_1, \cdots, z^s_{n_s})$ for every $s \in \{0,1\}$. Empirical versions of the aforementioned exact and approximate fairness conditions can be obtained by replacing the population probability measures $(P^0,P^1)$ by their empirical counterparts $(P^0_{n_0}, P^1_{n_1}) = (\emP{\bz^0},\emP{\bz^1})$.\footnote{Note that, for every $s \in \{0,1\}$, $n_s$ is a function of the whole sample $\{(x_i,s_i,y_i)\}^n_{i=1}$. To underline this dependence, we write $P^s_{n_s}$ for the empirical version of $P^s$; $P^s_{n_s}$ is actually supported by $n_s$ points.} We point out that considering approximate statistical parity is crucial from an empirical angle, since the set of functions such that $f_\sharp P^0_{n_0} = f_\sharp P^1_{n_1}$ (which means satisfying statistical parity) is often the trivial set of constant functions on the support of $P^0_{n_0}$ and $P^1_{n_1}$ (this is the case as soon as $n_0$ and $n_1$ are coprime \cite[Proposition 3.10]{delara2025NonconvexityPushForward}).

\subsection{Gaussian process regression}\label{sec:GPR}

\subsubsection{Gaussian processes}

GPs generalize Gaussian vectors to possibly uncountably many components and can be seen as \emph{random functions}. Formally, a GP $W$ indexed by a Borel space $\mZ$ is a \emph{function-valued} random variable $W : \Omega \to \R^\mZ,\; \omega \mapsto W(\cdot)(\omega)$, or equivalently a collection of \emph{real-valued} random variables $\acc{W(z) : z \in \mZ}$, such that every finite linear combination of theses real-valued random variables is Gaussian. To summarize, for every $z \in \mZ$ and $\omega \in \Omega$, $W(\cdot)(\omega)$ is a real function on $\mZ$,
$W(z)(\cdot)$ is a real random variable (simply written as $W(z)$), and $W(z)(\omega)$ is a real number. 
The law of a GP is fully characterized by a \emph{mean function} $\mu : \mZ \to \R$ and a positive semi-definite \emph{covariance function} $\kernel: \mZ \times \mZ \to \R$. Notably, for every $\bz \in \mZ^n$, $W(\bz)$ is a Gaussian vector with mean $\mu(\bz)$ and covariance matrix $\kernel(\bz,\bz)$.
We denote by $\mGP(\mu, \kernel)$ the law of any GP with mean function $\mu$ and covariance function $\kernel$.

\subsubsection{Conditioning Gaussian processes}\label{condtioning_GPs}

\paragraph{GP regression.} The principle of GP regression consists in updating a Gaussian prior distribution with a \emph{data-fitness} or \emph{interpolating} condition. Formally, for a training dataset $(\bz,\by)$ of size $n$, one considers the posterior process
\begin{equation}
\label{eq:conditional:GP}
\widehat{W} := (W(\cdot) \mid W(\bz) +\bepsilon =\by),
\end{equation}
where $W\sim \mGP(0,\kernel)$ and $\bepsilon\sim \mN(0, \tau \bI_n)$ is independent of $W$.\footnote{Slightly abusing definitions, we write \say{conditional random variables} for notational simplicity. Strictly speaking, the well-defined objects are \emph{conditional probability measures}, like $\mL(W \mid W(\bz) +\bepsilon =\by)$.} Throughout the paper, we will refer to any posterior process $\widehat{W}$ obtained from a prior GP $W$ through such a data-fitness condition as an \emph{interpolating GP}. Interpolating GPs are GPs: by conjugacy, $\widehat{W}\sim \mGP(\widehat{\mu},\widehat{\kernel})$ such that $\widehat{\mu}: \mZ \to\R$ is given by
\begin{equation}
\label{eq:conditional:mean}
\widehat{\mu} (t) = %\mu(t)
\kernel(t,\bz)(\kernel(\bz,\bz)+ \tau \bI_n)^{-1}\by
\end{equation}
and $\widehat{\kernel}:\mZ \times \mZ \to\R$ is given by
\begin{equation}
\begin{aligned}
\label{eq:conditional:covariance}
\widehat{\kernel}(t,t') 
= \kernel(t,t') - \kernel(t,\bz)(\kernel(\bz,\bz)+ \tau \bI_n)^{-1}\kernel(\bz,t').
\end{aligned}
\end{equation}

\paragraph{Constrained GP.} Many properties of GPs, like the smoothness of the sample paths, are determined by the regularity of $\kernel$. Additional properties can be included via further conditions in the posterior distribution. Notably, consider finite dimensional GPs denoted $\widetilde{W}$, namely projected GPs on finite dimensional spaces~\citep{maatouk2017GaussianProcess, bachoc2022SequentialConstruction, lopez-lopera2022HighdimensionalAdditive, deronzier2025BlockAdditiveGaussian,maatouk2025BayesianAnalysis}. Then, one can restrict the realizations of the process to lie in a specific set of functions $\mathfrak{F}$ corresponding to a constraint by including it in the conditioning, leading to
\[
\widehat{W}_\mathfrak{F} := \pat{
\widetilde{W} \mid \widetilde{W}(\bz) +\bepsilon =\by, \, \widetilde{W} \in \mathfrak{F}
}.
\]
Throughout the paper, we will refer to any posterior process $\widehat{W}_\mathfrak{F}$ obtained from a prior GP $W$ through such a data-fitness and functional constraint in the conditioning as a \emph{constrained GP}. In general, constrained GPs are not GPs. We point out that most of the constraints addressed in the GP literature are convex (e.g. monotonicity, convexity, boundedness,...).
To the best of our knowledge, the problem of constraining to nonlinear global functional constraint $\mathfrak{F}$ has been addressed only through finite dimensional GPs in the convex case. In Section~\ref{sec:fairGP}, we address a nonconvex fairness constraint, that we will see is actually local.

\paragraph{The regression function.} 
The conditions presented above serve to place a relevant probability distribution over a space of predictive models $f : \domain \times \mS \to \R$. 
Statisticians and machine learners then extract a specific function from this distribution. Two natural choices arise when turning a constrained GP into a point-prediction function. First, to use its conditional mean, which is theoretically appealing but often computationally challenging in constrained settings \citep{pakman2014ExactHamiltonian,lopez2018finite,bachoc2022SequentialConstruction}.
Second, to consider the \emph{maximum a posteriori} (MAP) estimator, namely, a maximizer of the finite-dimensional posterior density of the process, which is widely adopted in the literature of finite dimensional constrained GPs
\citep{maatouk2017GaussianProcess,lopez-lopera2022HighdimensionalAdditive,bachoc2022SequentialConstruction,deronzier2025BlockAdditiveGaussian}. We draw attention to the fact that the distinction between the mean and the maximum of density occurs because constrained GP are not Gaussian.

Empirical evidence suggests that MAP estimators perform similarly or better than mean estimators in term of mean square error (MSE) in the setting of non-linear constraints for GP regression \citep{deronzier2025BlockAdditiveGaussian,maatouk2025BayesianAnalysis}. Furthermore, we point out that mean estimators are not tailored to nonconvex constraints, since the mean would not be guaranteed to belong to the functional set $\mathfrak{F}$.

In Section~\ref{sec:MAP:predictor}, we show that the MAP estimator of a GP under fairness constraints defined in \eqref{eq:cGP} meets several desirable properties and can be efficiently computed.
Note that in the unconstrained GP regression, MAP and mean predictors coincide.

\subsubsection{Uncertainty quantification.}
GPs provide a natural framework for uncertainty quantification beyond point prediction. Indeed, for a given point $t\in\mZ$ and a confidence level $1-\alpha$, one can construct a credible interval $\mI_\alpha(t)$ satisfying
\[
\Prob\!\left(\widehat{W}(t)\in\mI_\alpha(t)\right)=1-\alpha,
\]
where $\widehat{W}$ denotes the posterior GP defined in~\eqref{eq:conditional:GP}.
In the unconstrained setting, such intervals are straightforward to obtain from Gaussian quantiles since
$\widehat{W}(t)\sim\mN\!\left(\widehat{\mu}(t),\widehat{\kernel}(t,t)\right)$,
where $\widehat{\mu}$ and $\widehat{\kernel}$ are defined in~\eqref{eq:conditional:mean} and~\eqref{eq:conditional:covariance}.

In the constrained setting, uncertainty quantification becomes significantly more challenging. Indeed, the marginal distribution of $\widehat{W}_{\solset}(t)$ is generally no longer Gaussian and not available in closed form. In practice, uncertainty quantification for constrained GPs is often performed using sampling-based methods such as Markov chain Monter-Carlo (MCMC)~\citep{Neal2011MCMCUsing,roberts2004GeneralState} or Hamiltonian Monte-Carlo (HMC)~\citep{pakman2014ExactHamiltonian}. Posterior credible intervals are then obtained empirically from the posterior samples by estimating suitable quantiles of the marginal distribution of $\widehat{W}_{\solset}(t)$. However, the MAP predictor frequently lies on the boundary of the feasible set (see e.g. \cite{bay2016GeneralizationKimeldorfWahba} or~\eqref{eq:RKHS:prob:const:delta}), while the posterior probability mass is concentrated in its interior. As a consequence, the empirical quantile-based credible interval may not even contain the MAP prediction. This phenomenon reflects the strong asymmetry of the constrained posterior rather than a deficiency of the sampling algorithm.

Note that uncertainty quantification rests on two ingredients. On the one hand, the preliminary \emph{choices} of the variance of the noise $\bepsilon \sim \mN(0,\tau\bI_n)$ and of the covariance kernel $K$. On the other hand, the \emph{imposed} interpolating and functional constraints. In this sense, $\bepsilon$ can be regarded as a prior hypothesis on uncertainty that is updated by further knowledge and objectives encoded by the constraints. Crucially, this signifies that the credible intervals depends on an \emph{arbitrary} modeling assumption through the parameter $\tau$. In Section~\ref{subsec:UQ:methodology} we will discuss in more details the interpretation of $\tau$ in order to guide its choice.

\subsubsection{Link between GP regression and RKHS}

The covariance function $\kernel$ is a positive definite kernel and is associated through Moore-Aronszajn's Theorem~\citep[Theorem 3]{berlinet2004ReproducingKernel} to a \emph{Reproducing Kernel Hilbert Space} (RKHS) $\hilb_\kernel$. 
We will also refer to $\hilb_\kernel$ as the RKHS induced by the zero-mean Gaussian process with covariance function $\kernel$.
Formally, this is the completion of the set of functions, $\Span \acc{ \kernel(\cdot, z) : z \in \mZ}$, under the norm induced by the inner product,
\[ 
\scalar{\kernel(\cdot, z)}{\kernel(\cdot, z')}_{\hilb_\kernel} 
\ = \
\kernel(z, z'), \qquad \forall \, z, z' \in \mZ. 
\]
The RKHS is thus a space of real-valued functions over $\mZ$ through the \textit{reproducing formula}:
\[
f(z) = \scalar{f}{\kernel(\cdot, z)}_{\hilb_\kernel}, \qquad  \forall \, f \in \hilb_\kernel, \forall \, z \in \mZ. \]
Interestingly, the norm describes the geometry of the concentration of the associated Gaussian measure \citep{Zanten2008ReproducingKernel}. For example, if $\mZ$ is finite with cardinal $m$, then $\hilb_\kernel$ can be identified to $\R^m$ endowed with the scalar product $\scalar{\cdot}{\cdot}_{\hilb_\kernel} = \scalar{\cdot}{\cdot}_{\bK^{-1}}$, where $\bK$ is the symmetric semi-positive matrix induced by the covariance operator. This is the usual Euclidean geometry but twisted by the covariance kernel.
The RKHS norm also highlights the regularizing effect of Gaussian posteriors. In fact, expression~\eqref{eq:conditional:mean} shows that the conditional mean is a linear combination of $\{\kernel(\cdot, z_i)\}_{i=1}^n$, and hence belongs to $\hilb_K$. By further developing this observation, it is shown in \citet{kimeldorf1970CorrespondenceBayesian} that when $\tau = 0$, the conditional mean is the optimal interpolating function solving $\min_{h \in \hilb_\kernel} \nor{h}{\hilb_\kernel}^2$. This connection between Bayesian estimation and curve fitting is also known as \emph{Kimeldorf-Wabha correspondence} and has been generalized by \citet{bay2016GeneralizationKimeldorfWahba} to GP regression under convex functional constraints, using finite-dimensional methods.
We will establish in Section \ref{subsec:Correspondence:MAP:RKHS:sol} a similar correspondence under the non-convex fairness constraint.

\section{Fair Gaussian Process}
\label{sec:fairGP}

This section details our fair GP framework. Building upon the generic principles presented in Section~\ref{sec:GPR}, we aim at designing a probability distribution over regression functions such that every realization achieves a controlled trade-off between three criteria: (1) accuracy, (2) statistical parity, (3) no disparate treatment. Section~\ref{sec:cGP:SP} focuses on balancing (1) and (2) while Section~\ref{subsec:no:disparate:treatment} deals with controlling (3). In Section~\ref{subsec:UQ:methodology} we address the question of uncertainty quantification, specially focusing on the Bayesian interpretation of the statistical parity as a \emph{corrective} constraint, and not supplementary information on the target observations. From our analysis, we derive a methodology to estimate the white noise variance hyperparameter of the fair GP.

\subsection{Interpolation and statistical parity}\label{sec:cGP:SP}

First, we focus on designing a GP based prior that controls a trade-off between accuracy and statistical parity. To do so, we specify the generic formulation of constrained GP regression from Section~\ref{sec:GPR} with the empirical version of $\delta$-approximate statistical parity. We consider a centered GP $W \sim \mGP(0,\kernel)$, a chosen discrepancy function $\disc$ on $\mP(\R)$, and an approximate-fairness threshold $\delta > 0$.
To underline the generality of our methodology, which is not limited to statistical parity, we introduce generic notations that we will use in the rest of this work. We define two functionals on $\mC(\mX)$:
\begin{equation}
\label{eq:Phi}
\Phi: f \mapsto \disc(f_\sharp P^0, f_\sharp P^1),\qquad \text{and} \qquad \Phi_n: f \mapsto \disc(f_\sharp P^0_{n_0}, f_\sharp P^1_{n_1}).
\end{equation}
Note that $\Phi_n$ corresponds to an empirical estimation of $\Phi$. Moreover, for a fixed $\delta$ and realizations $(\bz,\by)\in \mZ^n\times \R^n$, we will write $\solset$ and $\solset_n$ for, respectively, the real constraint set and its empirical estimation, defined as
\begin{equation}
\label{eq:solset}
\solset :=\Phi^{-1}((-\infty, \delta]) \qquad \text{and} \qquad
\solset_n := \Phi_n^{-1}((-\infty, \delta]).
\end{equation}
Our analysis will cover the cases where $\solset$ and $\solset_n$ are sublevel set of a functional $\Phi$ and an empirical estimation of this functional $\Phi_n$.
Assuming that the realizations of $W$ are almost-surely continuous, we design the posterior GP through
\begin{equation}
\label{eq:cGP}
\cGP := \pat{
W \mid
W(\bz)+ \bepsilon = \YbY, \, 
W \in \solset_n
},
\end{equation}
where $\bepsilon \sim \mN(0, \tau \bI_n)$ is independent of $W$. In the interpolation condition $W(\bz)+ \bepsilon = \YbY$, the variance of $\bepsilon$, denoted by $\tau$, controls the level of data fitness. In the condition $W \in \solset_n$, the threshold $\delta$ controls the level of (empirical) statistical parity. We rely on the notation introduced in Section~\ref{sec:fGP:prelim}.

\subsection{(No) disparate treatment}
\label{subsec:no:disparate:treatment}

In the following analysis, we discuss the role of the kernel function in controlling the level of (no) disparate treatment in a GP-regression framework. To simplify this discussion, we suppose that the kernel takes the form of a generic tensorization function, $\kernel:= \kernel_\domain \otimes \kernel_\mS$:
\begin{equation}
\label{eq:kernel:X:S}
\kernel((x,s),(x',s')) =\kernel_{\domain}(x,x')\,\kernel_{\mS}(s,s'), \qquad 
\forall\, (x,s),\,(x',s') \in \domain\times\mS.
\end{equation}

\paragraph{Probabilistic disparate treatment.} To provide intuitions about the impact of kernel parametrization onto the disparate treatment of a GP-regression model, we first study the impact of $K$ at the prior-distribution level.

The prior distribution of $W$ is $\mGP(0,\kernel)$, where $\kernel$ has the form in~\eqref{eq:kernel:X:S}. For this discussion, we regard $W$ as a stochastic regression function and interpret (un)awareness as a feature of the Gaussian coupling induced by $\left(W(x,0),W(x,1)\right)$ for every $x \in \domain$. Crucially, the behaviour of this coupling at a given $x$ is fully parametrized by $\kernel_\mS$. At the \emph{marginal level}, choosing $\kernel_{\mS}(0,0) = \kernel_{\mS}(1,1) = 1$ ensures that $\mL\left(W(x,0)\right)=\mL\left(W(x,1)\right)$, while taking distinct variances makes the predictions follow distinct distributions when one flips $s$. As such, the choice of the variance parameters controls the level of \emph{marginal disparate treatment} of $W$. In case $\kernel_{\mS}(0,0) = \kernel_{\mS}(1,1) = 1$, the choice of $\rho := \kernel_{\mS}(0,1)$ fully determines the properties of $\left(W(x,0),W(x,1)\right)$ at the \emph{joint level}. In particular, $\rho=1$ implies that $W(x,0) = W(x,1)$ almost-surely. More generally, as $\rho$ varies between $-1$ and $1$, the dependence between the probabilistic predictions of the GP when $s$ is flipped changes. One can notably make them independent, $W(x,0) \independent W(x,1)$ when $\rho=0$, or countermonotonic, $W(x,0) = -W(x,1)$ when $\rho=-1$. As such, the covariance value controls the level of \emph{joint disparate treatment}, with $W(x,0) = W(x,1)$ being the fairest and $W(x,0) = -W(x,1)$ being the most unfair. All in all, the design of $K$ fully determines the (un)fairness of a GP in the sense of (no) disparate treatment.

\paragraph{Kernel parametrization.} Naturally, in standard GP regression one does not work with a \emph{stochastic prior} GP $W$ but with the \emph{deterministic} mean function $\widehat{\mu}$ of a \emph{posterior} interpolating GP $\widehat{W}$. Interestingly, the posterior mean function inherits the (no) disparate treatment of the prior GP.

To illustrate this point, we apply the formula in \eqref{eq:conditional:mean} with the kernel expression from \eqref{eq:kernel:X:S} to obtain
\begin{equation}
\label{eq:disparate_treatment}
\begin{aligned}
|\widehat{\mu}(t,0)-\widehat{\mu}(t,1)| 
&=
|\cro{
\pat{
\kernel_{\mS}(0,\bs)-\kernel_{\mS}(1,\bs)
}
\odot \kernel_{\mX}(t,\bx)
}
\pat{\kernel\left(\bz,\bz \right) + \tau \bI_n}^{-1} \by|
\end{aligned}
\end{equation}
for every $t \in \mX$, where $\odot$ is the Schur product. We recall that $\widehat{\mu}(t,s)$ is the mean of the interpolating GP $\widehat{W} := (W\mid W(\bz) +\bepsilon =\by)$ evaluated at $(t, s) \in \mX \times \{0,1\}$.
As such, the disparate treatment for every $t \in \domain$ is controlled by the differences $\kernel_{\mS}(0,s_i) - \kernel_{\mS}(1,s_i)$ for $i \in [n]$. In particular, $\widehat{\mu}(\cdot,0)-\widehat{\mu}(\cdot,1) =0$ as soon as $\kernel_{\mS}$ is constant, which was readily predictable by the fact that in such a design, the correlation structure of the GP does not depend on $s$. Most importantly, in the non-constant case, the specification of the three values $\kernel_\mS(0,0)$, $\kernel_{\mS}(1,1)$, and $\kernel_{\mS}(0,1)$ enables practitioners to transparently determine how much $\widehat{\mu}$ depends on $s$.

As discussed above, in practice, we take $\kernel_\mS(0,0) = \kernel_\mS(1,1) = 1$ so that $\kernel_\mS(0,1) \in [-1,1]$ quantifies the correlation between $W(x,0)$ and $W(x,1)$, and we write $\rho := \kernel_\mS(0,1)$. In the following we will denote $\kernel^\rho_\mS$ the kernel on $\mS$ satisfying:
\begin{equation}
\label{eq:kernel:rho}
\kernel_\mS^\rho:\mS\times \mS \to \R, 
\qquad \text{s.t.} \quad 
\kernel_\mS^\rho(0,0)=\kernel_\mS^\rho(1,1)= 1
\quad \text{and} \quad
\kernel^\rho_\mS(0,1)=\rho \in [-1,1]. 
\end{equation}
Then, $\kernel_\mS(0,s_i) - \kernel_\mS(1,s_i)$ can only takes two values: $1-\rho$ if $s_i=0$ and $\rho-1$ if $s_i=1$. Thus, whenever $\kernel_\domain$ is bounded, there exists a constant $C$ not depending on $\rho$, such that for every $x \in\mX$, $|\widehat{\mu}(x,0)-\widehat{\mu}(x,1)| \leq |1-\rho|C$. 
It follows from \eqref{eq:disparate_treatment} that taking $\rho = 1$ guarantees no disparate treatment while the tolerance to disparate treatment increases as $\rho$ tends to $0$ and negative $\rho$ imposes disparate treatment.

\paragraph{Comments.} All in all, through its three parameters, the kernel function $\kernel_\mS$ parametrizes the probabilistic disparate treatment of the stochastic process $W$ at the marginal and joint levels, as well as the deterministic disparate treatment of the mean function of an interpolating GP $\widehat{W}$. Later, in Section~\ref{subsec:disparate:treatment:control:rho}, we will rigorously prove this result for a deterministic regression function (different from the mean) derived from the constrained GP $\cGP$. This parameterization of $\kernel^\rho_\mS$ via $\rho$ has two interests: regarding fair learning and regarding accountability. First, it permits practitioners to deviate from unawareness in a controlled way, which can serve to achieve better trade-offs between accuracy and statistical parity while limiting disparate treatment. Second, it makes transparent the modeling assumptions made by practitioners: by checking the form of the kernel function, one can verify whether the level of tolerated disparate treatment is acceptable.

\subsection{Bayesian modeling and Noise Variance Estimation}
\label{subsec:UQ:methodology}

We now address the modeling choice in our framework, with particular emphasis on the noise variance parameter $\tau$, as it plays a key role on the informative power of the observation. 

To highlight the significance of $\tau$, we propose a Bayesian understanding of the constrained GP framework. Let $W$ be a centered GP on $\mZ$, and $\mathfrak{F}$ a constraint set (typically $\solset_n$ in~\eqref{eq:solset}). For the purpose of this analysis, we regard $\Pi_{\mathfrak{F}}
:= \mL\bigl(W(\cdot) \mid W \in \mathfrak{F}\bigr)$ as the (constrained) prior distribution. One can interpret this prior as the belief that the ``true'' target function lies in $\mathfrak{F}$. The usual Bayesian procedure consists in updating this belief by including the observations $(\bz,\by)\in \mZ^n\times \R^n$ through conditioning, leading to the posterior distribution: 
\[
\widehat{\Pi}_{\mathfrak{F}}
:= \mL\pat{
W(\cdot) \mid W(\bz)+\bepsilon=\by,\, W\in\mathfrak{F}}, \qquad \bepsilon \sim \mN(0,\tau \bI_n).
\]
To illustrate the impact of $\tau$ on the posterior, we describe two asymptotic behaviors (which Lemma~\ref{lem:constrained-posterior-noise-limits} in Appendix~\ref{subapp:additional} formally proves). When $\tau \to \infty$, the posterior $\widehat{\Pi}_{\mathfrak{F}}$ converges in total variation to the prior $\Pi_{\mathfrak{F}}$, leading to uninformative interpolation constraint. Conversely, when $\tau \to 0$, the posterior concentrate its mass on the functions $f$ in $\mathfrak{F}$ minimizing the $\sum_i (f(z_i) - y_i)^2$. Remark that there might not exists function in $\mathfrak{F}$ satisfying the exact interpolation constraint $f(z_i)=y_i$. The choice of $\tau$ is then crucial to balance the informative impact of the observations on the posterior distribution.

Typically, analysts select hyperparameters in GP regression (notably the variance $\tau$ of $\bepsilon$ and the parameters of the kernel $K$) by maximizing the empirical likelihood on the training data. Concretely, let $\Theta$ represent a finite-dimensional vector parameterizing a kernel $K_\Theta$. One would maximize the function $(\Theta,\tau) \mapsto \varphi_{W(\bz)+\bepsilon \mid W \in \mathfrak{F}}(\by)$, where $(W,\bepsilon) \sim \mGP(0,\kernel_\Theta) \otimes \mN(0,\tau\bI_n)$ and $\varphi_{W(\bz)+\bepsilon \mid W \in \mathfrak{F}}$ is the density function of $W(\bz)+\bepsilon$ conditional to $W \in \mathfrak{F}$. We point out that maximizing the constrained likelihood is significantly more challenging than maximizing the unconstrained likelihood, for which explicit derivatives are available~\citep[Section~5.4.1]{rasmussen2008GaussianProcesses}.

Most constraints considered in practice (e.g. monotonicity, boundedness,\ldots) are convex and correspond to assumptions on the data-generating process. 
\citet{bachoc2019maxLikeli} proved that when constraints are satisfied by the data and are convex, including or excluding the constraint from the likelihood yields similar hyperparameters at the infinite-sample size. Thus, a common practice is simply to drop the conditioning to evaluate hyperparameters~\citep{bachoc2022SequentialConstruction,lopez-lopera2022HighdimensionalAdditive,deronzier2025BlockAdditiveGaussian}. 

Fairness constraints differ. In classical fairness problems, imposing a fairness condition on the predictions $f(Z)$ (like statistical parity, $f(Z) \independent S$) does not mean that the ground-truth $Y$ itself needs to satisfy it. Similarly, at the function level, constraining the regression function $f$ to fairness does not signify that an unconstrained optimal regression function (for instance, the best mean-squared-error regression function $f^\star = \Esp[Y \mid Z=\cdot]$) satisfies it. As such, the constraint serves to correct the ground truth rather than being a statement on the ground truth. Moreover, as already mentioned, the specific fairness criterion we focus on in this work, namely, (approximate) statistical parity convex, is not convex~\citep{delara2025NonconvexityPushForward}. These distinctions precludes from following the above mentioned common practices in constrained GP.

For these reasons, we consider the constrained likelihood $\varphi_{W(\bz)+\bepsilon \mid W \in \solset_n}$ where $\solset_n$ is the constrained set in~\eqref{eq:solset}. In this constrained-likelihood setup, joint optimization over $(\Theta,\tau)$ becomes computationally expensive. To address this issue, we fix $\Theta$ and focus on optimizing $\tau$, for which we present a fast and robust procedure below. 

\paragraph{Estimation of the noise variance.}
Let $\Theta$ be fixed. We consider the likelihood function defined by, for every $\tau \in \R_+$,
\begin{equation}
\label{eq:likelihood}
L_n(\tau) := \varphi_{W(\bz)+\bepsilon \mid W \in \solset_n}(\by),
\end{equation}
where the dependence in $\tau$ stems only from the noise distribution $\bepsilon \sim \mN(0,\tau\bI_n)$.

To explain our method to compute a robust estimation of the maximizer of $L_n$, we anticipate on upcoming results from Section~\ref{subsec:asymptotic:consistency:tau}. Under later-stated assumptions, when $n\to \infty$, the set of maximizers of $L_n$ almost-surely converges to 
\[
\tau^\star=\inf_{f\in\solset\cap\supp\mL(W)}\Esp[(f(Z)-Y)^2].
\]
According to this theoretical result, one can obtain a maximum-likelihood estimation of the noise parameter by computing an empirical estimation $\widehat \tau_n$ of $\tau^\star$. This notably circumvents the numerically expensive estimation of the likelihood~\eqref{eq:likelihood}.

Let us now detail how to compute such an estimation $\widehat \tau_n$. First of all, for notational convenience in what follows, we adopt a classical decomposition of random variables for the target $Y$. Letting $\xi = Y - \Esp[Y\mid Z]$ be the residual variable of the mean-square regression of $Y$ onto $Z$, one can write $Y=f^\star(Z)+\xi$, where $f^\star(Z)=\Esp[Y\mid Z]$ and $\Esp[\xi\mid Z]=0$. Then, observe that, up to the $\supp\mL(W)$ constraint, $\tau^\star$ corresponds to the mean-square error of the best regression function meeting $\delta$-approximate statistical parity. This value has an optimal-transport characterization in the \emph{exact} case, that is, when $\delta=0$. More precisely, according to ~\citet[Theorem 2.3]{chzhen2020FairRegression}
\[
\min_{f \in \mathfrak{F}^0} \Esp \cro{
\pat{f(Z)-Y}^2} = \pat{\min_{\nu \in \mP(\R)}  \; \sum_{s\in\acc{0,1}} \Prob\pat{S=s} \wass_2^2\pat{f^\star_\sharp P^s,\nu}} + \Esp\cro{\xi^2},
\]
where $\wass_2$ is the Wasserstein distance with quadratic cost. We propose to use this exact-parity risk as a proxy for the target $\tau^\star$; establishing consistency of this approximation requires a separate analysis. Replacing all the above quantities by empirical estimations, notably assuming that we have an estimator $\widehat f^\star$ of $f^\star$, provides the following noise variance estimator:
\begin{align}
\label{eq:heuristic:tau:n}
\widehat \tau_n := \pat{\min_{\nu \in \mP(\R)}  \; \sum_{s\in\acc{0,1}} \frac{n_s}{n} \wass_2^2\pat{\widehat f^\star_\sharp P^s_{n_s},\nu}} + n^{-1} \sum_{i=1}^n (\widehat f^\star (z_i) - y_i)^2.
\end{align}
The first term in the above expression corresponds to a \emph{univariate} barycenter minimization problem, which can be obtained through the quantile functions of the measures in hand. As such, the estimator~\eqref{eq:heuristic:tau:n} can be readily computed. \citet{chzhen2020FairRegression} notably showed that it is a robust estimation of the population minimization problem. We will use it in practice as the noise variance parameter.

\section{Fair Regression through MAP Estimation}
\label{sec:MAP:predictor}

The previous section focused on designing a fair GP $\cGP$, formally defined in~\eqref{eq:cGP}. We now advance to extracting a point-prediction function from this random process. Section~\ref{sec:MAP_constrained} formalizes the construction of a MAP regression function via a constrained optimization problem while Section~\ref{sec:MAP_penalized} addresses the penalized version of this optimization problem, which can be numerically solved.

\subsection{MAP regression via constrained minimization}\label{sec:MAP_constrained}

As mentioned in Section~\ref{sec:GPR}, common approaches to derive a regression function from a constrained GP rely on either the mean or the mode of its law. We choose the mode notably for a crucial reason: as the statistical-parity constraint is not convex, it is not guaranteed to be satisfied by the mean. However, the mode of an infinite-dimensional probability measure is ill-defined due to the lack of density. Researchers and practitioners typically address this issue by projecting beforehand the random process onto a finite-dimensional space, leading to a well-defined mode considered to be an acceptable approximation \citep{maatouk2017GaussianProcess,bachoc2022SequentialConstruction,lopez-lopera2022HighdimensionalAdditive, deronzier2025BlockAdditiveGaussian,maatouk2025BayesianAnalysis}.
We propose an alternative solution that avoids relying on discrete approximations to define a mode-based regression function. It relies on the fact that our empirical $\delta$-approximate statistical-parity constraint, 
\begin{equation}
\label{eq:set:equality}
\begin{aligned}
\solset_n &:= \acc{f \;:\; \disc\pat{f_\sharp P^0_{n_0}, f_\sharp P^1_{n_1}} \leq \delta} \\
& \;= \acc{f \;:\: \disc\pat{f_\sharp \emP{\bz^0}, f_\sharp \emP{\bz^1}} \leq \delta}
= \acc{f \;:\; \disc\pat{\emP{f(\bz^0)}, \emP{f(\bz^1)}} \leq \delta},
\end{aligned}
\end{equation}
involves only the indices in $\bz \in \mZ^n$. As such, it differs from most constraints in the GP literature which, by being deterministic global properties (monotonicity, convexity, boundedness,\ldots), must be formulated with more indices than those furnished by the dataset. Next, we introduce our MAP-estimation approach and the challenges that it raises.

\subsubsection{Consistency in MAP estimation}

A naive MAP-estimation approach would consist in extracting a regression function by computing the mode of $\cGP$. This raises several issues. First, as aforementioned, such a mode is ill-defined due to $\cGP$ being an infinite-dimensional random variable. To address this limitation, one could consider the univariate mode $\bw^\star_t$ of $\cGP(t)$ for every $t \in \mZ$ and then define $\widehat{f} : t \mapsto \bw^\star_t$ as a proxy for the infinite-dimensional mode. Nevertheless, we point out that the mode (even univariate) is not unique in general (the constrained GP is not necessarily Gaussian). This would additionally be computationally expensive. Most importantly, there is no guarantee that these single-index modes correspond to projections of multiple-index modes. More formally, the following desirable \emph{consistency property} does \emph{not} hold in general: for every $(\bt,\bt') \in \mZ^p \times \mZ^q$, $\operatorname{mod}\pat{\bigpat{\cGP(\bt),\cGP(\bt')}} \subset \operatorname{mod}(\cGP(\bt)) \times \operatorname{mod}(\cGP(\bt'))$. Note in passing that means are always consistent, in the sense that the mean of a joint probability distribution is the concatenation of the marginal means. 
We propose a MAP-estimation approach that circumvents this issue, leading to a coherent regression function. It rests on a simple modification: taking the joint mode of $\pat{\cGP(t),\cGP(\bz)}$ for every $t \in \mZ$, where $\bz$ is the fixed collection of input samples from the dataset. To detail our construction and prove its properties in what follows, we introduce the set of MAP vectors
\begin{equation}
\label{eq:mod:set}
\modSol
:= 
\pi_{[p]} \pat{\operatorname{mod}\left(\cGP(\bt),\cGP(\bz)\right)} \subset \R^p,
\end{equation}
where $\pi_I$ is the function that returns the projection on the coordinates in $I \subset \N^*$ of any vector. We underline that $\modSol \neq \operatorname{mod} \cGP(\bt)$ in general. As shown below, consistency will stem from the fact that our constraint only acts through $W(\bz)$.

\subsubsection{Main result}
\label{subsubsec:Maximum of distribution predictor}

This section addresses the explicit computation of the MAP vectors in \eqref{eq:mod:set} and the design of our fair regression function. Identifying the modes of $\pat{\cGP(\bt),\cGP(\bz)}$ demands to characterize its joint law, which is not Gaussian. To highlight the key points of this analysis, we introduce the function $\Psi_n:\R^n \to \R$, defined by, for any $\wbw \in \R^n$, 
\begin{equation}
\label{eq:Psi}
\Psi_n(\bw) = \Phi_n(f), \qquad \forall f \in \mC(\mX) \text{ s.t. } f(\bz)=\bw.
\end{equation}
Concretely, it follows from $\Phi_n(f) = \disc\pat{\emP{f(\bz^0)}, \emP{f(\bz^1)}}$ that $\Psi_n(\bw) = \disc\pat{\emP{\bw^0}, \emP{\bw^1}}$, using the decomposition $\bw = (\bw^0,\bw^1) \in \R^{n_0+n_1} = \R^n$.\footnote{Note that the well-posedness of $\Psi_n$ only requires that $\acc{f(\bz)\; :\; f \in \mC(\mX)} = \R^n$, which is true whenever all components of $\bz \in \mZ^n$ are two-by-two distinct. This can always be assumed without loss of generality by reducing $\bz$ to its $n' \leq n$ two-by-two distinct components and changing the injections $\bz^s \mapsto \emP{\bz^s}, s\in \{0,1\}$ with aggregated weights, leading to $\Psi_n$ being defined on $\R^{n'}$.} It basically corresponds to a reparameterization of the constraint $\solset_n$, as $\Phi_n(f)\leq \delta \iff \Psi_n(f(\bz))\leq \delta$. This crucially reminds that our constraint is \emph{local}: it only involves a finite number of outputs $f(\bz)$ rather than the whole function $f$ (which could happen for monotonicity constraints for instance).

This particular localization of the constraint on observations $\bz$ themselves in the projected random-process $\pat{\cGP(\bt),\cGP(\bz)}$ allows to sufficiently characterize its joint probability law to derive its modes, as detailed in the theorem below.

\begin{theorem}
\label{thm:MAP:comput}
Let $\mZ$ be a Polish space and let $W \sim \mGP(0,K)$ be indexed by $\mZ$, $\bz \in \mZ^n$ satisfying $z_i \neq z_j$ if $i\neq j$, and $\by\in \R^n$. Let $\disc$ be a discrepancy function on $\mP(\R)$ such that $\Psi_n$ defined in~\eqref{eq:Psi} is continuous and $\cGP$ denote the $\delta$-fair constrained process defined in~\eqref{eq:cGP}:
\[
\cGP := \pat{
W(\cdot) \mid
W(\bz)+ \bepsilon = \YbY, \, 
\Phi_n(W) \leq \delta
},
\]
where $\bepsilon \sim \mathcal{N}(0, \tau \bI_n)$ is independent of $W$ with $\tau>0$. Then, for every $\bt \in \mZ^p$, every MAP vector $\bw^\star_\bt \in \modSol$ from~\eqref{eq:mod:set} satisfies
\begin{equation}
\label{eq:pred:sol}
\bw^\star_\bt =
\kernel(\bt,\bz) \kernel(\bz,\bz)^{-1}\predw,
\end{equation}
where $\predw$ is a solution of the following constrained minimization problem
\begin{equation}
\label{eq:prob:delta}  
\begin{aligned}
\underset{\wbw \in \R^{n}}{\min} & 
\qquad
\norm{\wbw-\bmu}^2_{\bGamma^{-1}} \\
\text{  subject to} \;& \qquad 
\Psi_n(\bw) \leq \delta,
\end{aligned}
\tag{$\text{Pb}_\delta$}
\end{equation}
with $\bmu$ and $\bGamma$ being respectively the mean and covariance of $(W(\bz)\mid W(\bz)+\bepsilon =\by)$.
\end{theorem}

In words, \eqref{eq:pred:sol} signifies that every $\bw^\star_\bt \in \modSol$ coincides with the mean evaluated at $\bt$ (see~\eqref{eq:conditional:mean}) of an interpolating GP with prior $\mGP(0,\kernel)$ and interpolation condition $W(\bz)=\predw$, where $\predw$ is a solution of the $n$-dimensional minimization problem~\eqref{eq:prob:delta}. This feature has fundamental implications. In particular, by corresponding to a mean---while it was defined as a mode---the single-index projection at any $t$ of the MAP vector $\bw^\star_\bt$ belongs to $\mathcal{W}^\star_t$, making it consistent. This notably allows to define a proper MAP \emph{function} (not just a finite-dimensional mode), as formalized below. 

\begin{corollary}\label{cor:consistency}
Under the same notation and assumptions as Theorem~\ref{thm:MAP:comput}, calling $\mH$ the RKHS induced by $\kernel$, there exists a set of functions $\mG^\star \subset \mH$ such that, for any $\bt\in \mZ^p$,
\[
\acc{f^\star(\bt): f^\star \in \mG^\star} = \mW^\star_\bt.
\] 
\end{corollary}

As such, Theorem~\ref{thm:MAP:comput} provides an algorithm to compute a consistent MAP regression function: (1) compute a solution $\predw$ of Problem~\eqref{eq:prob:delta} once, (2) define
\begin{equation}
\label{eq:map:pred}
\pred_\predw(\cdot) = \kernel(\cdot,\bz) \kernel(\bz,\bz)^{-1}\predw.
\end{equation}
A different solution $\predw$ determines a different function, but all such functions are equivalently modes of $\cGP$.

\subsection{MAP regression via penalized minimization}\label{sec:MAP_penalized}

Numerically computing a MAP estimator from \eqref{eq:pred:sol} requires solving the constrained optimization problem~\eqref{eq:prob:delta}, which is challenging due to the nonconvexity of the constraint $\Psi_n(\bw) \leq \delta$. To address this issue, we consider the following relaxation of Problem~\eqref{eq:prob:delta}. 

\subsubsection{Link to the constrained optimization problem}\label{subsubsec:Penalized minimization problem}
For $\lambda \ge0$, we define the following \emph{penalized minimization problem}:
\begin{equation}
\tag{Pb$_\lambda$}
\label{eq:prob:lambda}
\underset{\wbw = (\bw^0,\bw^1) \in \R^{n}}{\min} ||\wbw-\bmu||^2_{\bGamma^{-1}} + \lambda\Psi_n(\bw),
\end{equation}
where we recall that $\Psi_n(\bw) = \disc\pat{\emP{\bw^0}, \emP{\bw^1}}$ with $\bw_0 \in \R^{n_0}$ and $\bw_1 \in \R^{n_1}$. We point out that this formulation does not remedy to the nonconvexity of the constraint. As reminded by \citet[Theorem~4.2]{delara2025NonconvexityPushForward}, any loss quantifying the deviation towards a nonconvex set is a nonconvex function, which implies that $\bw \mapsto \Psi_n(\bw)$ is a nonconvex term of the objective. The interest of the penalized Problem~\eqref{eq:prob:lambda} compared to the constrained Problem~\eqref{eq:prob:delta} comes from the possibility to apply modern automatic differentiation techniques and gradient descent routines to approach the minimum \citep{kingma2017AdamMethod}. This strategy requires to choose discrepancy functions $\disc$ rendering $\Psi_n$ differentiable; Section~\ref{sec:discrepancies} below discusses this aspect.

Additionally, solutions of Problem~\eqref{eq:prob:lambda} relate to solutions of Problem~\eqref{eq:prob:delta}. Concretely, for any $\lambda>0$ and $\predw_\lambda \in \R^n$ the following implication holds:
\begin{equation}
\label{eq:lambda:rho}
\emph{If $\predw_\lambda$ minimizes Problem~\eqref{eq:prob:lambda}, then $\predw_\lambda$ is a solution of Problem~\eqref{eq:prob:delta} for $\delta = \Psi_n(\predw_\lambda)$.}  
\end{equation}
Furthermore, (without any hypothesis on $\disc$), the fact that the minimum in Problem~\eqref{eq:prob:lambda} is less than $||\bmu||^2_{\bGamma^{-1}}$ ensures that $\disc(\emP{\predw^0_\lambda},\emP{\predw^1_\lambda}) \leq \delta$ as soon as $\lambda \geq ||\bmu||^2_{\bGamma^{-1}} / \delta$. All in all, this makes solutions of \eqref{eq:prob:lambda} relevant proxies to approach solutions of Problem~\eqref{eq:prob:delta}.
On this basis, we define regression functions $\pred_{\predw_\lambda}$ from $\predw_\lambda$ by
\begin{equation}
\label{eq:pred:lambda}
\pred_{\predw_\lambda}(\bt) =
\kernel(\bt,\bz) \kernel(\bz,\bz)^{-1}\predw_\lambda.
\end{equation}

\begin{remark}
In applications where one wants \textit{exact} statistical parity, the constraint
$\disc(\emP{\bw^0},\emP{\bw^1}) \leq \delta$ may not be appropriate for any discrepancy $\disc$. In fact, the distance between a vector $\bw$ satisfying this approximate constraint and a vector $\bw' \in \R^n$ satisfying $\emP{\bw_0'} = \emP{\bw_1'}$ can be arbitrarily large. 
As a simple example, consider the case where $n_0$ and $n_1$ are coprime and where $\disc$ is the Kullback-Leibler divergence denoted by $\KL$: the only $\bw \in \R^n$ satisfying $\emP{\bw_0} = \emP{\bw_1}$ are those correponding to a single Dirac mass while mixtures of arbitrarily spaced Diracs can achieve $\KL(\emP{\bw^0}||\emP{\bw^1}) \leq \delta$ with a relatively small threshold. 
This is because the Kullback-Leibler divergence is purely information-theoretic and ignores the geometry of the distributions. In the next section, we will consider statistical distances that account for the underlying metric, such as optimal transport distances or kernel-based discrepancies.
The convergence to measures with \textit{equal} distributions is analyzed in Section~\ref{subsec:Lagrange:conv}.
\end{remark}

Before advancing, we emphasize that for any solution $\predw_\delta$ of Problem~\eqref{eq:prob:delta} and  $\predw_{\lambda}$ of Problem~\eqref{eq:prob:lambda}, functions $\pred_{\predw_\delta}$ and $\pred_{\predw_\lambda}$ are \emph{estimators} in the sense that they stem from empirical probability measure and therefore depend on the sample size $n$. To keep notation as light as possible, we do not indicate the dependency in $n$: the symbol $\widehat{\cdot}$ serves to remind the statistical nature of these regression functions. Statistical convergence will be addressed in Section~\ref{subsec:asymptotic:consistency:MAP}.

\subsubsection{Choices of discrepancies}\label{sec:discrepancies}

As mentioned above, the discrepancy $\disc$ needs to be differentiable to numerically solve Problem~\eqref{eq:prob:lambda}. Optimal transport losses, such as the Wasserstein distance, could be relevant candidates due to their sensitivity to the space's geometry (in contrast to, for instance, the Kullback-Leibler divergence) but are critically not differentiable in general and suffer from the curse of dimensionality. We consider two alternatives: a regularized version of the Wasserstein distance known as the Sinkhorn divergence and a kernel-based distance: the \emph{Maximum Mean Discrepancy (MMD)}. Another advantage of these two discrepancies is that they have a lighter computational cost than optimal transport distances. More precisely, between two discrete probability measure supported by, respectively, $n_0$ and $n_1$ points, they both require $\mO(n^0 n^1)$ operations compared to $\mO\left((n^0 + n^1) n^0 n^1 \log^2(n^0+n^1)\right)$ for optimal transport \citep{peyre2020ComputationalOptimal}.

\paragraph{Sinkhorn divergence.}
For $\varepsilon>0$, the Sinkhorn divergence between two probability measures $\nu^0$ and $\nu^1$ in $\mP(\R^p)$ is defined as
$\Sink(\nu^0,\nu^1) := 
\ot(\nu^0,\nu^1) - \tfrac{1}{2}\ot(\nu^0,\nu^0) - \tfrac{1}{2}\ot(\nu^1,\nu^1)$ \citep{peyre2020ComputationalOptimal},
where $\ot$ is the \emph{entropy-regularized optimal transport cost} given by
\begin{equation}
\label{eq:OT_epsilon}
\ot(\nu^0,\nu^1) \;:=\; 
\inf_{\gamma\in\Gamma(\nu^0,\nu^1)} 
\acc{ 
\int_{\R^p\times\R^p} C(w,w')\,\rmd\pi(w,w')
\;+\; \varepsilon\,\KL\big(\pi \,\big\|\, \nu^0\otimes \nu^1\big)
}.
\end{equation}
In~\eqref{eq:OT_epsilon}, $\KL(\cdot\|\cdot)$ denotes the Kullback–Leibler divergence, $\nu^0\otimes \nu^1 \in \mP \pat{\R^p \times \R^p}$ is the product measure of $\nu^0$ and $\nu^1$, and $C:\R^p \times \R^p \to \R_{+}$ is a measurable cost function, while $\Gamma(\nu^0,\nu^1)$ is the set of joint probability measure with, respectively, $\nu^0$ and $\nu^1$ as first and second marginals. From \citet[Theorem 1]{Feydy2019InterpOTMMD}, whenever $C$ is a Lipschitz cost function such that $\krnl_\epsilon(w, w') = \exp(-C(w, w')/\varepsilon)$ is a positive universal kernel, $\Sink$ defines a symmetric positive definite, smooth loss function that is convex in each of its input variables. In particular, $\Sink$ is a discrepancy function. The convexity of $\Sink$ w.r.t. each of its components implies from \citet[Theorem 25.5]{rockafellar1997ConvexAnalysis} that $\Phi_{\Sink} : \wbw= (\bw^0,\bw^1) \mapsto \Sink(\emP{\bw^0}, \emP{\bw^1})$ is differentiable almost everywhere, allowing to compute its gradient.

\paragraph{MMD distance.}
Given a kernel function $\krnl$ on $\R^p$, the MMD between $\nu^0$ and $\nu^1$ in $\mP(\R^p)$ is defined as the RKHS norm of the difference between the \emph{kernel mean embeddings}
$\int_{\R^p} \krnl(\cdot,w) \rmd \nu^0(w)$ and $\int_{\R^p} \krnl(\cdot,w') \rmd \nu^1(w')$ \citep{guilbart1979ProduitsScalairesLespace,simon-gabriel2023MetrizingWeak}. That is, $\mmd_\krnl(\nu^0,\nu^1) := \norm{\int_{\R^p} \krnl(\cdot,w) \rmd \nu^0(w) - \int_{\R^p} \krnl(\cdot,w') \rmd \nu^1(w')}_{\hilb_\krnl}$. Choosing $\krnl$ characteristic makes $\mmd_\krnl$ a distance over $\mP(\R^p)$. In practice, we employ a \emph{squared} MMD for a characteristic kernel as a discrepancy function $\disc$.

\section{Control of the Fairness Objectives}
\label{sec:control:fair:objective}

This section studies some theoretical properties of the MAP regression functions introduced in Section~\ref{sec:MAP:predictor}. More precisely, it provides control results on each of the fairness constraints of interest, namely \emph{statistical Parity} and \emph{disparate treatment}. First, it establishes a correspondence with fair kernel regression problems in an RKHS (Section~\ref{subsec:Correspondence:MAP:RKHS:sol}). Next, it quantifies the effects of the fairness-penalty weight on statistical parity (Section~\ref{subsec:Lagrange:conv}), and of the kernel correlation parameter on the disparate treatment (Section~\ref{subsec:disparate:treatment:control:rho}).

We point out that the number of observations $n$ is fixed throughout this section; we adress asymptotic properties and statistical consistency results as $n$ grows to infinity in Section~\ref{sec:asymptotic:analysis}.

\subsection{Kimeldorf--Wabha correspondences}
\label{subsec:Correspondence:MAP:RKHS:sol}

We present the following theorem, which formalizes the connection between our MAP estimators and RKHS solutions, thereby establishing a bridge between fair kernel learning methods~\citep{perez-suay2017FairKernel} and the Bayesian framework of fair GPs proposed in this paper. 

\begin{theorem}
\label{thm:MAP:RKHS}
Let $\kernel$ be a positive definite kernel. Under the same assumptions as Theorem~\ref{thm:MAP:comput}, the MAP estimators $\pred_{\predw_\delta}$ defined in~\eqref{eq:pred:sol} from solutions of~\eqref{eq:prob:delta} is exactly the set of solutions of the constrained problem:
\begin{equation}
\label{eq:RKHS:prob:const:delta}
\tag{$\mH$-Pb$_{\delta}$}
\begin{aligned}
\min_{f\in\hilb_\kernel \cap \solset_n}
& \qquad
\norm{f}_{\RKHS}^2 +
\tau^{-1} \sum_{i=1}^n(f(z_i)-y_i)^2.
\end{aligned}
\end{equation}
The set of functions $\pred_{\predw_\lambda}$ defined in~\eqref{eq:pred:lambda} from solutions of \eqref{eq:prob:lambda} is exactly the set of solutions of the penalized problem:
\begin{equation}
\label{eq:RKHS:prob:penalized:lambda}
\tag{$\mH$-Pb$_{\lambda}$}
\begin{aligned}
\min_{f\in\hilb_\kernel}
& \qquad
\norm{f}_{\hilb_\kernel}^2 +
\tau^{-1}\sum_{i=1}^n(f(z_i)-y_i)^2 +
\lambda\Phi_n(f).
\end{aligned}
\end{equation}
\end{theorem}

Note that \eqref{eq:RKHS:prob:penalized:lambda} can be regarded as a Tikhonov-regularized functional minimization problem (e.g.~\citet[Theorem 48]{berlinet2004ReproducingKernel}) with fairness constraint.
\begin{remark}\label{rk:correspondence:kernel:fairness}
The term $\Phi_n(f)$ in~\eqref{eq:RKHS:prob:penalized:lambda} quantifies empirically the dependence between the predictive algorithm $f(Z)$ and the protected attribute $S$. One could consider other measures of independence, like HSIC, which corresponds to a squared MMD between $\mL\left((f(Z),S)\right)$ and $\mL(f(Z)) \otimes \mL(S)$. Substituting our fairness penalty $\Phi_n$ term by an HSIC term, and using suitable value for $\tau$ and $\lambda$ (possibly depending on $n$) in~\eqref{eq:RKHS:prob:penalized:lambda} recovers the fair-learning problem from~\citet[Eq 1]{perez-suay2017FairKernel}. In their work, explicit solutions are derived in the case where the HSIC is generated by a finite-dimensional kernel. Our results shed light on their RKHS problem, which, by Theorem~\ref{thm:MAP:RKHS}, corresponds to the MAP of a constrained GP $\cGP$, where the discrepancy $\disc$ is defined as the HSIC between the empirical distributions of $(f(Z),S)$ and $\mL(f(Z)) \otimes \mL(S)$ and one could use their closed form formulas~\citep[Section 2.3]{perez-suay2017FairKernel} as solutions for our MAP estimators~\eqref{eq:map:pred}.
\end{remark} 

Interestingly, Theorem~\ref{thm:MAP:RKHS} extends the Kimeldorff-Wahba correspondence established by \citet{kimeldorf1970CorrespondenceBayesian} in the context of GP regression, and later generalized by \citet{bay2016GeneralizationKimeldorfWahba} to GP regression under global convex functional constraints.
Theorem~\ref{thm:MAP:RKHS} also serves as a formal basis to prove other theoretical properties of the MAP estimators. In the following sections (Sections~\ref{subsec:Lagrange:conv}, \ref{subsec:disparate:treatment:control:rho}  and~\ref{subsec:asymptotic:consistency:MAP}), we study the behavior of the solution set
\begin{equation}
\label{eq:minimizer:lambda:rho:tau:n}
\argmin_{f\in\hilb_{\kernel}}\,
 \tau_n \norm{f}_{\hilb_{\kernel}}^2 +
\frac{1}{n}\sum_{i=1}^n(f(z_i)-y_i)^2 +
\lambda_n \Phi_n(f)
\end{equation}
as some of its parameters change. Notably, this solution set depends on the choice of a kernel function $\kernel$ entailing a RKHS $\RKHS$, of a parameter $\tau_n > 0$ corresponding to the noises' variance in the GP perspective, of a weight $\lambda_n \geq 0$ governing the importance of the penalty, and of a sample size $n$. In specific circumstances, we allow some parameters to vary with $n$, like using $\tau_n$ instead of $\tau$.

\subsection{Promoting statistical parity through penalization}
\label{subsec:Lagrange:conv}
In this section $\tau$ and $n$ are fixed. We turn to studying the influence of the fairness-penalty weight $\lambda$ on the solution set $\mG_\lambda$. In particular, we investigate the convergence, as $\lambda$ increases, of the set of penalized predictors $\mG_\lambda$ toward the set of (empirically) exactly-fair $\mG_\infty$ regression functions, defined by
\begin{align*}
\mG_\lambda&:= \argmin_{f \in \RKHS}\;
\norm{f}_{\RKHS}^2 +
\tau^{-1}\norm{f(\bz)-\by}^2_{\bI_n} +
\lambda\Phi_n(f), \\
\mG_\infty&:= \argmin_{f \in \mathfrak{F}_n^0\cap \RKHS}\;
\norm{f}_{\RKHS}^2 +
\tau^{-1}\norm{f(\bz)-\by}^2_{\bI_n}.
\end{align*}

To this end, we introduce the set of outcome realizations $\wbw = (\bw^0, \bw^1) \in \R^{n_0+n_1}$ producing equal empirical measures $\emP{\bw^0}$ and $\emP{\bw^1}$ once split into an $n_0$-sample and an $n_1$-sample. It is formally defined as
\[
\equalizvect := \{\wbw = (\bw^0, \bw^1) \in \R^{n_0+n_1} : \emP{\bw^0} = \emP{\bw^1}\},
\]
where $n_0 + n_1 = n$. As discussed below, the structure of this set depends on the balance between $n_0$ and $n_1$, which is why we highlight this dependence in the notation. Note that $f_\sharp P^0_{n_0} = f_\sharp P^1_{n_1}$ (that is, $f$ achieves exact statistical parity on empirical data) if and only if $(f(\bz^0_1), \ldots, f(\bz^0_{n_0}), f(\bz^1_1), \ldots, f(\bz^1_{n_1})) \in \equalizvect$. As such, $\equalizvect$ is the set of outcome values that make a function meet statistical parity.

As proved in \cref{thm:convergence:langrange:minimizer} below, convergence can be obtained when the discrepancy $\disc (\emP{\bw^0}, \emP{\bw^1})$ controls the distance of $\bw$ to $\equalizvect$. Formally, consider the following condition: there exist positive constants $\alpha$ and $\beta$ such that
\begin{equation}
\label{eq:disc:control:norm}
\disc \pat{\emP{\bw^0}, \emP{\bw^1}} \geq \alpha d_1 \pat{\wbw, \equalizvect}^\beta, \qquad \text{for all} \ \bw\in \R^{n_0+n_1},
\end{equation}
where $d_1$ is the distance induced by $\norm{\cdot}_1$. 
The next lemma provides a geometric characterization of this distance.

\begin{lemma}
\label{lem:equiv:dist}
Let $d_1$ be the distance induced by the norm $\norm{\cdot}_1$ on $\R^n$ and introduce the greatest common divisor of $n_0$ and $n_1$,  $v:=\gcd(n_0,n_1)$. For any pairs of vectors $(\bw^0,\bw^1)\in \R^{n_0+n_1}$, the following equality holds
\begin{equation}
\label{eq:distance:1:equaliz}
d_{1}((\bw^0,\bw^1), \equalizvect) = \inf_{\br\in \R^v} \; n_0\wass_1(\emP{\bw^0}, \emP{\br})+ n_1\wass_1(\emP{\br}, \emP{\bw^1}).
\end{equation}
\end{lemma}
When $n_0$ divides $n_1$, taking $\br=\bw^0$ in \eqref{eq:distance:1:equaliz} yields
$d_1(\bw, \equalizvect) \leq n_1 \wass_1(\emP{\bw^0},\emP{\bw^1})$,
with equality when $n_0=n_1$. Consequently, condition \eqref{eq:disc:control:norm} is satisfied whenever $\disc$ controls the Wasserstein distance $\wass_1$.
While this control has been studied for MMD distances \citep{vayerControllingWassersteinDistances2023}, comparable results are --- to the best of our knowledge --- currently unavailable for the Sinkhorn divergence. 
Nonetheless, we believe it natural to consider \eqref{eq:disc:control:norm} as an assumption in the theorem below, which shows the convergence of the minimizers as $\lambda$ tends to infinity.

\begin{theorem}
\label{thm:convergence:langrange:minimizer}
Suppose that $\disc$ satisfies~\eqref{eq:disc:control:norm} for some real numbers $\alpha, \beta>0$. Then, there exist $C, D, D' > 0$ such that
\begin{itemize}
\item if $\beta > 1/2$ and $\lambda > D$, then
\[
\hausdorff{d}_{{\RKHS}}(\mG_\lambda, \mG_\infty) := \sup_{f \in \mG_\lambda}\inf_{g \in \mG_\infty} \norm{f-g}_{\RKHS} 
\leq\  C \lambda^{-1/(2\beta - 1)} ,
\]
\item if $\beta \leq 1/2$ and $\lambda > D'$, then $\mG_\lambda \subset \mG_\infty$.
\end{itemize}
The three constants $C$, $D$, and $D'$ are all independent of $\lambda$ and all dependent on $\alpha$, $\beta$, $\kernel$, $\bGamma$, $\bz$, $\by$, $n_0$ and $n_1$.
\end{theorem}
The second condition on $\beta\leq 1/2$ seems appealing as one could always reach this inequality taking good power of $\disc^\gamma$ whenever $\disc$ satisfies~\eqref{eq:disc:control:norm}.
The equalizing set may nevertheless be restrictive (recall that when $\gcd(n_0,n_1)=1$, it reduces to functions constant on $\acc{z_1,\dots,z_n}$ \citep[Proposition 17]{delara2025NonconvexityPushForward}). Moreover, asking $\disc$ to be differentiable also prevents from reducing the exponent $\beta$ by replacing $\disc$ with $\disc^\gamma$ for $\gamma<1$.
Proofs of Lemma~\ref{lem:equiv:dist} and Theorem~\ref{thm:convergence:langrange:minimizer} are postponed to Appendix~\ref{appendix:Lagrange:minimizer}.

\subsection{Mitigating disparate treatment through kernel correlation}
\label{subsec:disparate:treatment:control:rho}

In Section~\ref{subsec:no:disparate:treatment}, we discussed how modeling choices, through the design of the kernel function, could determine the level of disparate treatment of an interpolating GP (regarded as a \emph{random} regression function) or as its mean function. In practice, we do not work with such objects, but rather with a MAP-based regression function derived from a constrained GP---which is not Gaussian in general. As such, the relation between the design of $\kernel$ and the disparate treatment of $\pred$ is not straightforward. The next proposition clarifies this relation.

\begin{proposition}
\label{prop:disparate:conv}
Let $(\bz,\by) \in \mZ^n\times \R^n$ be a dataset, $\kernel^\rho$ be a strictly positive kernel with form $\kernel_\mX \otimes \kernel^\rho_\mS$ where $\rho >0$ as in \eqref{eq:kernel:rho}, and define for $\tau,\lambda >0$ the solution set
\[
\mG_\rho := \argmin_{f\in\hilb_{\kernel^\rho}}\,
\tau \norm{f}_{\hilb_{\kernel^\rho}}^2 +
\frac{1}{n}\norm{f(\bz)-\by}_{\bI_n}^2 +
\lambda \Phi_n(f).
\]
Then, for all $\pred \in \mG_\rho$, $\pred_\rho(\cdot,0)$ and $\pred_\rho(\cdot,1)$ belong to $\hilb_{\kernel_\mX}$. Moreover, there exists a constant $A$, independent of $\rho$, such that
\begin{equation}
\label{eq:disp:L1}
\norm{\pred_{\rho}(\cdot, 0)-\pred_{\rho}(\cdot,1)}_{\hilb_{\kernel_\mX}}
\leq |1-\rho|A.
\end{equation}
The constant $A$ depends on the covariance kernel $\kernel$, the observations $(\bz,\by)$, the regularizing parameter $\tau$, the discrepancy $\disc$ and the constant $\lambda$.
\end{proposition}
The proof is delayed to Appendix~\ref{Appendix:disparate:conv}. Note that this result is similar to the one obtained in Section~\ref{subsec:no:disparate:treatment} for the conditional mean without fairness constraints. It means that differences between group-wise predictions are explicitly controlled by the kernel parameter $\rho$, which represents the supposed correlation between observations of $Y$ given $X=x$ across the groups $S=0$ and $S=1$. If $\rho=1$, then $\pred$ satisfies no disparate treatment. As $\rho$ decreases towards $-1$, one tolerates larger disparate treatments. We also point out that, when $\kernel_\mX$ is bounded, Proposition~\ref{prop:disparate:conv} furnishes, through the inequality $\norm{\cdot}_\infty \leq \sup_{x\in \mX} \sqrt{\kernel_\mX(x,x)}\norm{\cdot}_{\RKHS}$, a uniform bound on treatment discrepancy for individuals sharing the same covariate $x\in\domain$.

\section{Asymptotic Results and Consistency Theorems}
\label{sec:asymptotic:analysis}

This section establishes asymptotic results as $n$ tends to infinity. They are divided in two parts. 
The first focuses on the asymptotic properties of the empirical penalized MAP objective, it demonstrates almost sure convergence to the population loss and derives under stronger assumption on the target function that the expected uniform error is bounded by a term of order $n^{-1/2}$. Based on the almost sure convergence result it demonstrates that every empirical MAP minimizer approaches the set of population minimizers in the RKHS norm.
The second part establishes the asymptotic convergence of noise variance likelihood maximizers to the minimum population squared loss over the fair functions in the support of the prior. This result requires additional localization and density assumptions. 

\paragraph{Settings.} Recall $Z=(X,S)$ and $z_i=(x_i,s_i)$, $\mZ=\mX\times\{0,1\}$ where $\mX$ is a compact subset of $\R^d$. Moreover, $\kernel$ is a positive definite kernel on $\mZ$ with associated $\RKHS$. We write $\Phi_n$ and $\Phi$ the empirical and population fairness penalties defined~\eqref{eq:Phi}.
In this section, $\tau>0$.
For i.i.d. observations $\acc{z_i}_{i=1}^n$, define the square loss and its empirical counterpart
\begin{equation}\label{eq:square:loss}
\mQ(f)\;:=\Esp\cro{\pat{Y-f(Z)}^2}, \qquad
\mQ_n(f)\;:=\frac1n\sum_{i=1}^n(y_i-f(z_i))^2.
\end{equation}

\paragraph{General Assumptions.} 
While specific assumptions will be added before the corresponding Theorems, we introduce the general assumptions we set on this section.
The first one gathers mild conditions on the data-generating process. 
\begin{assumption}[Data]\label{ass:data}
The data $\{(x_i,s_i,y_i)\}^n_{i=1}$ are composed of $n$ i.i.d. observations with law $\mL((X,S,Y))$. The support of $\mL(X)$ is included into a compact set $\mX \subset\R^d$ and $Y\in L^2(\Omega)$. The probabilities $\Prob(S=0)$ and $\Prob(S=1)$ are positive. 
\end{assumption}
It follows from the expression of the loss in~\eqref{eq:square:loss} that the minimal assumption on $Y$ for this loss to be well defined is that $Y\in L^2 (\Omega)$. 

The second assumption demands an additional property for the discrepancy function $\disc$, which is satisfied by both $\Sink$ and $\mmd_\krnl$ under smoothness conditions on $C$ and $\krnl$ (see the discussion in Appendix~\ref{subapp:condition:disc}).
\begin{assumption}[Discrepancy form]
\label{ass:discrepancy}
For every compact interval $I\subset\R$, there exist a nonempty class $\mG_I\subset \mC^q_{M_I}(I^2)$ for some constants $M_I>0$ and $q\geq 1$,\footnote{The set $\mC^q_{M_I}(I^2)$ is the class of $q$ times differentiable functions where the uniform norms of the derivatives are bounded by $M_I$, see Appendix~\ref{subapp:asymptotic:prelim} for a formal definition.} and constants $c_1,c_2,c_3$ such that, for any $\mu,\nu\in\mP(I)$,
\begin{equation}\label{eq:star:property}
\disc (\mu, \nu) = 
c_1 \sup_{f\in \mG_I} \int f \, \rmd (\mu\otimes\nu) + 
c_2 \sup_{f\in \mG_I} \int f \, \rmd (\mu\otimes\mu) +
c_3 \sup_{f\in \mG_I} \int f \, \rmd (\nu\otimes\nu).
\end{equation}
\end{assumption}
The third assumption consists in the differentiability of the kernel function $\kernel$.
\begin{assumption}[Kernel differentiability]\label{ass:kernel:diff}
The covariance kernel $\kernel$ has continuous mixed derivatives $D^{\balpha,\balpha}\kernel$ for $|\balpha|\leq k$, with $k\geq1$,\footnote{We write $D^{\balpha,\balpha}$ for $ \partial^{\alpha_1}_1\cdots \partial^{\alpha_d}_d \partial^{\alpha_1}_{d+1}\cdots \partial^{\alpha_d}_{2d}$.} on an open subset containing $\mX\times \acc{0,1}$.
\end{assumption}

\subsection{Asymptotic consistency of the MAP regression function}
\label{subsec:asymptotic:consistency:MAP}

As aforementioned, the penalized MAP regression function depends on the sample size $n$. We study its asymptotic behavior through the RKHS formulation of Theorem~\ref{thm:MAP:RKHS}. Throughout this subsection, $\tau_n$ denotes the regularization coefficient in~\eqref{eq:minimizer:lambda:rho:tau:n}. Assume the target distribution $Y\in L^2(\Omega)$. For a deterministic sequence $\tau_n>0$ converging to $\tau>0$ as $n$ tends to infinity and a fixed $\lambda>0$, we define the empirical and population losses as, respectively,
\begin{align}
\mR_n(f):=&\; \tau_n\norm{f}_{\RKHS}^2+\mQ_n(f)+\lambda\Phi_n(f), \label{eq:empiric:loss}\\
\mR(f):=& \; \tau\norm{f}_{\RKHS}^2+\mQ(f)+\lambda\Phi(f). \label{eq:asymptotic:loss}
\end{align}

We prove the convergence of $\mR_n$ to $\mR$ as $n$ tends to infinity under the previous assumptions. 
We require a strictly stronger hypothesis on $Y$ to derive control on the expected uniform error on $\mQ-\mQ_n$. 
\begin{assumption}[Target function]\label{ass:target}
There exist a bounded Borel function $f^\star$ and a random variable $\xi\in L^4(\Omega)$ such that $Y=f^\star(Z)+\xi$ and $\Esp[\xi\mid Z]=0$.
\end{assumption}

\begin{theorem}\label{thm:a.s.:conv:empiric:Loss}
Under Assumptions~\ref{ass:data}, \ref{ass:discrepancy}, and \ref{ass:kernel:diff}, for every $R>0$,
\begin{equation}\label{eq:a.s.:asympt:loss:conv}
\sup_{\norm{f}_{\RKHS}\leq R}|\mR_n(f)-\mR(f)|\conv{n}{\mathrm{a.s.}}0.
\end{equation}
If, in addition, Assumption~\ref{ass:target} holds and $\max(d/k,1/q)<2$, then there exists a finite constant $A_R$, independent of $n$, such that
\begin{equation}\label{eq:mean:asympt:bound}
\Esp\left[\sup_{\norm{f}_{\RKHS}\leq R}|\mR_n(f)-\mR(f)|\right]\leq R^2|\tau_n-\tau|+\frac{A_R}{\sqrt n}.
\end{equation}
\end{theorem}

The constant $A_R$ may depend on the covariance kernel and discrepancy regularity bounds, the domain $\mX$, the group probabilities $\Prob(S=s)$, $\lambda$, the norm  $\norm{f^\star}_\infty$ and the moments of the rest $\norm{\xi}_{L^4(\Omega)}$. In particular, the overall bound is of order $n^{-1/2}$ when $|\tau_n-\tau|=O(n^{-1/2})$. The proof controls the empirical squared loss and fairness penalty separately, accounting for the random group sizes $n_0$ and $n_1$.

We now turn to the minimizers. Since the fairness penalty is generally nonconvex, neither the empirical nor the population minimizer need to be unique. We therefore formulate consistency through the directional Hausdorff distance induced by the RKHS norm, which is a distance between sets.

\begin{theorem}\label{thm:conv:asympt:sol}
Suppose that Assumptions~\ref{ass:data}, \ref{ass:discrepancy}, and \ref{ass:kernel:diff} hold true. Let $\mG_n:=\argmin_{f\in\RKHS}\mR_n(f)$ and $\mG^\star:=\argmin_{f\in\RKHS}\mR(f)$. These sets are nonempty and
\[
\hausdorff{d}_{\RKHS}(\mG_n,\mG^\star):=\sup_{f\in\mG_n}\inf_{g\in\mG^\star}\norm{f-g}_{\RKHS}\conv{n}{\mathrm{a.s.}}0.
\]
\end{theorem}
The condition $\tau>0$ ensures boundedness of the minimizers in the RKHS. Uniform convergence of the losses, weak lower semicontinuity, and convergence of the RKHS norms then yield the stated strong consistency. This result does not assert symmetric Hausdorff convergence when $\mG^\star$ contains several functions. If $\mG^\star=\{f_\infty\}$, every choice $\widehat f_n\in\mG_n$ converges almost-surely to $f_\infty$ in the RKHS norm. The limit minimizes the regularized population loss~\eqref{eq:asymptotic:loss}; it need not coincide with the unconstrained regression function $f^\star$. The proofs are given in Appendix~\ref{appendix:asympt:res}.

\subsection{Consistency of noise variance estimation by maximum likelihood}
\label{subsec:asymptotic:consistency:tau}

We now study the marginal-likelihood approach introduced in Section~\ref{subsec:UQ:methodology}. Beforehand, we briefly specify the setting that renders the maximum-likelihood estimation well-posed. We refer to Section~\ref{sec:asympt:tau:proof} for detailed proofs.

From Assumption~\ref{ass:kernel:diff}, the GP $W\sim\mGP(0,\kernel)$ have almost-surely continuous sample paths as a consequence of~\citet[Theorem~1.4.1]{adler2007random}. This implies through \citet[Lemma~5.1]{vaart2008ReproducingKernel} that $\supp\mL(W)=\overline{\RKHS}^{\,\|\cdot\|_\infty}$. Then, we define the Banach space $(\B,\|\cdot\|_\B)$, with $\B:=\supp\mL(W)=$ and $\|\cdot\|_\B:=\|\cdot\|_\infty$, representing the space of realizations of $W$. In the following we will denote by $\Pi:=\mL(W)$ the probability measure induced by $W$ on $\B$. The admissible sets of solutions will be subsets of $\B$, namely:
\begin{equation}\label{eq:solset:Banach}
\solset_n:=\{f\in\B:\Phi_n(f)\leq\delta\}, \qquad
\solset:=\{f\in\B:\Phi(f)\leq\delta\}.
\end{equation}
When $\disc$ satisfies Assumption~\ref{ass:discrepancy},  the conditional priors $\Pi_{\solset}:=\Pi(\cdot\mid\solset)$ and $\Pi_{\solset_n}:=\Pi(\cdot\mid\solset_n)$ are well defined (see Lemma~\ref{lem:conditional_measures}). Moreover, the marginal likelihood~\eqref{eq:likelihood} admits the representation through the Pettis integral~\citep{talagrandPettisIntegralMeasure1984} (see Proposition~\ref{prop:laplace}):
\[
L_n(\tau)=(2\pi\tau)^{-n/2}\int_{\B}\exp\left(-\frac{n\mQ_n(f)}{2\tau}\right)\,\rmd\Pi_{\solset_n}(f).
\]
Set $\ell_n(\tau):=n^{-1}\log L_n(\tau)$, and 
\begin{equation}\label{eq:a_n:tau:star}
a_n:=\inf_{f\in\solset_n}\mQ_n(f),\qquad \tau^\star:=\inf_{f\in\solset}\mQ(f).
\end{equation}
We impose two additional assumptions. The first is a localization assumption on the minimizers of $a_n$. 
\begin{assumption}[Localization]
\label{ass:min:localization}
There exists an increasing sequence $(\mK_m)_{m\geq1}$ of compact subsets of $\B$, star-shaped about zero, containing zero, and with dense union. 
In addition, assume that there exist an integer $m_0\geq1$ and nonnegative numbers $e_n\conv{n}{}0$ such that, 
\begin{equation}
\label{eq:minimizer:localization}
\inf_{f\in\solset_n\cap\mK_{m_0}}\mQ_n(f)\leq a_n+e_n, \qquad \text{almost-surely for all sufficiently large $n$.}
\end{equation}
\end{assumption}

\begin{remark}\label{rem:localization}
While Proposition~\ref{prop:GP:compacts} supplies a family of compact sets that is dense in $\mC(\mZ)$, the localization in~\eqref{eq:minimizer:localization} of the minimizers on one compact $\mK_{m_0}$ is a crucial point for proving the almost sure convergence $a_n \conv{n}{} \tau^\star$. We neither managed to prove nor overcome this assumption.
\end{remark}
The second is an additional assumption on $\Phi$ or equivalently on $\disc$ asking for density of the strict sub-level sets.
\begin{assumption}[Strict sublevel set density]
\label{ass:strict:sublevelset:density}
Let $(\mK_m)_m$ be the sequence of compact subsets in Assumption~\ref{ass:min:localization}. We assume that the level set $\solset$ satisfies the strict sublevel set density property: 
\begin{equation}
\label{eq:density:sublevelset}
\overline{\mathfrak{F}^{<\delta} \cap \mK_m}^{\mK_m} \supset \solset\cap \mK_m, \qquad m\geq 1,
\end{equation}
where $\mathfrak{F}^{<\delta} := \Phi^{-1}(-\infty, \delta ))$ in the context of~\eqref{eq:solset}.
\end{assumption}

\begin{remark}\label{rem:sublevel}
Assumption~\ref{ass:strict:sublevelset:density} is relevant in real-world scenarios, since Lemma~\ref{lem:a.e.:inf:cont} implies that the inclusion in~\eqref{eq:density:sublevelset} holds true except for a countable numbers of $\delta$. Moreover, if the discrepancy satisfies the following \emph{scale consistent condition}:
\[
\disc((\lambda Id)_\sharp \mu, (\lambda Id)_\sharp \nu) < \disc(\mu,\nu), \qquad \forall \mu \neq \nu \in \mP(\R), \, 0 \leq \lambda <1,
\]
Assumption~\ref{ass:strict:sublevelset:density} holds true for any $\delta>0$. It is easy to show that Wasserstein metrics $\wass_C$ satisfy this property whenever the cost satisfies: $ C(\lambda \,\cdot, \lambda \,\cdot) < C( \cdot, \cdot)$ for $0\leq \lambda<1$ with equality only on the diagonal. Note that the scale consistent condition seems to be a natural one because it makes the sets $\solset$ and $\solset_n$ be star shaped at $0$ for any $\delta>0$ as it is the case for the space $\mathfrak{F}^0$ as demonstrated in~\citet{delara2025NonconvexityPushForward}.
\end{remark}

\begin{theorem}\label{thm:consistency:tau}
Suppose that Assumptions \ref{ass:data}, \ref{ass:discrepancy}, \ref{ass:kernel:diff}, \ref{ass:min:localization}, and \ref{ass:strict:sublevelset:density} hold, suppose that $\tau^\star>0$, and let  $T_n:=\argmax_{\tau>0}L_n(\tau)$. Then, $T_n$ is almost-surely nonempty and compact, and
\[
d_{\abs{\cdot}}\pat{T_n,\acc{\tau^\star}}:=\sup_{\widehat\tau\in T_n}|\widehat\tau-\tau^\star|\conv{n}{\mathrm{a.s.}}0.
\]
\end{theorem}

Note that $\tau^\star$ is the sum of the $L_2(\Omega)$ distance of the target function to the space of $\delta$-fair functions and of the uncertainty over observations: writing $f^\star(Z)=\Esp[Y\mid Z]$ and $\xi=Y-f^\star(Z)$ leads to
\[
\tau^\star=\inf_{f\in\solset}\Esp[|f(Z)-f^\star(Z)|^2] + \Esp[\xi^2].
\]
Thus, $\tau^\star$ includes the irreducible prediction error and the approximation error associated with the fairness constraint and prior support. We point out that the above theorem concerns the marginal-likelihood maximizers; it does not establish consistency of the proxy in~\eqref{eq:heuristic:tau:n}.

\section{Numerical Experiments}
\label{sec:Numeric}
This section focuses on the numerical implementation of our framework. Section~\ref{subsec:method} introduces the methodology employed in the experiments from Section~\ref{subsec:benchmark}, which benchmark our regression approach against established fair-regression techniques on typical datasets from the fairness literature. 
Appendix~\ref{app:sampling_posterior} presents an exploratory computational approach to estimating predictive uncertainty. The code is available at \url{https://github.com/MathisDeronzier/Fair-Gaussian-Predictors}.

\subsection{Methodology}\label{subsec:method}
In all experiments, we collect a test set $\mT = \acc{(x_i,s_i,y_i)}_{i=1}^{\ntest}$ and partition it into two subsets $\mT= \mT^0\cup \mT^1$ where $\mT^s$ consists of observations in $\mT$ with sensitive attribute $s_i=s$. To estimate the accuracy of the MAP estimator $\pred_{\lambda}$, we use the empirical \emph{mean square error} (MSE):
\[
\MSE\,(\pred_\lambda):=\frac{1}{\ntest} \sum_{(x,s,y)\in \mT}(y-\pred_\lambda(x,s))^2.
\]
We measure the violation of the statistical-parity constraint via the empirical \emph{Kolmogorov-Smirnov distance} (KS):
\begin{align*}
\KS\,(\pred_\lambda) := \norm{F_{\lambda, 0}- F_{\lambda,1}}_{\infty}, \qquad  
F_{\lambda, s}(t) :=\frac{1}{\abs{\mT^s}}
\sum_{(x,s,y)\in \mT^s} \Ind_{\acc{\pred_\lambda(x,s)\leq t}},
\end{align*}
and the disparate treatment is quantified through:
\[
\disp (\pred_\lambda) := \frac{1}{\ntest} 
\sum_{i\in [\ntest]}\pat{\pred(x_i,0) - \pred(x_i,1)}^2 .
\]

\paragraph{GP modeling.}
Given two points $(x,s)$  and $(x',s')$ in $\domain \times \mS$, the kernels we will consider are defined as in~\eqref{eq:kernel:X:S}. Recall that we impose $\kernel^\rho_\mS(0,0)=\kernel^\rho_\mS(1,1) = 1 $ and $\rho:=\kernel^\rho_\mS(0,1) \in [-1,1]$. In particular, we will let $\rho \in \acc{-1,-0.9,0,0.9,1} \cup \acc{\rho^\star}$, with $\rho^*$ being the value obtained through maximum likelihood.
The kernels we consider for modeling the covariance of GPs are tensor products of correlation kernels implemented using functions from the library \emph{GPyTorch}~\citep{gardner2021GPyTorchBlackbox}. In particular, we write $x=(u,v)$, where $u \in \R^p$ is the vector of continuous attributes and $v \in \mA_1 \times \cdots \times \mA_q$ is the vector of categorical attributes. For continuous attributes, we use the one-dimensional Matérn kernel with regularity parameter $\nu=5/2$:
\begin{equation}\label{eq:kernel:mat}
k_{\mathrm{cont}}(u,u')
=
\left(1+\sqrt5r+\frac53r^2\right)e^{-\sqrt5r}, \qquad r := r(u,u') =
\sqrt{\sum_{j\in [p]}
\frac{(u_j-u_j')^2}{\ell_j^2}}, \quad \ell_j>0.
\end{equation}
For the categorical attributes, we employ a product of compound symmetry kernels of the form given in~\eqref{eq:kernel:rho}, with the same correlation hyperparameter $\widetilde{\rho} \in [-1,1]$. For $v=(v_1,\ldots,v_q)$ and $v'=(v'_1,\ldots,v'_q)$, this gives
\begin{equation} \label{eq:categorical:kernel}
k_{\mathrm{cat}}(v,v')= \widetilde{\rho}^{-\mH(v,v')}, \qquad \mH(v,v')= \sum_{i=1}^q \Ind_{\acc{v_i\neq v'_i}}.
\end{equation}
The kernel on $\mX$ is then defined in the following way
\begin{equation}\label{eq:kernel:gen}
\kernel_{\mX} ((u, v), (u',v'))= \sigma^2  k_{\mathrm{cont}}(u,u') k_{\mathrm{cat}}(v,v').
\end{equation}
To summarize, the hyperparameters of the GP model are: the noise variance $\tau$, the disparate-treatment correlation parameter $\rho$, the total variance parameter $\sigma^2$, the correlation term $\widetilde{\rho}$ for categorical variables, and the lengthscale parameters $\ell_j$. We gather them in a hyperparameter vector $\bTheta:=(\tau, \rho, \sigma, \widetilde{\rho}, \ell_1, \cdots, \ell_p)$ and define $K_{\bTheta}:= K_{\mX}\otimes K^{\rho}_{\mS}$. Note that we may fix the hyperparameter $\rho$ in our experiments. Estimation of $\bTheta$ follows a two-stage procedure. First, estimate $\bTheta^*$ by maximum likelihood methods without the constraints~\citep[Section 5.4.1]{rasmussen2008GaussianProcesses}. Then re-estimate $\widehat \tau$ with the second-stage methodology from Section~\ref{subsec:UQ:methodology}. This requires an estimation of $f^\star$, defined as $f^\star = \E[Y \mid Z=\cdot]$, to plug into the expression for $\widehat{\tau}$ from \eqref{eq:heuristic:tau:n}. In practice, we rely on $\widehat{f}^\star := \E[W_{\bTheta^*}(\cdot) \mid W_{\bTheta^*}(\bz) + \bepsilon = \by]$, where $W_{\bTheta^*} \sim \mGP(0, \kernel_{\bTheta^*}\otimes K^{\rho^*})$. The final selection of hyperparameters is $\widehat{\bTheta}:=(\widehat \tau, \rho^*, \sigma^*, \widetilde{\rho}^*, \ell^*_1, \cdots, \ell^*_p)$.

\paragraph{Data preprocessing.}
We process each covariate so that it belongs to $[0,1]$. The procedures used to derive the sensitive attribute are specified separately for each dataset, and the associated outputs $\by$ are always rescaled to range in $[-1, 1]$ (except when evaluating MSEs, where we further rescale to $[0,1]$). This centering condition notably serves to accurately estimate the correlation hyperparameter $\rho$.

\paragraph{Penalty range.}
As discussed in Section~\ref{subsubsec:Penalized minimization problem}, one needs to choose a range of $\lambda$ to set the penalized Lagrangian function to be minimized~\eqref{eq:prob:lambda}.
For each minimization, we define $\lambda_0, \cdots, \lambda_m$ by $\lambda_{j}:=\norm{\bGamma^{-1}}_{\operatorname{Frob}} \exp\pat{t_j}$, $t_j := \tfrac j{m-1}(b-a)$, where $\bGamma:= (K_{\bTheta^*}(\bz,\bz) + \widehat{\tau}\bI_{\ntest})^{-1}$ and where $\norm{\cdot}_{\operatorname{Frob}}$ is the Frobenius norm.
The values of $a$ and $b$ will be indicated below.
The norm scaling is a way to balance weight penalties in~\eqref{eq:prob:lambda} across datasets. In the following, we denote by $[a,b]_{m} := \acc{t_0,\ldots, t_m}$ the set of equally spaced partition points.

\begin{remark}[A common noise variance estimate across penalty values]
\label{rk:1:rho:many:lambda}
Each penalty value $\lambda$ corresponds to a fairness tolerance $\delta$ through~\eqref{eq:lambda:rho}. We point out that the target noise variance $\tau^\star$ in~\eqref{eq:a_n:tau:star} depends on this tolerance. This means that, ideally, analysts should estimate a different $\widehat{\tau}$ for every penalty value $\lambda_j$. In our experiments, we rely on the same estimate for two reasons. First, estimating the noise variance separately for each $\lambda_j$ would substantially increase the computational cost. Second, our main objective amounts to assessing how closely the regression function approaches statistical parity as the penalty increases. As $\lambda \to \infty$, the corresponding tolerance satisfies $\delta \to 0$. The estimator $\widehat{\tau}$ in~\eqref{eq:heuristic:tau:n} is based on the risk under exact statistical parity and thus reflects this limiting regime.
\end{remark}

\paragraph{Discrepancy measures for statistical parity.}
We rely on the squared empirical MMD with a sum of two one-dimensional Matérn-\(5/2\) kernels whose lengthscales are selected from the posterior mean using a median heuristic, \[
\kappa=r_{2h}+r_{h/2},
\qquad
h=\sqrt{\frac12\operatorname{median}
\acc{(y_i-y_j)^2:i>j,\ \mu_i\neq\mu_j}}.
\]
We also use the (debiased) Sinkhorn divergence implemented in the \emph{GeomLoss} package \citep{Feydy2019InterpOTMMD} with cost function $(y,y') \mapsto \abs{y-y'}^2/2$ and entropic regularization parameter $\varepsilon=0.0025$.

\paragraph{Prediction with a pseudo-inverse.}
In the specific cases where $\rho\in \acc{-1,1}$, the inverse of the matrix $\kernel^\rho(\bz,\bz)$ may be ill-defined. We address this issue by adapting the formula of the MAP regression function~\eqref{eq:map:pred} by substituting the pseudo-inverse for the inverse, leading to the formula: $\pred_\predw(\cdot) = \kernel^\rho(\cdot,\bz) \kernel^\rho(\bz,\bz)^{\dagger}\predw$.

\subsection{Applications to classical benchmark datasets}\label{subsec:benchmark}
A synthetic-dataset experiment can be found at~\href{https://github.com/MathisDeronzier/Fair-Gaussian-Predictors/tree/main/notebook}{github/notebook}. This section focuses on typical benchmark datasets from the fairness literature.
More precisely, we evaluate our method on four datasets: \textit{Communities \& Crime} (CRIME)~\citep{redmondDatadrivenSoftwareTool2002}, \textit{Law School} (LAW)~\citep{wightman1998lsac}, \textit{Student Performance} (STUD)~\citep{cortez2014student_data}, and \textit{Correctional Offender Management Profiling for Alternative Sanctions} (COMPAS)~\citep{angwin2016compas}. To allow reproducibility of the experiments, the full code is available on~\href{https://github.com/MathisDeronzier/Fair-Gaussian-Predictors/tree/main/Datas_Scripts}{github/Datas\_Scripts}.
The main text reports results for all four datasets using the MMD, and Appendix~\ref{app:figures} reports the corresponding results using the Sinkhorn divergence. 

In exact GP regression, computing the inverse covariance matrix $\bGamma^{-1}$ for each hyperparameter evaluation costs $O(n^3)$ operations, where $n$ is the number of training observations. This cost makes it intractable to fit the model to the full training sets of the larger datasets (LAW and COMPAS). Our implementation uses exact GP regression without scalable approximations such as sparse GPs \citep{burt2020convergence}. For the larger datasets, we therefore use at most $5{,}000$ training observations and $5{,}000$ test observations per split.

\paragraph{Global interpretation.} The upcoming experiments illustrate the theoretical results obtained in Section~\ref{sec:control:fair:objective}, showing that our framework can control both fairness objectives: statistical parity (SP) and no disparate treatment (NDT). We observe that $\disp$ tends to $0$ as $\rho$ tends to $1$, with equality when $\rho=1$. Moreover, $\KS$ decreases with $\lambda$. 

The interactions between SP and NDT objectives depend on the dataset, leading to cases of competition and cases of symbiosis. Intuitively, if the groups admit similar distributions but the target function is such that $f^\star(\cdot,0) \neq f^\star(\cdot, 1)$, then SP and NDT are positively associated. Should the distributions differ across groups and the target function be such that $f^\star(\cdot,0) \approx f^\star(\cdot, 1)$, then improving one criterion might worsen the other. We point out that the real datasets at hand never exactly fall into either of the two previous settings.

More precisely, for a given penalty $\lambda$, we observe a significant loss of SP (evaluated through $\KS$) when imposing exact NDT ($\rho=1$) on the datasets CRIME  and COMPAS. On STUD, however, imposing exact NDT instead significantly improves SP without degrading the MSE.
Conversely, for a given $\rho<1$, increasing the penalty could increase $\disp$ on the CRIME and COMPAS datasets by up to a factor of about $10$, but it might also reduce $\disp$ on the LAW dataset by a factor of about $10$.
All in all, our numerical results underline that there is no typical strategy to handle both SP and NDT and that their mutual interactions might depend on the dataset.

On an interpretative level, we observed high correlation parameters ($\rho^\star \simeq 1$) on all datasets except LAW, for which the value was significantly lower. This might indicate a stronger impact of the sensitive attribute on the target outputs on this specific dataset.

\paragraph{Scope of the literature comparisons.} To evaluate the performance of our method on the fairness-accuracy (SP-MSE) tradeoff, we compare our results with those in~\citet[Table~1]{chzhen2020FairRegression} on the datasets CRIME, LAW and STUD. To assess performance when NDP is imposed, we use the results of~\citet[Tables~3 and~4]{lince2026geometryrelaxedfairregression} as baselines on the CRIME and LAW datasets.

We emphasize that differences in preprocessing, available covariates, and sample sizes further limit cross-paper comparisons, and the reported means and standard deviations alone do not establish statistical significance of the comparisons. We simply rely on these state-of-the-art values as a baseline for evaluating our results.
Nevertheless, when we compare our MSEs with MSEs reported in 
\cite{chzhen2020FairRegression,lince2026geometryrelaxedfairregression}, we have checked that they renormalize the outputs to $[0,1]$, similarly as us.

Regarding the SP-MSE tradeoff, we obtain better $\KS$ values on CRIME than~\citet[Table~1]{chzhen2020FairRegression}, but with bigger $\MSE$ values. On STUD, our best $\KS$ value also corresponds to the case of NDP. It is lower than the values of several baselines but remains above those of the best corrected predictors.

Baselines outperform our estimator on LAW. These poorer results might be explained the data-size limitation of our method, which led us to take only $18.6\%$ of the overall dataset as the training set, and the choice of the simple kernel~\eqref{eq:categorical:kernel} for categorical inputs.
There are no available comparisons for the dataset COMPAS.

\subsubsection{Communities \& Crime}
CRIME contains $1994$ U.S. communities described by socioeconomic and crime-related variables. The target is \texttt{ViolentCrimesPerPop}, a normalized measure of violent crime per population. Following the benchmark construction in~\citet{chzhen2020FairRegression}, we derive a binary sensitive attribute from the proportion of Black residents, using $S=0$ when \texttt{racepctblack}$\geq0.07$ and $S=1$ otherwise. The group sizes reported in that splitting are $970$ and $1024$.
We run the experiment on an AMD EPYC 7542 processor using 32 threads. With $1{,}395$ training and $599$ test observations, the running time was approximately $8{,}000$ seconds per split.

\begin{figure}[ht]
\centering
\setlength{\abovecaptionskip}{2pt}
\setlength{\belowcaptionskip}{0pt}
\includegraphics[width=\textwidth]{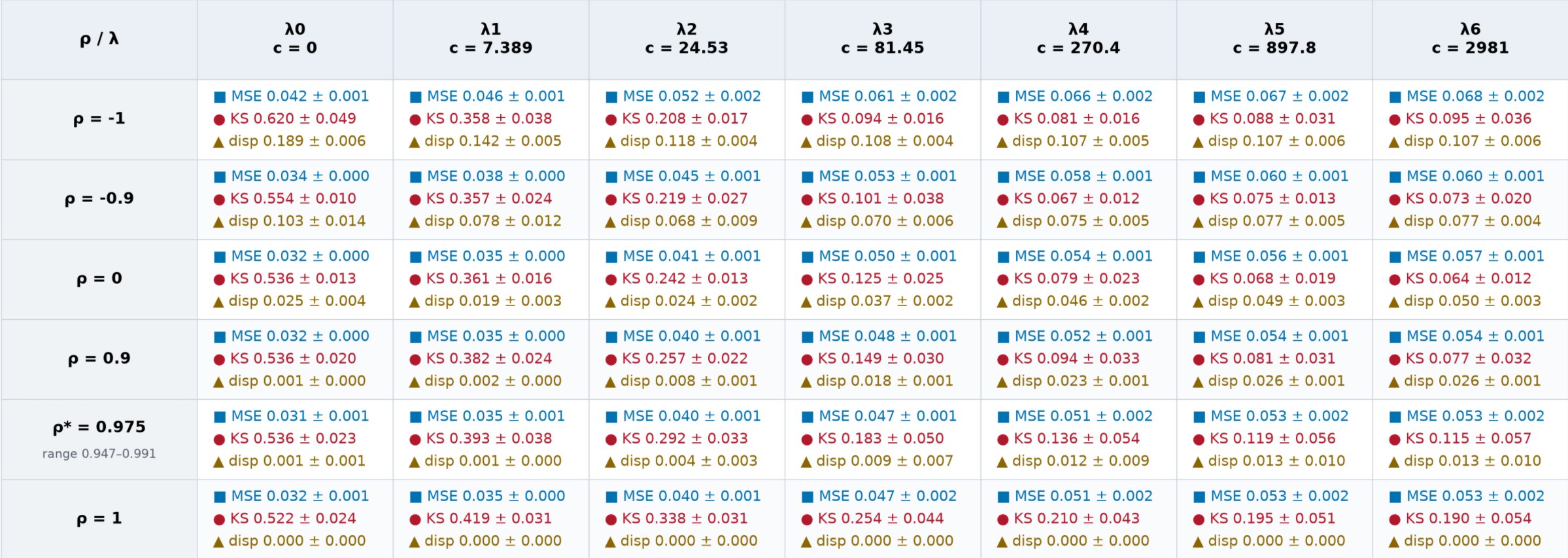}
\caption{(CRIME). Averaged $\MSE$, $\KS$, and $\disp$ plus standard deviation for the MMD-penalized MAP predictor on crossed values of $\rho$ and $\lambda_j$.  The columns correspond to $c_0=0$ and $c_j=\exp(t_j)$ for $t_j \in [2,8]_6$.}
\label{fig:CRIME:MMD}
\end{figure}
\paragraph{Interpretation.} Figure~\ref{fig:CRIME:MMD} displays a clear MSE--KS and Disp--KS trade-off. The smallest mean KS on the grid is $0.064\pm0.001$, obtained at $\rho=0$ and $\lambda_6$, with $\MSE = 0.057\pm0.001$ and disparate treatment $0.05\pm0.00$.
The estimated correlation $\rho^\star=0.975$ could indicate a weak dependence of the output on the sensitive attribute indicating that initial $\KS$ can be caused by different distributions on $\mX$.
On the last column, where taking $\rho\sim 1$ causes significant increment of the $\KS$, interestingly the MSE slightly decreases. This important increment could be a typical consequence of an ill-conditioned matrix. 

\paragraph{Comparison with published results.} Our minimum $\KS := 0.64 \pm 0.012$ is smaller than any value reported in~\citet[Table~1]{chzhen2020FairRegression}. Compared with the random forest (RF) estimator, which achieves the best $\MSE$--$\KS$ tradeoff, our predictor reduces the reported mean $\KS$ by approximately $17.5\%$, with a $60\%$ increase in $\MSE$.
For the specific case of SP with NDT the value of $\KS = 0.18\pm 0.07$ reported in~\citet[Table 4]{lince2026geometryrelaxedfairregression} is comparable with our value $\KS = 0.19 \pm 0.054$ for $\lambda_6$ and $\rho=1$.

\subsubsection{Law School (LAW)}
LAW is derived from the Law School Admission Council's National Longitudinal Bar Passage Study. The target is the standardized first-year average GPA (\texttt{ZFYA}). Because the
data exhibits racial imbalance (approximately $84.6\%$ White), we follow the standard practice and define the binary sensitive attribute $S$ as Non-White ($S = 0$) versus White ($S = 1$). We run the experiment on a NVIDIA A100 40GB with $5000$ training samples ($\sim 18.2\%$ of the dataset) and $5000$ test samples. The training time was approximately $4{,}100$ seconds per splits.

\begin{figure}[ht]
\centering
\includegraphics[width=\textwidth]{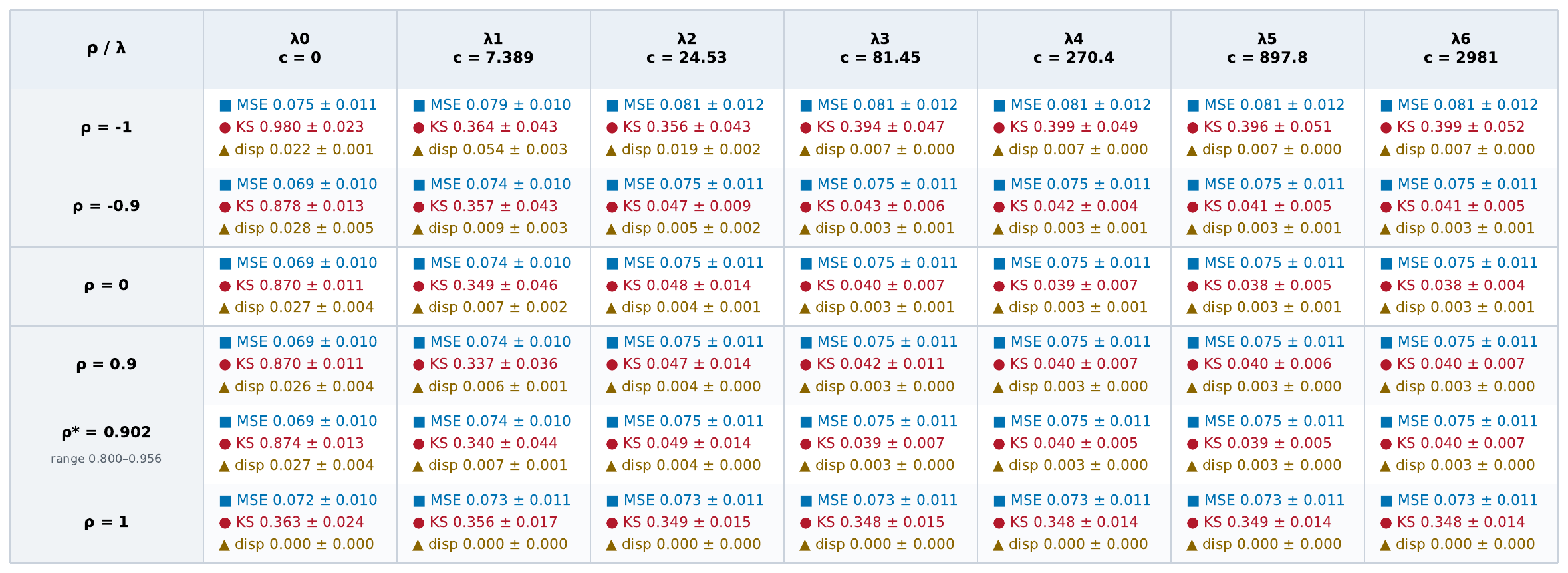}
\caption{(LAW). Averaged $\MSE$, $\KS$, and $\disp$ plus standard deviation for the MMD-penalized MAP-predictor on crossed values of $\rho$ and $\lambda_j$.  The columns correspond to $c_0=0$ and $c_j=\exp(t_j)$ for $t_j \in [2,8]_6$.}
\label{fig:law:mmd}
\end{figure}

\paragraph{Interpretation.}
Results in Figure~\ref{fig:law:mmd} exhibit the impact of reducing our training set to $5000$ observations leading to unstable hyperparameter calibration. The estimated correlation averages $\rho^\star=0.902$, with range $[0.800,0.956]$. Nonetheless, estimated values of $\rho^*$ seem to indicate a stronger impact of the sensitive attribute on the output than on the other benchmark datasets. 

\paragraph{Comparison with published results.}
Our $\MSE$--$\KS$ tradeoff is significantly worse than those of the baselines in~\citet[Table 1]{chzhen2020FairRegression}. This is arguably caused by the restriction to $18.2\%$ of the dataset for training. Moreover, because in this dataset the number of input variables is low ($6$), implementing a richer class of kernels for categorical variables could also be an interesting direction to improve the tradeoff.

\subsubsection{Student performance (STUD)}
 STUD records student achievement in two Portuguese secondary schools. The target is the final grade \texttt{G3}. The sensitive attribute is \texttt{sex}, encoded as $S=0$ for Female and $S=1$ for Male. 
\begin{figure}[ht]
\centering
\setlength{\abovecaptionskip}{2pt}
\setlength{\belowcaptionskip}{0pt}
\includegraphics[width=\textwidth]{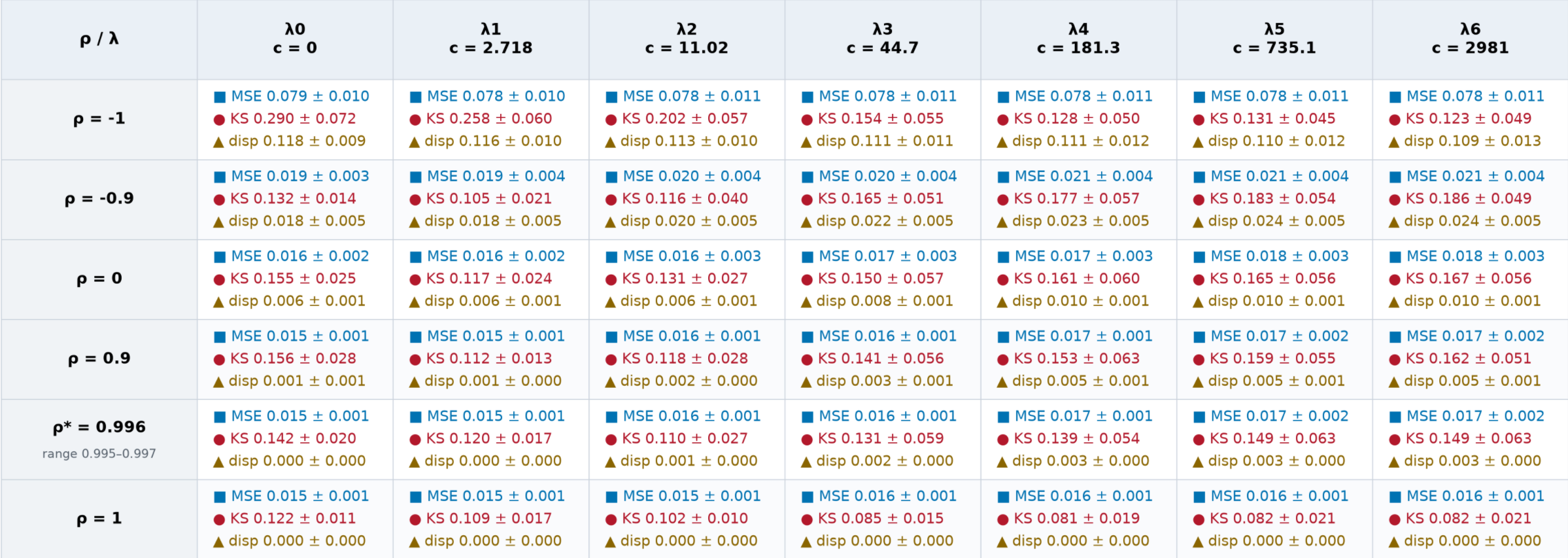}
\caption{(STUD). Averaged $\MSE$, $\KS$, and $\disp$ plus standard deviation for the MMD-penalized MAP predictor on crossed values of $\rho$ and $\lambda_j$.  The columns correspond to $c_0=0$ and $c_j=\exp(t_j)$ for $t_j \in [2,8]_6$.}
\label{fig:stud:mmd}
\end{figure}
\paragraph{Interpretation.} In Figure~\ref{fig:stud:mmd}, the fitted $\rho^\star=0.996$ with range $[0.995,0.997]$ is consistently close to one, and its unpenalized predictor has MSE $0.015\pm0.001$ with disparate treatment rounded to zero. This indicates a small impact of the sensitive attribute on the output. However, we emphasize again that no conclusion about the NDP of the target function can be drawn at this point

Interestingly, for this dataset, imposing NDT ($\rho=1$) preserves $\MSE$ and significantly improves the SP ($\KS$). In particular, at $c_6$, the estimated-correlation configuration yields $\KS= 0.149\pm 0.063$, compared with $0.82\pm0.021$ for $\rho=1$, while their MSE values remain close ($0.017$ and $0.016$). 

\paragraph{Comparison with published results.} Our smallest $\KS$ value of $0.082 \pm 0.021$ is lower than the values reported in~\citet[Table~1]{chzhen2020FairRegression} for all methods except RF+Agar and those proposed by the authors. 
Our main improvement on this dataset is therefore the favorable combination of $\MSE$ and $\KS$ under NDT, rather than the smallest KS in the literature. This dataset is not studied in~\citet{lince2026geometryrelaxedfairregression}.
 
\subsubsection{Correctional Offender Management Profiling for Alternative Sanctions (COMPAS)}
The COMPAS dataset contains demographic information, criminal histories, risk assessment scores, and two-year recidivism outcomes for defendants in Broward County, Florida. It is widely used to study algorithmic fairness in criminal justice.
In our analysis, we restrict the population to individuals recorded as African-American or Caucasian ($6{,}150$ individuals), encoded as $S=0$ and $S=1$, respectively.
The target is the binary indicator \texttt{two\_year\_recid}, treated as a numerical regression response. 
We retain $4{,}305$ observations for training and $1{,}845$ for testing. The training time on a NVIDIA A100 40GB was approximately $4{,}000$ seconds per split.
\begin{figure}[ht]
\centering
\includegraphics[width=\textwidth]{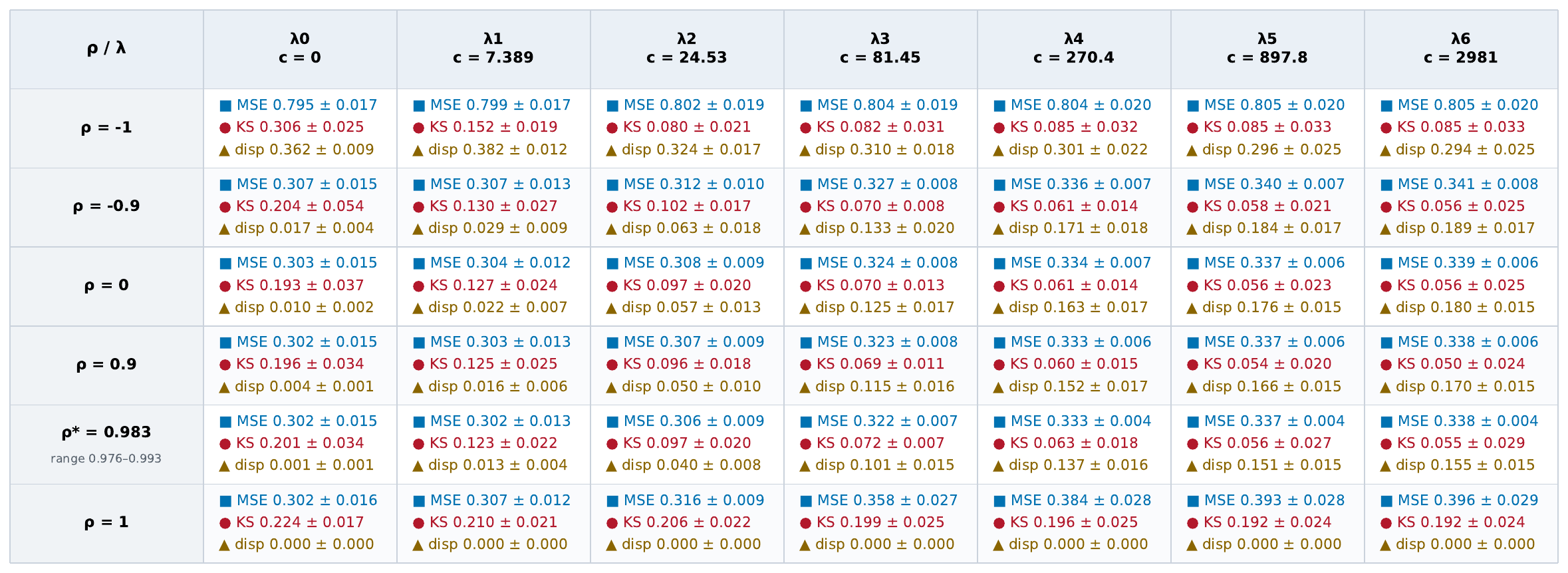}
\caption{(COMPAS). Averaged $\MSE$, $\KS$, and $\disp$ plus standard deviation for the MMD-penalized MAP predictor on crossed values of $\rho$ and $\lambda_j$.  The columns correspond to $c_0=0$ and $c_j=\exp(t_j)$ for $t_j \in [2,8]_6$.}
\label{fig:compas:mmd}
\end{figure}
\paragraph{Interpretation.} 
In Figure~\ref{fig:compas:mmd}, the estimated correlation $\rho^\star$ averages $0.983$, suggesting that the sensitive attribute has a small impact on the output. Without penalization, this configuration has $\MSE =0.302\pm0.015$, $\KS=0.201\pm0.034$, and $\disp=0.001\pm0.001$. For $\rho=0.9$, $\KS$ falls to $0.050\pm0.029$, while $\MSE$ increases to $0.338\pm0.004$ and $\disp$ to $0.155\pm0.015$. The SP correction therefore seems to compete with NDP on this dataset, as further corroborated by the increase in $\KS$ under exact NDP.

\paragraph{Comparison with published results.} Neither~\citet[Table~1]{chzhen2020FairRegression} nor the benchmark tables of~\citet{lince2026geometryrelaxedfairregression} provide an analysis for the COMPAS dataset. 

\subsubsection{Discussion}

To sum-up, we provide a Python package built on PyTorch and GPyTorch gathering the main tools to perform fair Gaussian regression.  The previous comparisons proved that, when the entire dataset is available, our method achieves a competitive tradeoff between SP, NDP and MSE compared to the state of the art. Moreover, all our design choices transparently control the different fairness objectives. 

The package integrates covariance modeling, hyperparameter estimation, fairness-penalized regression, and empirical evaluation.
Our Gaussian priors support mixed continuous and categorical inputs together with a binary sensitive attribute. Available covariance models include Matérn kernels, squared-exponential kernels, and GPyTorch kernels. Continuous variables can have individual lengthscale, while categorical variables are handled through compound-symmetry matching kernels with a shared correlation parameter. A separate parameter $\rho$ controls the covariance between the two sensitive groups. We integrate the estimation of the different hyperparameters through maximum likelihood optimization and possible multistart optimization using Sobol or Latin hypercube designs. The experimental pipeline also implements the proposed two-stage noise calibration in Section~\ref{subsec:UQ:methodology}.
Fair regression is constructed by solving~\eqref{eq:prob:lambda} with an MMD-based penalty or a Sinkhorn divergence. Configurable penalty paths and warm starts facilitate exploration of the accuracy--fairness tradeoff. Predictions extend the optimized values through the fitted kernel using a numerically truncated pseudo-inverse. 

The package additionally provides training-fitted preprocessing, repeated train/test experiments, CPU multiprocessing, and persistent storage of hyperparameters, optimized solutions, predictions, and optimization diagnostics. Its analysis tools evaluate predictive accuracy through MSE, statistical-parity violations through KS distance, and sensitive-attribute dependence through mean squared differences between paired predictions. 

Our method remains costly on big datasets ($n \geq 5000$) and the implementation of methods --- such as sparse GPs --- to handle these datasets could be a valuable improvement of the package. Moreover, the evaluation of $\rho^\star$ as a valuable model-dependent measure of the DP in a dataset requires further analysis. We also believe that the implementation of richer kernel families for categorical inputs could improve our results on some datasets. A fast computation of $\tau$ for different values of $\delta$ (and not only for $\delta\simeq 0$) could lead to a better prior and possibly to a better tradeoff between SP/NDP and accuracy.

Finally, the application and validation of uncertainty quantification focuses solely on 1-D synthetic data due to the practical limitations with current sampling methods discussed in Appendix~\ref{app:sampling_posterior}.

\section{Conclusion and Perspectives}
\label{sec:conclusion3}

In this paper, we introduced an original fair GP-regression framework. More precisely, it allows analysts to target two types of fairness: statistical parity (through a GP constraint) and no disparate treatment (through the kernel function), while achieving high accuracy. We established, through theorems and experiments, the theoretical and practical validity of this approach.

Beyond those results, the specifics of this work led us to advance the field of constrained GPs by proposing new techniques. In particular, addressing statistical parity gave us the opportunity to develop--to our knowledge--the first GP-regression framework involving a nonconvex constraint. Additionally, the conceptual distinction between fairness constraints (which correct the data) and usual constraints from the GP literature (which inform about the data) conduced us to rethink hyperparameter estimation and uncertainty quantification from a Bayesian perspective. Moreover, by proving a correspondence between our GP-regression framework and kernel regression, we furnished a Bayesian lens to existing fair kernel methods.

All in all, these contributions open several directions for future research. A natural objective consists in appreciating the generality of our nonconvex approach to delineate the class of constraints that can be handled with a similar strategy. This demands a more general treatment of MAP estimation under process-level constraints and a precise understanding of the conditions under which the resulting estimators admit characterizations through optimization in RKHS. In addition, the interpretation of constrained priors and the effect of hyperparameter selection on the calibration of posterior credible intervals deserve further discussion and investigation. Some theoretical results could also be strengthened, by thoroughly studying functionals of the form $\Phi_{\mu,\nu}: f \mapsto \disc(f_\sharp \mu, f_\sharp \nu)$ for the constraint, notably their differentiability and the possibility to relax some technical hypothesis (Assumptions~\ref{ass:min:localization} and~\ref{ass:strict:sublevelset:density}). In a similar direction, investigating the existence of the inequality $\Sink(\mu,\nu) \leq \alpha \wass_C(\mu,\nu)^\beta$ could provide theoretical guaranties on the control of statistical parity of our predictor in the Sinkhorn discrepancy case.

Regarding practice, the product kernel $\kernel(z,z')=\kernel_\mX(x,x')\kernel^\rho_\mS(s,s')$ in~\eqref{eq:kernel:X:S}, with the sensitive-attribute component $\kernel^\rho_\mS$ specified in~\eqref{eq:kernel:rho}, suggests a possible diagnostic use of $\rho$ beyond its role in controlling disparate treatment. Estimating this hyperparameter from observations could provide a model-dependent indication of the extent to which prediction relies on the sensitive attribute, as developed in Section~\ref{sec:Numeric}. Determining the validity and limitations of this interpretation forms a promising extension. Regarding implementation, extending the package to sparse GPs would allow practitioners to address bigger datasets. Moreover, the state of the art lack robust sampling methods tailored to the constrained setting, particularly when the boundaries of the constraint set is irregular. Tackling this issue would crucially support more reliable posterior uncertainty quantification. Finally, an interesting question amounts to quantifying uncertainty in the empirical fairness criterion itself, which could demand to place a prior on data probability measures as well. 

To summarize, we hope that this work will not only enrich the fair regression arsenal but pave the way for solving unaddressed problems in GP modeling.

\acks{This work was partially supported by the projects BACKUP (ANR-23-CE40-0018-01) and CAUSALI-T-AI (ANR-23-PEIA-0007) of the French National Research Agency. It also received support from the Junta de Castilla y León (Consejería de Educación) and the European Regional Development Fund (ERDF/FEDER) under grant CLU-2025-1-02 (IMUVA, Universidad de Valladolid).
The authors also thank Paul Escande for insightful discussions on the penalized optimization part.

The authors used an AI agent (GPT-Sol) to help verify and refine some of the proofs and to assist with code development; they take full responsibility for the content of this article.}

\appendix
\section{Proofs of Section~\ref{sec:MAP:predictor}}
\label{Appendix:proof:thm:1}

This section addresses the proofs of Theorem~\ref{thm:MAP:comput} and Corollary~\ref{cor:consistency}.

\subsection{Intermediary results}

Beforehand, we introduce two lemmas that will simplify the subsequent proofs. The first one establishes a factorization property of the law of GPs constrained over the same indices as in their interpolating condition. 

\begin{lemma}\label{lem:desintegration}
Given a Gaussian process $W$ on $\mZ$, observations $(\bz, \by) \in \mZ^n\times \R^n$, and a Borelian set $B\subset \R^n$ define the constrained random process:
\[
\widehat W_B = \pat{
W(\cdot) \mid
W(\bz)+ \bepsilon = \YbY, \, 
W(\bz) \in B}.
\]
Then, given $\bt \in \mZ^p$, the following disintegration identity holds:
\begin{equation}\label{eq:kernel_disintegration}
\begin{aligned}
\mL\left(\left(\widehat W_B(\bt),\widehat W_B(\bz)\right)\right)
= 
\mL\left(\widehat W_B(\bz)\right) 
\odot 
\mL\left(W(\bt) \mid W(\bz)=\cdot \right),
\end{aligned}
\end{equation}
where $\odot$ denotes the kernel composition \citep{kallenberg2021FoundationsModern}.
\end{lemma}

\begin{proof}[Proof of Lemma~\ref{lem:desintegration}]
To improve readability of the argument, we write $W(\bt,\bz):=\pat{W(\bt),W(\bz)}$ in this proof.     
We aim at factorizing the probability measure $\mL(W(\bt,\bz) \mid W(\bz)+ \bepsilon = \YbY$,
$W(\bz) \in B)$. Let $A$ be a Borel set in $\R^{p+n}$ and define $A_\bw := \{\bw'\in \R^p \,:\, (\bw',\wbw) \in A\}$ for every $\wbw \in \R^{n}$. Standard disintegration of a joint probability distribution leads to:
\noindent
\begin{multline*}
\Prob\left( W(\bt,\bz) \in A \mid W(\bz)+ \bepsilon = \YbY, \, W(\bz) \in B \right) \\
\begin{aligned}
&= \int_{B} \Prob\left( W(\bt) \in A_\wbw \mid W(\bz)+ \bepsilon = \YbY, \, W(\bz) \in B, W(\bz)=\wbw \right) \hspace{2cm}\\
&\hspace{2cm} \rmd \Prob \left( W(\bz)=\wbw \mid W(\bz)+ \bepsilon = \YbY, \, W(\bz) \in B \right).
\end{aligned}
\end{multline*}
The integration measure on the right-hand side is simply the posterior of a Gaussian measure. We next simplify the integrand. For every $\wbw \in B$, 
\begin{multline*}
\Prob\left( W(\bt) \in A_\wbw \mid W(\bz)+ \bepsilon = \YbY, \, 
W(\bz) \in B, W(\bz)=\wbw  \right)\\
\begin{aligned} 
\text{using }W(\bz)=\wbw \quad
&= \Prob\left( W(\bt) \in A_\wbw \mid \bepsilon = \YbY-\wbw, \, 
\wbw\in B, W(\bz)=\wbw  \right)\hspace{2cm} \\
\text{since } \wbw \in B \quad
&= \Prob\left( W(\bt) \in A_\wbw \mid \bepsilon = \YbY-\wbw, \, W(\bz)=\wbw  \right)\hfill \\ 
\text{since $\bepsilon \independent W(\bt)$ given $W(\bz)$} \quad 
&= \Prob\left( W(\bt) \in A_\wbw \mid W(\bz)=\wbw  \right) \hfill .
\end{aligned}
\end{multline*}
All in all, we obtain the factorization
\begin{multline*}
\Prob( W(\bt,\bz) \in A \mid W(\bz)+ \bepsilon = \YbY, \, 
W(\bz) \in B ) \\ 
\begin{aligned}
= \ & \int_{\wbw\in \R^n} \Prob\left( W(\bt) \in A_\wbw \mid W(\bz)=\wbw  \right) \rmd\Prob \left( W(\bz)= \wbw \mid W(\bz)+ \bepsilon = \YbY, \, 
W(\bz) \in B \right) \hspace{2cm}\\
= \ & \int_{\wbw\in \R^n} \Prob\left( W(\bt) \in A_\wbw \mid W(\bz)=\wbw  \right) \rmd \mathcal{L} \left( \widehat W_B(\bz) \right) (\wbw).
\end{aligned}
\end{multline*}
\end{proof}

The second lemma specifies the density of a constrained Gaussian vector under linear and nonlinear constraints.

\begin{lemma}
\label{lem:double:conditionning}
Let $(\bX,\bY)$ be a Gaussian vector in $\R^{p+q}$. For all Borelian $B\subset\R^p$ such that $\mathbb{P}(\bX \in B \mid \bY=\by)>0$, the density of the constrained Gaussian vector 
\[
\bX_c=\left(\bX \mid \bY=\by,\, \bX \in B\right),
\]
is the renormalized truncation of the density of the conditioned vector $(\bX \mid \bY=\by)$ onto $B$:
\begin{equation}
\label{eq:truncated:cond:density}
\varphi_{\bX_c}(x)= \frac{\Ind_{B}(x)\varphi_{\bX \mid \bY=\by}(x)}{\mathbb{P}(\bX \in B \mid \bY=\by)}.
\end{equation}
\end{lemma}
\begin{proof}[Proof of Lemma~\ref{lem:double:conditionning}]
By standard arguments, there exists a matrix $\bA\in\R^{p\times q}$ and a Gaussian vector $\bZ$ in $\R^p$ such that 
\[
\bX = \bZ + \bA\bY, \qquad \text{and}\qquad \bZ \independent \bY.
\]
Then, the law of $\bX_c$ rewrites
\begin{eqnarray*}
\mL\big(\bX \mid \bY = \by, \, \bX\in B \big) 
&=& 
\mL\big(\bZ + \bA\bY \mid \bY = \by, \, \bX\in B \big)\\
\text{ by the transfer theorem } \quad
&=&
\mL\big(\bZ+ \bA\by \mid \bY = \by, \, \bX\in B \big)  \\
\text{ rewriting the same event } \quad &=&
\mL\big(\bZ+ \bA\by \mid \bY = \by, \, \bZ+ \bA\by \in B \big)  \\
\text{from independence of } \bZ + \bA\by\text{ and } \bY \ \quad
&=&
\mL\big(\bZ + \bA\by \mid \bZ+ \bA\by \in B \big),
\end{eqnarray*}
and the result follows.
\end{proof}

\subsection{Main results}

We now prove the main results from Section~\ref{sec:MAP:predictor} in order.

\begin{proof}[Proof of Theorem~\ref{thm:MAP:comput}]
We aim to determine $\operatorname{mod}\left(\cGP(\bt),\cGP(\bz)\right)$. First, rewrite 
\[
\cGP = \pat{
W(\cdot) \mid
W(\bz)+ \bepsilon = \YbY, \, 
\Psi_n(W(\bz)) \leq \delta
},
\]
applying the disintegration formula in Lemma~\ref{lem:desintegration} on the Borelian $B:= \Psi^{-1}((-\infty, \delta])$ yields the disintegration equality:
\begin{equation}\label{eq:kernel_disintegration:1}
\begin{aligned}
\mL\left(\left(\cGP(\bt),\cGP(\bz)\right)\right)
= 
\mL\left(\cGP(\bz)\right) 
\odot 
\mL\left(W(\bt) \mid W(\bz)=\cdot \right).
\end{aligned}
\end{equation}
Now, because $\tau>0$, the Gaussian vector $\widetilde{\bX}:= (W(\bz) \mid W(\bz)+\bepsilon =\by)$ is non degenerated. Moreover, because $\Psi(0)=0$, continuity of $\Psi$ provides a neighborhood $U \subset \R^n$ of $0$ such that $\Psi(u) < \delta$ for all $u\in U$, therefore $\Prob(\Psi(\widetilde{\bX}) \leq \delta) \geq \Prob(\widetilde{\bX} \in U)>0$. Applying Lemma~\ref{lem:double:conditionning} to $(W(\bz) \mid W(\bz)+ \bepsilon, \Psi(W(\bz) \leq \delta))$ with the disintegration identity~\eqref{eq:kernel_disintegration:1} yields that $\pat{\cGP(\bt),\cGP(\bz)}$ admits a density denoted $\widehat \varphi_{\bt,\bz}$, satisfying for any $(\bv,\wbw)  \in \R^p\times \R^n$:
\begin{equation}
\label{eq:density:RdP:T:X}
\begin{aligned}
\varphi_{\pat{\cGP(\bt),\cGP(\bz)}}(\bv, \wbw)
\ = \ &
c \exp\left( -\frac{1}{2}\norm{\bv-\bmu_{\wbw}}^2_{\bGamma_{\wbw}^{-1}} \right) 
\cdot \Ind_{\acc{\Psi_n(\wbw)\leq \delta}}
\exp\left(-\frac{1}{2}\norm{\wbw-\bmu}^2_{\bGamma^{-1}}\right),
\end{aligned}
\end{equation}
where $\bmu_\wbw$ and $\bGamma_\wbw$ denote, respectively, the mean and covariance of $(W(\bt)|W(\bz)=\wbw)$, $\bmu$ and $\bGamma$ those of $(W(\bz)|W(\bz)+ \bepsilon = \YbY)$, and where $c:= \Prob(\Psi(\widetilde{\bX}) \leq \delta)^{-1}$ is the normalizing constant.

Second, it follows from \eqref{eq:density:RdP:T:X} that $\argmax \widehat{\varphi}_{\bt,\bz} = \{(\bmu_{\predw}, \predw) : \predw \in \mW_\delta\}$, where $\mW_\delta$ is the set of solutions to Problem~\eqref{eq:prob:delta}. Therefore, taking the projection over the $p$ first coordinates entails that $\modSol = \{ \bmu_{\predw} : \predw \in \mW_\delta\}$. Using the fact that $\bmu_{\predw}$ is simply a Gaussian conditional mean, we obtain \eqref{eq:pred:sol} from \eqref{eq:conditional:mean}:
\begin{equation}\label{eq:pred:sol2}
\bmu_{\predw} = \kernel(\bt,\bz)\kernel(\bz,\bz)^{-1}\predw.
\end{equation}
This concludes the proof.
\end{proof}

\begin{proof}[Proof of Corollary~\ref{cor:consistency}]
Define $\mG^\star := \{t \in \mZ \mapsto \kernel(t,\bz)\kernel(\bz,\bz)^{-1}\predw \in \R : \predw \in \mW_\delta\}$ where $\mW_\delta$ is the set of solutions to Problem~\eqref{eq:prob:delta}. Using the vectorial notation, note that
\[
\acc{f^\star(\bt): f^\star \in \mG^\star} = \{ \kernel(\bt,\bz)\kernel(\bz,\bz)^{-1}\predw : \predw \in \mW_\delta\}.
\]
for any $\bt \in \mZ^p$. The right-hand side equals $\modSol$ according to Theorem~\ref{thm:MAP:comput}. This concludes the proof.
\end{proof}

\section{Proofs of Section~\ref{sec:control:fair:objective}}
%\label{subsec:Expression of the predictor as a solution in RKHS}

\subsection{Kimeldorf-Wabha correspondences}

This section addresses the proof of Theorem~\ref{thm:MAP:RKHS} by establishing a more general result. The demonstration heavily relies on the following algebraic identity.

\begin{lemma}
\label{lem:algebraic:identity}
For all positive definite kernel $\kernel$ on $\mZ$ and two by two distinct elements $z_1, \ldots, z_n \in \mZ$, and every vectors $\bw , \by \in \R^n$, then the following equality holds,
\[
\norm{\wbw-
\kernel(\bz,\bz)\pat{\kernel(\bz,\bz)+\tau\bI_n}^{-1}\by}^2_{\kernel(\bz,\bz)^{-1}+\tau^{-1}\bI_n} 
=
\norm{\wbw}_{k(\bz,\bz)^{-1}}^2
+
\tau^{-1}\norm{\wbw-\by}_{\bI_n}^2
-
\norm{\by}^2_{(\kernel(\bz,\bz)+\tau\bI_n)^{-1}}.
\]
\end{lemma}

\begin{proof}[Proof of Lemma~\ref{lem:algebraic:identity}]
To ease the following computations, we set
\[
\bK := \kernel(\bz,\bz),
\qquad
\bI := \bI_n, \qquad \bM := (\bK+\tau\bI)^{-1}, \qquad\text{and}\qquad \norm{\cdot}:= \norm{\cdot}_{\bI_n}.
\]
Recall that $\bK$ is a symmetric matrix and note that $\bK\bM = \bI - \tau \bM$, so
\[
\norm{\wbw-\bK\bM\by}^2_{\bK^{-1}+\tau^{-1}\bI}
=
\norm{(\wbw-\by)+\tau\bM\by}_{\bK^{-1}}^2
+
\tau^{-1}\norm{(\wbw-\by)+\tau\bM\by}^2.
\]
We start by developing the first term of the right hand-side:
\begin{align*}
\tag{1*}
\bigl\|(\wbw-\by)+\tau\bM\by\bigr\|_{\bK^{-1}}^2 =&
\norm{\wbw}^2_{\bK^{-1}} - 
2\scalar{\wbw}{\bK^{-1}\by} + 
\norm{\by}^2_{\bK^{-1}}
+ \\
&2\scalar{\wbw}{\tau\bK^{-1}\bM\by} -
\norm{\by}^2_{2\tau \bK^{-1}\bM} +
\norm{\by}^2_{\tau^2\bM\bK^{-1}\bM},
\end{align*}
and the second term:
\begin{align*}
\tag{2*}
\tau^{-1}\|(\wbw-\by)+\tau\bM\by\|^2
=
\tau^{-1}\|\wbw-\by\|^2
+
2\scalar{\wbw}{\bM\by}
-
\norm{\by}^2_{2\bM}
+
\norm{\by}^2_{\tau\bM^2}.
\end{align*}
By summing all scalar product terms of the form $\scalar{\bw}{*}$ in (1*) and (2*) and using the fact that $\bK(-\bK^{-1}+\tau \bK^{-1}\bM+\bM) =0$, we obtain
\[
2 \scalar{\wbw}{\pat{-\bK^{-1}+\tau \bK^{-1}\bM+\bM}\by} = 0.
\]
Moreover, summing the matrices $\bA$ appearing in the expressions of the form $\norm{\by}^2_{\bA}$ in (1*) and (2*) provides:
\begin{align*}
\bK^{-1} -
2\tau \bK^{-1}\bM + \tau^2 \bM\bK^{-1}\bM - 2\bM + \tau \bM^2 
&=
-\tau \bK^{-1}\bM + \tau^2 \bM\bK^{-1}\bM - \bM + \tau \bM^2 \\
&= 
\tau\bM \pat{ -\bK^{-1} + \tau\bK^{-1}\bM +\bM} - \bM\\
&= 
-\bM.
\end{align*}
Finally summing (1*) and (2*) with the above simplifications leads to the desired result:
\[
\norm{\wbw-\bmu}^2_{\bGamma^{-1}}
=
\norm{\wbw}_{\bK^{-1}}^2
+
\tau^{-1}\norm{\wbw-\by}^2
-
\norm{\by}^2_{\bM}.
\]
\end{proof}

The next theorem shows the RKHS formulation of MAP-GP regression problems with arbitrary constraints or penalties.
\begin{theorem}
\label{thm:general:RKHS:GP:correspondance}
Let $\kernel:\mZ\times\mZ\to\R$ be a positive definite kernel and $\hilb$ be its RKHS. Let  $\bz\in \mZ^n\times \mZ^m$ assuming that all $z_i$ are two by two distinct: $i\neq j \implies z_i\neq z_j$, and $\by \in \R^n$. Finally, for any function $\psi:\R^n \to \R_+ \cup \acc{+\infty}$ define 
\[
\mF := \acc{t \mapsto \kernel(t,\bz) \kernel(\bz,\bz)^{-1}\predw\;:\; \predw \in \mG}
\]
where $\mG$ is defined as
\begin{equation}
\label{eq:general:min:prob}
\mG := \underset{\bw\in \R^n}{\argmin}\; \norm{\bw-\bmu}^2_{\bGamma^{-1}} + \psi(\bw).
\end{equation}
with $\bmu$ and $\bGamma$ the mean and the covariance matrix of the conditioned Gaussian vector $\pat{W(\bz)\mid W(\bz)+\bepsilon = \by}$ where $W\sim \mGP(0,\kernel)$, $\tau>0$, $\bepsilon\sim\mN(0,\tau \bI_n)$. Then, the following set equality holds:
\begin{equation}
\label{eq:general:RKHS:min:prob}
\mF = \argmin_{f\in \RKHS}\;  \norm{f}^2 + \tau^{-1} \sum_{i=1}^n (f(z_i)-y_i)^2 + \psi(f(\bz)).
\end{equation}
\end{theorem}
\begin{proof}[Proof of Theorem~\ref{thm:general:RKHS:GP:correspondance}]
A straightforward application of the Woodbury formula~\citep[Eq (A.9)]{rasmussen2008GaussianProcesses} provides expressions
\begin{align*}
\bmu = \kernel(\bz,\bz)\pat{\kernel(\bz,\bz)+\tau\bI_n}^{-1}\by,
\qquad \text{and} \qquad\bGamma 
= \pat{\kernel(\bz,\bz)^{-1}+ \tau^{-1} \bI_n}^{-1}.
\end{align*}
Then, Lemma~\ref{lem:algebraic:identity} provides the following algebraic identity:
\begin{align}
\norm{\wbw-\bmu}^2_{\bGamma^{-1}}
=
\norm{\wbw}_{\kernel(\bz,\bz)^{-1}}^2
+
\tau^{-1}\norm{\wbw-\by}_{\bI_n}^2 \label{eq:norm:identity}
-
\norm{\by}^2_{(\kernel(\bz,\bz)+\tau\bI_n)^{-1}}.
\end{align}
It follows that $\predw$ is also solution of the minimization problem:
\begin{equation}
\label{eq:prob:delta:Tikhonov}
\underset{\wbw\in \R^{n}}{\min}\; 
\norm{\wbw}_{\kernel(\bz,\bz)^{-1}}^2 +
\tau^{-1}\norm{\wbw-\by}^2_{\bI_n} +
\psi(\bw).
\end{equation}
Recall that $\hilb_n := \Span \acc{\kernel(\cdot, z_i)}_{i\in [n]}$ and observe that $\acc{f(\bz)\,: \, f \in \hilb_n}= \operatorname{range}\kernel(\bz,\bz)= \R^n$, so the minimum in~\eqref{eq:prob:delta:Tikhonov} is equal to 
\begin{equation}
\label{eq:RKHS:simplified:min:pro:Tikhonov}
\min_{f \in \hilb_n} \;
\norm{f(\bz)}^2_{\kernel(\bz,\bz)^{-1}} +
\tau^{-1} \norm{f(\bz) - \by}^2_2 + 
\psi\pat{f (\bz)}.
\end{equation}
As a consequence, there exists a solution $f^\star_n \in \hilb_n$ of the minimization problem~\eqref{eq:RKHS:simplified:min:pro:Tikhonov} such that $f^\star_n(\bz) = \predw$ and we can write $f^\star_n := \kernel(\cdot,\bz)\bbeta^\star$ with $\bbeta^\star = \kernel(\bz,\bz)^{-1} \predw$.
If $f^\star_n := \kernel(\cdot,\bz)\bbeta^\star$ is a solution of the minimization problem~\eqref{eq:RKHS:simplified:min:pro:Tikhonov}, then equality between~\eqref{eq:prob:delta:Tikhonov} and~\eqref{eq:RKHS:simplified:min:pro:Tikhonov} provides
\[
\kernel(\bz,\bz)\bbeta^\star= \predw \iff \bbeta^\star = \kernel(\bz,\bz)^{-1} \predw,
\]
and so $f^\star_n = \pred$.
To finalize the proof we recall that for any function $f = \sum_{i=1}^n \beta_i \kernel(\cdot,z_i)$, its RKHS norm satisfies
\begin{equation}
\label{eq:equivalence:RKHS:R:norm}
\norm{f}_{\RKHS}^2 
=
\bbeta^\top \kernel(\bz,\bz)\,\bbeta
=
\|f(\bz)\|^2_{\kernel(\bz,\bz)^{-1}}, \qquad \text{where } \bbeta= (\beta_i)_{i\in[n]}.
\end{equation}
Hence, quantity in~\eqref{eq:RKHS:simplified:min:pro:Tikhonov} is equal to
\begin{equation}
\label{eq:RKHS:n:min:prob}
\min_{f \in \hilb_n} \;
\norm{f}^2_{\hilb_n} +
\tau^{-1} \norm{f(\bz) - \by}^2_2+
\psi(f(\bz)).
\end{equation}
Notice that for any function $f = g+h \in \hilb_n \oplus (\hilb_n)^\perp$ :
\begin{eqnarray*}
\norm{f}^2_{\RKHS} +
\psi(f(\bz)) &=&
\norm{g}^2_{\hilb_n} + \norm{h}^2_{\RKHS} +
\psi\pat{\scalar{f}{\kernel(\cdot, \bz)}_\hilb} \\
&\leq&
\norm{g}^2_{\hilb_n} + 
\psi\pat{\scalar{g}{\kernel(\cdot, \bz)}_\hilb}.
\end{eqnarray*}
It directly follows that solutions of~\eqref{eq:RKHS:n:min:prob} are also solution of~\eqref{eq:general:RKHS:min:prob}.
\end{proof}

Finally, it suffices to apply Theorem~\ref{thm:general:RKHS:GP:correspondance} with the correct penalty functions $\psi$ to prove \eqref{eq:RKHS:prob:const:delta} and~\eqref{eq:RKHS:prob:penalized:lambda}.

\begin{proof}[Proof of Theorem~\ref{thm:MAP:RKHS}]
Applying Theorem~\ref{thm:general:RKHS:GP:correspondance} with the functions $\psi : \bw \mapsto \Lchi_{[0,\delta]}(\Psi_n(\bw))$ and $\psi : \bw \mapsto \lambda\Psi_n(\bw)$ implies, respectively, \eqref{eq:RKHS:prob:const:delta} and~\eqref{eq:RKHS:prob:penalized:lambda}.
\end{proof}

\subsection{Promoting statistical parity through penalization}
\label{appendix:Lagrange:minimizer}
\def\invmat {{\bGamma^{-1}}}

This appendix is devoted to the proofs of the results presented in Section~\ref{subsec:Lagrange:conv}.
We begin with a generalized version of Lemma \ref{lem:equiv:dist}.

\begin{lemma}[Generalized version of Lemma \ref{lem:equiv:dist}]
\label{lem:equiv:dist2}
Suppose $\mX=\R^d$ and let $d_1$ be the distance induced by the norm $\norm{\cdot}_1$ on $\R^{n\times d}$. Denote by $\equalizvect$ the set of equalizing vectors:
\[
\equalizvect=\{(\bw^0,\bw^1) \in \mX^{n_0}\times \mX^{n_1} \,:\,  \emP{\bw^0} = \emP{\bw^1}\}.
\]
Then for any pairs of vectors $(\bw^0,\bw^1)\in \mX^{n_0}\times \mX^{n_1}$, the following equality holds,
\begin{equation}
\label{eq:distance:2:equaliz}
d_1((\bw^0,\bw^1), \equalizvect) = \inf_{\bz\in \mX^v} n_0\wass_1(\emP{\bw^0}, \emP{\bz})+ n_1\wass_1(\emP{\bz}, \emP{\bw^1}),
\end{equation}
where $v=\gcd(n_0,n_1)$.
\end{lemma}

\begin{proof}[Proof of Lemma~\ref{lem:equiv:dist2}]
Introduce $v:=\gcd(n_0, n_1)$ and define $n_0':=\tfrac{n_0}{v}$ and $n_1':=\tfrac{n_1}{v}$. We first observe that the set of equal empirical measures contains only measures with at most $v$ distinct Diracs: 
\[ \equalizvect\ = \ 
\acc{(\bw^0,\bw^1)\in \mX^{n_0}\times \mX^{n_1} \ : \ \emP{\bw^0}=\emP{\bw^1}=\emP{\bz}, \, \bz \in \mX^v}. \]
It follows that $(\bw^0, \bw^1)$ belongs to $\mE(n_0, n_1)$ if and only if $\bw^0$ and $\bw^1$ are permutations of concatenations of a common $v$-tuple $z \in \mX^v$:
\begin{equation}
\label{eq:equalized:finit:dim}
\begin{aligned}
\equalizvect
&\ = \ 
\acc{\pat{I_{n_0'}(\bz)_\sigma,I_{n_1'}(\bz)_{\sigma'}}
\ : \
\bz \in \mX^v, \, (\sigma, \sigma')\in \mathfrak{S}_{n_0}\times \mathfrak{S}_{n_1}},
\end{aligned}
\end{equation}
where $\mathfrak{S}_k$ is the symmetric group over $\acc{1,\cdots, k}$, where $\bw_\sigma :=(\bw_{\sigma(i)})^k_{i=1}$ for $\sigma \in \mathfrak{S}_k$ and $\bw \in \mX^k$ and where $I_r$ is the injection $\mX^k \to \mX^{rk}$ defined as 
\[
I_r(\bw_1,\cdots, \bw_k) \mapsto (\overbrace{\bw_1, \cdots, \bw_1}^{r\text{ times}}, \cdots, \overbrace{\bw_k, \cdots,\bw_k}^{r\text{ times}}).
\] 
We can then rewrite  
\begin{align*}
d_1((\bw^0,\bw^1), \equalizvect)
&= 
\inf_{\bz\in \mX^v} \inf_{\sigma\in \mathfrak{S}_{n_0}}
\inf_{\sigma'\in \mathfrak{S}_{n_1}} \norm{(\bw^0,\bw^1)-\pat{I_{n_0'}(\bz)_\sigma,I_{n_1'}(\bz)_{\sigma'}}}_1\\
&=
\inf_{\bz\in \mX^v} \pat{
\inf_{\sigma\in \mathfrak{S}_{n_0}} 
\norm{\bw^0-I_{n_0'}(\bz)_\sigma}_1 +
\inf_{\sigma'\in \mathfrak{S}_{n_1}} \norm{\bw^1-I_{n_1'}(\bz)_{\sigma'}}_1}\\
&=
\inf_{\bz\in \mX^v} n_0\wass_1(\emP{\bw^0},\emP{\bz})+ n_1\wass_1(\emP{\bw^1},\emP{\bz}),
\end{align*}
where the last equality comes from the fact that the Wasserstein distance can be viewed in this case as the solution of an assignment problem.
\end{proof}

\begin{remark}
\label{rk:equaliz:cup:vec}
In light of~\eqref{eq:equalized:finit:dim}, one can notice that when $\domain$ is a finite dimensional vector space, the space $\mE$ is a finite union of vector spaces of dimension $\gcd(n_0, n_1) \dim (\domain)$. 
\end{remark}

Before turning to the proof of Theorem~\ref{thm:convergence:langrange:minimizer}, we introduce some notation and state an intermediate result (Lemma~\ref{lem:dist:tangent:space}) concerning the rate at which a sphere moves away from its tangent spaces.

For $\bmu \in \R^n$ and $r > 0$, let $B_\invmat(\bmu, r)$ and $S_\invmat(\bmu, r)$ be respectivelly the \textit{open} ball and the sphere centered on $\bmu$ and of radius $r$ for the norm $\nor{\cdot}{\invmat}$. The distance induced by $\nor{\cdot}{\invmat}$ is denoted by $d_\invmat$. 
For any vector $\bw \in \R^{n_0 + n_1}$, we denote by $\bw^0\in \R^{n_0}$ its first $n_0$ coordinates and by $\bw^1\in \R^{n_1}$ its $n_1$ last coordinates. Let us recall the set of equalizing vectors
\[
\mE:=\equalizvect
=
\acc{ \bw \in \R^{n_0 + n_1} \ : \ \emP{\bw^0} =\emP{\bw^1}},\]
and introduce $G^\star
=
\min_{\bw \in \mE}
\norm{\bw - \bmu}_{\invmat}^2.$
Using \eqref{eq:RKHS:prob:const:delta}, the set $\mG_\infty$ can be written $\mG_\infty = \acc{\pred_\predw : \predw \in \mE^\star}$ where $\pred_\predw$ is defined in \eqref{eq:map:pred} and where $\mE^\star$ is the set of minimizers of~\eqref{eq:prob:delta} with $\delta = 0$, i.e.
\[
\mE^\star
:=
\bigl\{ \bw \in \mE \ :\ \norm{\bw - \bmu}_{\invmat}^2 = G^\star \bigr\}
=
\mE \cap S_{\invmat}(\bmu, \sqrt{G^\star}).
\]
Similarly, using \eqref{eq:RKHS:prob:penalized:lambda}, for $\lambda > 0$, we have $\mG_\lambda = \acc{\pred_\predw : \predw \in \mE_\lambda}$ where $\mE_\lambda$ is the set of minimizers of~\eqref{eq:prob:lambda}, i.e.
\[
\mE_\lambda := \argmin_{\bw \in \R^n} \Bigl(
\norm{\bw - \bmu}_{\invmat}^2 + \lambda\, \disc(\emP{\bw^0}, \emP{\bw^1})
\Bigr).
\]
The corresponding minimum is denoted by
\[
G(\lambda)
:=
\inf_{\bw \in \R^n}
\Bigl(
\norm{\bw - \bmu}_{\invmat}^2
\;+\;
\lambda\, \disc(\emP{\bw^0}, \emP{\bw^1})
\Bigr).
\]

\begin{lemma}
\label{lem:dist:tangent:space}
Let ${\bLambda}$ be a symmetric positive definite matrix in $\R^{n\times n}$, $\bmu$ a vector in $\R^n$, and $r$ a real number $r>0$. Then, for any $\bs \in S_{\bLambda}(\bmu,r)$ and $\bw \in \overline{B}_{\bLambda}(\bmu, r)$, the distance from $\bw$ to the affine tangent space $TS_{\bLambda}(\bs)$ of $S_{\bLambda}(\bmu,r)$ at $\bs$ satisfies:
\[
d_{\bLambda} (\bw, TS_{\bLambda} (\bs)) \ \geq \  d_{\bLambda}(\bw, \bs)^2/(2r).
\]
\end{lemma}

\begin{proof}[Proof of Lemma~\ref{lem:dist:tangent:space}]
For simplicity, we restrict to the centered case $\bmu = 0$. Let $\ba$ be the $\nor{\cdot}{{\bLambda}}$ projection of $\bw$ onto $TS_{\bLambda}(\bs)$. Using the fact that $\bs$ is ${\bLambda}$-orthogonal to $TS_{\bLambda}(\bs)$, we can express $\bw$ as follows:
\begin{equation}\label{eq:tangent1}
\bw \ = \ \frac{\dua{\bw, \bs}_{\bLambda}}{r^2} \cdot \bs + (\ba - \bs), 
\end{equation}
hence,
\[ \nor{\bw - \ba}{{\bLambda}} \ = \ r - \dua{\bw, \bs}_{\bLambda}/r.\]
Furthermore, since $\nor{\bw}{{\bLambda}} \leq r$, a combination of the Pythagorean theorem and Equation \eqref{eq:tangent1} yields, 
\begin{equation*}
\nor{\ba - \bs}{{\bLambda}}^2 \ \leq \ r^2 - \dua{\bw, \bs}_{\bLambda}^2/r^2.
\end{equation*}
Applying again the Pythagorean theorem and using \eqref{eq:tangent1} together with the preceding inequality, we obtain:
\begin{align*}
\nor{\bw - \bs}{{\bLambda}}^2 \ = \ & \nor{\frac{\dua{\bw, \bs}_{\bLambda}}{r^2} \cdot \bs - \bs}{{\bLambda}}^2 + \nor{\ba - \bs}{{\bLambda}}^2 \\
\leq \ & \pat{r - \dua{\bw, \bs}_{\bLambda}/r}^2 + r^2 - \dua{\bw, \bs}_{\bLambda}^2/r^2\\
= \ & 2r \pat{r - \dua{\bw, \bs}_{\bLambda}/r} \\
= \ & 2r \nor{\bw - \ba}{{\bLambda}}, 
\end{align*}
which is sufficient to conclude.
\end{proof}

\begin{proof}[Proof of Theorem~\ref{thm:convergence:langrange:minimizer}]

Let us first observe that for any $\lambda > 0$ and $\bw_\lambda \in \mE_\lambda$, the formula \eqref{eq:equivalence:RKHS:R:norm} leads to
\[ \varnor{\pred_{\bw_\lambda}}{\RKHS} \ = \ \nor{\bw_\lambda}{\kernel(\bz, \bz)^{-1}} \ \leq \ \sqrt{\rho(\kernel(\bz, \bz)^{-1})} \nor{\bw_\lambda}{2} \ \leq \ \sqrt{\rho(\kernel(\bz, \bz)^{-1}) \rho(\bGamma)} \nor{\bw}{\invmat}, \]
where $\rho(\kernel(\bz, \bz)^{-1})$ and $\rho(\bGamma)$ are respectively the spectral radius of $\kernel(\bz, \bz)^{-1}$ and $\bGamma$. Hence, to prove the first point of Theorem~\ref{thm:convergence:langrange:minimizer}, it suffices to prove that there exist $\widetilde{C} > 0$ and $D > 0$ such that if $\beta > 1/2$ and $\lambda > D$, then
\begin{equation}\label{eq:conv_lag_min_modif1}
    \sup_{\bw_\lambda \in \mE_\lambda} d_{\invmat}(\bw_\lambda, \mE^\star) \ \leq\  \widetilde{C} \lambda^{-1/(2\beta - 1)}.
\end{equation}
The second point can also be rewritten as follows: there exists a constant $D' > 0$ such that if $\beta \leq 1/2$ and $\lambda > D'$, then $\mE_\lambda \subset \mE^\star$.

To begin with, remark that the inclusion $\mE^\star \subset S_{\invmat}(\bmu, \sqrt{G^\star})$ gives
\begin{equation}\label{eq:w_inside_sphere}
d_\invmat(\wbw_\lambda, \mE^\star) \ \geq \ d_\invmat 	\pat{\bw_\lambda, S_{\invmat}(\bmu, \sqrt{G^\star}) } \ = \ \sqrt{G^\star} - \nor{\bw_\lambda - \bmu}{\invmat}.
\end{equation}
In addition, $G(\lambda) \le G^\star$, and because $0 \in \mE$, we have $0 \notin B_\invmat(\bmu, \sqrt{G^\star})$ hence $\sqrt{G^\star} \leq \nor{\bmu}{\invmat}$. Therefore, 
\begin{eqnarray*}
\disc(\emP{\bw^0_\lambda}, \emP{\bw^1_\lambda})
&\leq&
\frac{1}{\lambda}\left( G^\star - \norm{\wbw_\lambda - \bmu}^2_\invmat \right)\\
&\leq&
\frac{2}{\lambda} \sqrt{G^\star} \pat{\sqrt{G^\star} - \nor{\bw_\lambda - \bmu}{\invmat}}\\
\text{(from \eqref{eq:w_inside_sphere})}\quad 
& \leq &
\frac{2}{\lambda} \sqrt{G^\star} d_\invmat(\wbw_\lambda, \mE^\star)\\
(\text{because } 0 \in \mE) \quad 
& \leq & \frac{2\nor{\bmu}{\invmat}}{\lambda} d_\invmat(\wbw_\lambda, \mE^\star).
\end{eqnarray*}
 Now introducing $\gamma := \alpha \cdot \rho(\invmat)^{-\beta/2}$ and using that $\nor{\bw_\lambda}{\invmat} \leq \rho(\invmat)^{1/2}\nor{\bw_\lambda}{1}$, the assumption \eqref{eq:disc:control:norm} implies that
\[ \disc(\emP{\bw_\lambda^0}, \emP{\bw_\lambda^1}) \ge \gamma\, d_\invmat(\bw_\lambda,\mE)^\beta, \]
from which we deduce, together with the preceding inequality,
\begin{equation}\label{eq:dist_equaliz}
d_\invmat(\bw_\lambda, \mE)
\ \le\ M(\lambda),\qquad M(\lambda) := \pat{2\nor{\bmu}{\invmat} d_\invmat(\wbw_\lambda, \mE^\star)/(\gamma \lambda)}^{1/\beta}.
\end{equation}
At this point, remark that $\invmat$ is full-rank so the sphere $S_\invmat(\bmu,\sqrt{G^\star})$ is an hypersurface.
Also, from Remark~\ref{rk:equaliz:cup:vec}, $\mE$ is a finite union of vector subspaces $\mE = \bigcup_I \mE_i$ and because $B_\invmat(\bmu, \sqrt{G^\star}) \cap \mE_i = \varnothing$ for all $i \in I$, the subspaces with non null intersection with $S_\invmat(\bmu,\sqrt{G^\star})$ are tangent to the sphere. In other words, for any $\bz_i\in \mE_i\cap S_\invmat(\bmu,\sqrt{G^\star})$, we have the inclusion $\mE_i\subset TS_\invmat(\bz_i)$ where $TS_\invmat(\bz_i)$ denotes the tangent space to $S_\invmat(\bmu,\sqrt{G^\star})$ at $\bz_i$.
Let $J$ be the set of indices $j$ such that $\mE_j \cap \mE^\star \neq \varnothing$. Then, the distance $\mathscr{D}$ between $\bigcup_{k \in I \setminus J} \mE_k$ and $\overline{B}_\invmat(\bmu, \sqrt{G^\star})$ is strictly positive. 
Now suppose that $\lambda$ is chosen sufficiently large so that
\begin{equation}\label{eq:condition_M_lambda}
    %d_\invmat(\wbw_\lambda, \mE) \ \leq \ 
    M(\lambda) \ < \ d_\invmat \pat{\bigcup_{k \in I \setminus J} \mE_k, \ \overline{B}_\invmat(\bmu, \sqrt{G^\star})} =: \mathscr{D},
\end{equation}
with say $\lambda > 4\nor{\bmu}{\invmat}^2 /(\gamma \mathscr{D}^\beta)$.
Then by \eqref{eq:dist_equaliz} there exists $j \in J$ such that $d_\invmat(\bw_\lambda, \mE_j) \ \leq \ M(\lambda)$. 

Let $\bx^\star \in S_\invmat(\bmu,\sqrt{G^\star}) \cap \mE_j$. Because $\bw_\lambda \in \overline{B}_\invmat(\bmu, \sqrt{G^\star})$, Lemma~\ref{lem:dist:tangent:space} yields
\[ d_\invmat(\bw_\lambda, TS_\invmat(\bx^\star)) \ \geq \ \frac{d_\invmat(\bw_\lambda, \bx^\star)^2}{2\sqrt{G^\star}}.\]
It follows,
\begin{equation*}
\frac{d_\invmat(\bw_\lambda, \mE^\star)^2}{2\nor{\bmu}{\invmat}} \ \leq \ \frac{d_\invmat(\bw_\lambda, \bx^\star)^2}{2\sqrt{G^\star}} \ \leq \ d_\invmat(\bw_\lambda, TS_\invmat(\bx^\star)) \ \leq \ d_\invmat(\bw_\lambda, \mE_j) \ \leq \ M(\lambda).
\end{equation*}
The study of the following polynomial inequality in $d_\invmat(\bw_\lambda, \mE^\star)$, 
\[ d_\invmat(\bw_\lambda, \mE^\star)^2 \ \leq \ 2\nor{\bmu}{\invmat}\pat{\frac{2\nor{\bmu}{\invmat}}{\gamma \lambda}}^{1/\beta} d_\invmat(\bw_\lambda, \mE^\star)^{1/\beta},\]
leads to two cases, depending on the value of $\beta$. 
If $\beta > 1/2$, then under the condition \eqref{eq:condition_M_lambda}, we have
\[  d_{\invmat}(\bw_\lambda, \mE^\star) \ \leq \ (2\nor{\bmu}{\invmat})^{(1+\beta)/(2\beta - 1)} \cdot (\gamma \lambda)^{-1/(2\beta - 1)}, \]
which prove \eqref{eq:conv_lag_min_modif1} and hence the first point of Theorem~\ref{thm:convergence:langrange:minimizer}.
One the other hand, if $\beta \leq 1/2$, then either $d_{\invmat}(\bw_\lambda, \mE^\star) = 0$, hence $\mE_\lambda \subset \mE^\star$, or, under the condition \eqref{eq:condition_M_lambda}, 
\[ \lambda \ \leq \ \frac{(2\nor{\bmu}{\invmat})^{1+\beta}}{\gamma} d_{\invmat}(\bw_\lambda, \mE^\star)^{1 - 2\beta} \ \leq \ \frac{(2\nor{\bmu}{\invmat})^{2-\beta}}{\gamma}. \]
Consequently, $\mE_\lambda \subset \mE^\star$ as soon as $\lambda > \max \acc{ (2\nor{\bmu}{\invmat})^{2 - \beta}, 4\nor{\bmu}{\invmat}^2/\mathscr{D}^\beta}/\gamma$, which prove the second point of Theorem~\ref{thm:convergence:langrange:minimizer}.
\end{proof}

\subsection{Mitigating disparate treatment through kernel correlation}
\label{Appendix:disparate:conv}

We turn to demonstrating Proposition~\ref{prop:disparate:conv}.

\begin{proof}[Proof of Proposition~\ref{prop:disparate:conv}]
As consequence of~\eqref{eq:pred:sol2}, $\pred_\rho(\cdot,0)$ and $\pred_\rho(\cdot,1)$ belong to $\Span \acc{ \kernel_\mX(\cdot, z_i)}_{i}^n$ and in particular in $\hilb_{\kernel_\mX}$. Using equality \eqref{eq:pred:sol} and the correspondence between Mahalanobis and kernel norms indicated in~\eqref{eq:equivalence:RKHS:R:norm}, we can rewrite 
\begin{align*}
\sup_{\pred \in \mG_\rho}
\|\pred_\rho(\cdot,0) - \pred_\rho(\cdot,1)\|^2_{\hilb_{\kernel_\mX}}
= 
\sup_{\predw \in \mM_\rho} 
(1-\rho)^2\norm{\diag(\Ones_{n_0},-\Ones_{n_1}) 
\kernel^\rho(\bz,\bz)^{-1}
\predw}^2_{\kernel_\mX(\bx,\bx)},
\end{align*}
where $\mM_\rho$ is the set of minimizers of problem
\begin{equation}
\label{eq:Pb:rho}
\min_{\wbw\in \R^n} \;\norm{\bw}^2_{(\bK_D+ \rho \bDelta)^{-1}} +
\tau^{-1}\norm{\wbw-\by}^2_{\bI_n}+\lambda \disc(\emP{\bw^0},\emP{\bw^1}),
\end{equation}
and $M_\rho$ the value minimizing~\eqref{eq:Pb:rho}. Here, $\bK_D$ and $\bDelta$ are respectively the block diagonal and anti-diagonal of $\kernel_\mX(\bx,\bx):= \bK_D+ \bDelta$: 
\begin{equation*}
\label{eq:Gamma:rho}
\bK_D =
\begin{bNiceArray}{cc}[margin] 
\kernel(\bx^0,\bx^0) & 0_{n_0\times n_1}   \\ 
0_{n_1\times n_0} & \kernel(\bx^1,\bx^1)
\end{bNiceArray},
\qquad \text{and} \qquad
\bDelta =   
\begin{bNiceArray}{cc}[margin] 
0_{n_0 \times n_0}  & \kernel(\bx^0,\bx^1)   \\ 
\kernel(\bx^1,\bx^0) & 0_{n_1\times n_1}
\end{bNiceArray}.
\end{equation*}
We define also the matrix function $\rho \mapsto \bOmega(\rho) = (\bK_D + \rho \bDelta)^{-1}(\bK_D - \bDelta)(\bK_D +\rho \bDelta)^{-1}$.
Thus, for all $(\wbw, \rho) \in \R^n\times [-1,1]$, $\norm{\diag(\Ones_{n_0},-\Ones_{n_1}) 
\kernel^\rho(\bz,\bz)^{-1}
\wbw}^2_{\kernel_{\mX}(\bx,\bx)} = \norm{\wbw}^2_{\bOmega(\rho)}$. Moreover, it is clear that $\mM_\rho \subset B_{(\bK_D+ \rho \bDelta)^{-1}}(0,\sqrt{M_\rho})$. It directly follows that 
\begin{align*}
\sup \acc{\norm{\predw_{\rho}}^2_{\bOmega(\rho)}
: \predw \in \mM_\rho
} 
& \le
\mnorm{(\bK_D-\bDelta)} M_\rho 
\le
\mnorm{(\bK_D-\bDelta)} \tau^{-1} \norm{\by}^2_{\bI_n},
\end{align*}
where for any $\bA \in \R^{n\times n}$, $\lvvvert \bA \rvvvert = \sup \acc{ \norm{\bA \wbw}_{\bI_n}: \wbw \in \R^n,\,\norm{\wbw}_{\bI_n}=1}$ and we used the fact that $M_\rho$ is smaller than the evaluation of the function in~\eqref{eq:Pb:rho} at $0$ to get the last inequality.
\end{proof}

\section{Proofs of Section~\ref{sec:asymptotic:analysis}}
\label{app:asymptotic:analysis}

In this section we prove the asymptotic results stated in Sections~\ref{subsec:asymptotic:consistency:MAP} and~\ref{subsec:asymptotic:consistency:tau}. Section~\ref{subapp:asymptotic:prelim} gathers the necessary theoretical background to carry out the demonstrations, while Sections~\ref{appendix:asympt:res} and \ref{sec:asympt:tau:proof} prove Theorems~\ref{thm:a.s.:conv:empiric:Loss} and \ref{thm:conv:asympt:sol} in order. %We then establish uniform convergence of the empirical loss~\eqref{eq:empiric:loss} to the population loss~\eqref{eq:asymptotic:loss}, and strong consistency of its penalized minimizers. Finally, we study the conditional marginal likelihood. For this last result, we ask for an additional \emph{localization hypothesis} in Assumption~\ref{ass:min:localization}. We believe this assumption is essential to the proof given here; we did not manage to prove it as a consequence of Gaussian sample-path regularity.

\paragraph{Reminder and extra notation.} We work with real-valued functions. Recall $\mZ = \mX \times \acc{0,1}$. The norm on $mC(\mZ)$ is $\norm{\cdot}_\infty$. The data $(z_i,y_i)$ are i.i.d.; $P$ is the law of $Z$, and $Q,Q_n$ are the joint law of $(Z,Y)$ and its empirical measure. Discrepancies $\disc$ are nonnegative and vanish on the diagonal. We use $\mC^\mK_m$ for the smooth classes. Suprema are taken over pointwise measurable classes; the uniformly separable classes used below have countable determining subclasses. Infima and random sets are understood on the completed data probability space.
We recall the directional Hausdorff distance between two sets $\hausdorff{d}(U,S)= \sup_{u\in U} \inf_{s\in S} d(u,s)$ and  write $d(U,S):= \max(\hausdorff{d}(U,S),\hausdorff{d}(S,U))$ for the Hausdorff distance. To signify that a constant $A$ depends on variables $v_1, \ldots, v_q$ we will write $A:= A(v_1,\ldots, v_q)$.

\subsection{Preliminaries}
\label{subapp:asymptotic:prelim}
This preliminary section starts by recalling notation and definitions regarding emprical-process theory, then introduces key intermediary results for the upcoming proofs, and finally establishes crucial properties on discrepancy functions.

\subsubsection{Empirical processes and entropy bounds}
\label{subsubsec:empirical:process}
We introduce the mathematical background needed to establish the asymptotic results proved in Appendix~\ref{appendix:asympt:res} and Section~\ref{sec:asympt:tau:proof}.

\paragraph{Entropy numbers.}
For a class $\mF\subset L_r(P)$, $1\leq r<\infty$, the covering number $N(\varepsilon,\mF,L_r(P))$ is the smallest number of balls of radius $\varepsilon$ covering $\mF$. For measurable functions $l\leq u$, the bracket $[l,u]:=\{f:l\leq f\leq u\}$ has $L_r(P)$-width $\|u-l\|_{L_r(P)}$. The bracketing number $N_{[]}(\varepsilon,\mF,L_r(P))$ is the smallest number of brackets of width at most $\varepsilon$ covering $\mF$. The endpoints  $l$ and $u$ need not belong to $\mF$. We call the entropy number of a class the logarithm of its covering number. When applying the Glivenko--Cantelli theorem, we take integrable endpoints.
These quantities play a central role in the control of the centered empirical process
\begin{equation}
\norm{P_n-P}_{\mF} := \sup_{f\in\mF} \abs{\int_\mZ f\, \rmd P_n -\int_\mZ f \, \rmd P},
\end{equation}
where $P_n := n^{-1}\sum_{i=1}^n \delta_{z_i}$ is the empirical measure of an i.i.d. sample $z_1,\dots,z_n$ drawn from $P$. A key step in our analysis consists in controlling this quantity with high probability for some special classes of functions. This control will in turn yield a control on our losses. More generally, for any (possibly random) functional $\mR_n : \mF \to \R$ defined on a class of functions $\mF$, we write
\[
\norm{\mR_n}_{\mF} := 
\sup \acc{
\abs{\mR_n(f)} : f \in \mF
}.
\]

\paragraph{Smooth functions.}

For a multi-index $\balpha:= (\alpha_1,\ldots,\alpha_d)\in \N^d$, denote $\abs{\balpha}= \alpha_1+\cdots +\alpha_d$ and $D^{\balpha}:=\partial^{|\balpha|}/(\partial x_1^{\alpha_1}\cdots\partial x_d^{\alpha_d})$. For any integer $k \geq 1$ and function $f$ admitting continuous partial derivatives up to order $k$, set $\norm{f}_{k,\infty}:=\max_{|\balpha|\leq k}\|D^{\balpha}f\|_\infty$ for its $\mC^k$-norm. Let $\mX$ be a compact subset of $\R^d$, to avoid differentiating on an arbitrary compact set, $\mC^\mK_m(\mX)$ denotes restrictions to $\mX$ of functions whose $\mC^k$-norm is at most $M$ on a fixed compact cube containing $\mX$ in its interior. The constants in entropy estimates depend on the chosen extension cube and on $(d,k,M)$. For $k\geq1$, the smooth-class entropy bound is~\citet[Theorem~2.7.1 and Corollary~2.7.2]{van1996weak}:
\begin{equation}
\label{eq:Ck:entropy:bound}
\log \brcover{\varepsilon,\mC^\mK_m(\mX),\|\cdot\|_\infty}\leq C\varepsilon^{-d/k}, \qquad \forall \varepsilon \in (0,1).
\end{equation}

A positive-definite kernel is called $k$-times continuously differentiable here when the mixed derivatives $D^{\balpha,\balpha}\kernel$ exist and are continuous on an open neighborhood of the relevant compact product, for $|\balpha|\leq k$. For kernels on $\mZ$, this condition is imposed on each spatial block $\kernel((\cdot,s),(\cdot,s'))$,  $s, s' \in \acc{0,1}^2$. The entropy claims below require uniform derivative bounds on the fixed neighborhood just specified.

\subsubsection{Intermediary results for asymptotic convergence}

The first result is a well-know theorem on the uniform convergence of empirical processes, referred to as Glivenko--Cantelli \citep[Theorem~2.4.1]{van1996weak}, stated with the previously introduced notation.

\begin{proposition}
\label{prop:Glivenko-Cantelli-class}
If a class $\mF$ of measurable functions satisfies $N_{[\,]}(\varepsilon,\mF,L_1(P))<\infty$ for every $\varepsilon>0$, then $\mF$ is $P$-Glivenko--Cantelli:
$\norm{P_n-P}_\mF \conv{n}{}0$ almost-surely.    
\end{proposition}

The second results establishes a mean bound on empirical processes. It merely adapts \citet[Proposition~A.1]{delara2023diffeomorphic} in terms of entropy classes.

\begin{proposition}
\label{prop:mean:control} 
Let $P_n$ be the empirical measure of $n$ i.i.d. observations with law $P$ on a measurable space. Consider a pointwise measurable class $\mG$ and constants $H,c>0$ and $0<r<2$ such that $\norm{g}_\infty\leq H$ for every $g\in\mG$ and, almost-surely, $\log\cover{\varepsilon,\mG,L_2(P_n)}\leq c\varepsilon^{-r}$ for every $0<\varepsilon\leq2H$ and every $n\geq1$. Then, there is $A=A(H,c,r)<\infty$, independent of $n$ and of $P$ whenever the same entropy bound holds uniformly in $P$, such that
\[
\Esp \left[
\norm{P_n -P}_{\mG}
\right]
\leq \frac{A}{\sqrt{n}}.
\]
\end{proposition}
\begin{proof}[Sketch of the proof]
Symmetrization and the conditional Rademacher entropy integral give an upper bound of the form $C n^{-1/2}\{H+\sqrt c\int_0^{2H}\varepsilon^{-r/2}\,\rmd\varepsilon\}$; see~\citet[Theorems~2.1 and~3.11]{koltchinskii2011OracleInequalities}. This integral is finite precisely in the range $r<2$ used here. Symmetrizing the index class, or adding the zero function, changes only the numerical constant.
\end{proof}

The third result underpins the proof of Theorem~\ref{thm:consistency:tau}: it gives sufficient conditions for convergence of empirical sublevel sets in Hausdorff distance. It simply reformulates \citet[Theorem 2.1]{molchanov1998LimitTheorem} in our notation.
\begin{theorem} 
\label{thm:asympt:set:conv}
Let $\Phi:\mK_0\to\R$ and $\Phi_n:\mK_0\to\R$ be respectively a deterministic function and random functions on a compact metric space $(\mK_0,d)$. Fix $\delta\in\R$ and set $\mathfrak F_n^\delta:=\{f\in \mK_0:\Phi_n(f)\leq\delta\}$, $\mathfrak F^\delta:=\{f\in \mK_0:\Phi(f)\leq\delta\}$ and $\mathfrak F^{<\delta}:=\{f\in \mK_0:\Phi(f)<\delta\}$. Assume $\mathfrak F^\delta\ne\varnothing$ and:
\begin{itemize}
\item[(i)] $\Phi$ is lower semicontinuous;
\item[(ii)] $\eta_n:=\norm{\Phi_n-\Phi}_{\mK_0}\convas{n} 0$;
\item[(iii)] $\mathfrak F^\delta\subset\overline{\mathfrak F^{<\delta}}^{\,\mK_0}$.
\end{itemize}
Then, $\mathfrak F_n^\delta$ is almost-surely nonempty for $n$ large enough and the Hausdorff distance $d(\mathfrak F_n^\delta,\mathfrak F^\delta)\convas{n}0$.
\end{theorem}

Then, we prove a generic result on the convergence of minimizers.
\begin{proposition}[Convergence of minima on one compact]
\label{prop:asympt:conv:constrained:loss}

Let $(\mK,d)$ be a compact metric space, $\mR:\mK\to\R$ continuous, and $\mR_n:\mK\to\R$ random functions. Let $S\subset \mK$ be nonempty compact, and $S_n\subset \mK$ random compact sets which are nonempty almost-surely. If $\|\mR_n-\mR\|_\mK\convas{n}0$ and the Hausdorff distance $d(S_n,S)\convas{n}0$, then $|\inf_{S_n}\mR_n-\inf_S\mR|\convas{n}0$.
\end{proposition}
\begin{proof}
On the probability-one event on which $d(S_n,S) \conv{n}{} 0$, $\norm{\mR_n -\mR}_\mK \conv{n}{} 0$, and $S_n$ is almost-surely non empty, take $n$ large enough that $S_n\ne\varnothing$ and $\|\mR_n-\mR\|_\mK<\infty$. Uniform continuity of $\mR$ gives $\omega_{\mR,\mK}(r):=\sup\{|\mR(f)-\mR(g)|:f,g\in \mK,\ d(f,g)\leq r\}\to 0$ when $r\to0^+$. Then inequalities
\begin{align*}
\abs{\inf_{f \in S_n} \mR_n(f)  
-
\inf_{f \in S} \mR(f)} & \leq \abs{\inf_{f \in S_n}\mR_n(f) - \inf_{f\in S_n}\mR(f)} + \abs{\inf_{f \in S_n}\mR(f) - \inf_{f\in S}\mR(f)}\\
& \leq \norm{\mR_n - \mR}_{\mK} + 
\omega_{\mR,\mK}(d(S_n,S))
\end{align*}
conclude the proof.
\end{proof}

Finally, we prove entropy bounds on $\mZ$. We point out that, in what follows, entropy bounds will be stated for classes of functions on $\mZ = \mX\times \acc{0,1}$, while entropy bounds in~\eqref{eq:Ck:entropy:bound} were derived on $\mX\subset \R^d$. The next proposition shows that this entails no loss of generality: bracketing numbers on $\mX\times\{0,1\}$ are controlled by those on $\mX$.

\begin{proposition}
\label{prop:Entropy:considerations}
For a function $f:\mX \times \{0,1\} \to \mathbb{R}$, we say that $f \in {C}^\mK_m(\mX\times\{0,1\})$ if both functions $f(\cdot,0)$ and $f(\cdot,1)$ belong to ${C}^\mK_m(\mX)$.
Given $P\in\mP(\mX\times\{0,1\})$, assume $p_s:=P(\mX\times\{s\})\in(0,1)$ and define $P^s(B):=P(B\times\{s\})/p_s$ for Borel $B\subset\mX$. Then $P=p_0(P^0\otimes\delta_0)+p_1(P^1\otimes\delta_1)$. For $1\leq r\leq\infty$, the bracketing numbers satisfy

\begin{equation}
\label{eq:entropy:X:01:X}
\brcover{\varepsilon,\mC^\mK_m(\mX\times\{0,1\}),L_r(P)}
\leq
\brcover{\varepsilon,\mC^\mK_m(\mX),L_r(P^0)} \brcover{\varepsilon,\mC^\mK_m(\mX),L_r(P^1)}.
\end{equation}
\end{proposition}

\begin{proof}[Proof of Proposition~\ref{prop:Entropy:considerations}.]
Call ${C}_s$ an $(\varepsilon, L_r(P^s))$ bracket covering of ${\mC}^\mK_m(\mX)$ for $s\in \{0,1\}$. We construct the bracket covering
\[
{C}_0\otimes{C}_1:=\acc{[l,u]:l(x,s)=l_s(x),\ u(x,s)=u_s(x),\ [l_s,u_s]\in{C}_s\,( s\in \acc{0,1})}.
\]
The endpoints are measurable; they need not belong to the smooth class.
Let us show that ${C}_0 \otimes {C}_1$ is an $(\varepsilon, L_r(P))$ covering of ${\mC}^\mK_m(\mX\times \{0,1\})$. Consider $f \in {\mC}^\mK_m(\mX\times\{0,1\})$, then for $s\in \acc{0,1}$, $f(\cdot,s) \in {\mC}^\mK_m(\mX)$ and there exist $[l_s,u_s] \in {C}_s$ such that $l_s \leq f(\cdot, s) \leq u_s$. Then defining $u$ and $l: \mX \times \acc{0,1} \to \R$ as $u(\cdot, s)= u_s$ and $l(\cdot, s)=l_s$ for $s\in \acc{0,1}$ provide that $f \in [l,u] \in {C}_0 \otimes {C}_1$. Finally, if $1\leq r <\infty$:
\begin{align*}
\norm{u-l}_{L_r(P)} 
&= \pat{\int_{\mX\times \{0,1\}} |u(z)-l(z)|^r  \,\rmd P(z)}^{\frac{1}{r}} \\
&= \pat{p_0\int_{\mX} |u_0(x)-l_0(x)|^r  \,\rmd P^0(x) + p_1\int_{\mX} |u_1(x)-l_1(x)|^r  \,\rmd P^1(x)}^{\frac{1}{r}}\\
&\leq \pat{p_0\,\varepsilon^r + p_1\,\varepsilon^r}^{\frac{1}{r}} = \varepsilon.
\end{align*}
One can follow the same line of proof with $r=\infty$, the conclusion follows.
\end{proof}

Since our analysis only involves the logarithm of bracketing numbers, and since the bounds of \citet[Corollary 2.7.2]{van1996weak} on $\brcover{\varepsilon,\mC^\mK_m(\mX),L_r(Q)}$ are uniform in the probability measure $Q$, inequality~\eqref{eq:entropy:X:01:X} yields
\[
\log \brcover{\varepsilon,\mC^\mK_m(\mX\times\{0,1\}),L_r(P)}
\leq \; 2 \sup_{Q\in\mP(\mX)} \log\brcover{\varepsilon,\mC^\mK_m(\mX),L_r(Q)}.
\]
This factor $2$ affects neither the rates nor the nature of our bounds. We may therefore state all entropy conditions on $\mX$ only as the discrete label does not increase the spatial dimension in the estimates we obtain.

\subsubsection{Conditions on discrepancies}
\label{subapp:condition:disc}
This section studies assumption~\ref{ass:discrepancy}. We prove uniform properties of discrepancies satisfying this assumption and its implications on the functions functions $\Phi$ and $\Phi_n$ from~\eqref{eq:Phi}. Then, we demonstrate that for a wide range of kernels defining MMD and cost function defining Sinkhorn the discrepancy satisfies this assumption.  

\paragraph{Discrepancies represented by suprema of integrals.}
In the following, a central argument to apply the empirical process theory will be to characterize discrepancies with probability metrics defined on regular classes of functions such as in Assumption~\ref{ass:discrepancy}.

Beforehand, we introduce notions of \emph{modulus of continuity} that will simplify the analysis. Let $(E,d_E)$ be a metric space. A function $f : E \to \R$ admits $\omega : [0,+\infty] \to [0,+\infty]$ as \emph{modulus of continuity} if $|f(u)-f(v)| \leq \omega(d_E(u,v))$ for every $u,v \in E$. Generalizing this notion to classes of functions, we define the \emph{modulus of continuity} of a class $\mG$ of functions from $E$ to $\R$ as 
\begin{equation}\label{eq:omega:unif:modulus}
\omega_\mG(r):= \sup \acc{|h(u)-h(v)|\;:\; h \in \mG,\, d_E(u,v)\leq r}. 
\end{equation}
Note that, for every $h \in \mG$ and $u,v \in E$, $|h(u)-h(v)|\leq\omega_\mG(d_E(u,v))$. Additionally, in case $\mG$ is equicontinuous, $\omega_\mG(r) \to 0$ when $r\to 0^+$. 

\begin{proposition}
\label{prop:uniform:modulus}
Let $I\subset\R$ be a compact interval and suppose that $\disc$ satisfies Assumption~\eqref{ass:discrepancy} so that it admits an integration class $\mG_I \subset \mC^q_{M_I}(I^2)$ in \eqref{eq:star:property}. Write $\omega_{\mG_I}$ for its modulus of continuity. Additionally, for $\mu,\nu \in \mP(\mX)$, define $\mu_0= \mu \otimes \delta_0$ and $\nu_1= \nu \otimes \delta_1$ in $\mP(\mZ)$. Then, for every continuous functions $f, g:\mX\times\acc{0,1}\to I$,
\begin{equation}
\label{eq:uniform:modulus}
|\disc(f_{\sharp}\mu_0,f_{\sharp}\nu_1)-\disc(g_{\sharp}\mu_0,g_{\sharp}\nu_1)|
\leq c\,\omega_{\mG_I}(\|f-g\|_\infty),\qquad c:=|c_1|+|c_2|+|c_3|,
\end{equation}
$c_1,c_2,c_3$ being the constants in Assumption~\eqref{ass:discrepancy}. Notice that the bound in~\eqref{eq:uniform:modulus} does not depend on the choice of the probability measures $\mu$ and $\nu$.
\end{proposition}

\begin{proof}
For any $\mu,\nu\in\mP(\mX)$ and $\mu_0$ and $\nu_1$ their embedding in $\mP(\mX\times \acc{0,1})$ as in the proposition, let $f_s:=f(\cdot,s)$ and $g_s:=g(\cdot,s)$ for $s\in \acc{0,1}$, then
\begin{multline*}
\abs{\sup_{\phi\in\mathcal{G}_I}\int\phi\,\mathrm{d}(f_{\sharp}\mu_0\otimes f_{\sharp}\nu_1)
-\sup_{\phi\in\mathcal{G}_I}\int_{\mathcal{X}^2}\phi\,\mathrm{d}(g_{\sharp}\mu_0\otimes g_{\sharp}\nu_1)}\\
\begin{aligned}
& = \abs{\sup_{\phi\in\mathcal{G}_I}\int\phi\,\mathrm{d}(f_{0\sharp}\mu\otimes f_{1\sharp}\nu)
-\sup_{\phi\in\mathcal{G}_I}\int_{\mathcal{X}^2}\phi\,\mathrm{d}(g_{0\sharp}\mu\otimes g_{1\sharp}\nu)}\\
&\leq\sup_{\phi\in\mathcal{G}_I}\int_{\mathcal{X}^2} 
\abs{\phi(f_0(x),f_1(x'))-\phi(g_0(x),g_1(x'))}\,\mathrm{d}(\mu\otimes\nu)(x,x') \hspace{2cm}\\
&\leq\omega_{\mG_I}(\|f-g\|_\infty).
\end{aligned}
\end{multline*}
The same calculation applies to the two same-label products in~\eqref{eq:star:property}. Multiply by $|c_1|,|c_2|,|c_3|$ and add to obtain~\eqref{eq:uniform:modulus}.
\end{proof}

\begin{remark}[Inheritance of continuity]
\label{rk:unif:modulus:Phi}
Let $M>0$. Under assumption~\ref{ass:discrepancy}, Proposition~\ref{prop:uniform:modulus} directly implies that population and empirical constraint functions $\Phi$ and $\Phi_n$ in~\eqref{eq:Phi} are uniformly continuous on $B_{\norm{\cdot}_\infty}(0,M)$ with the \emph{same} uniform modulus $c \omega_{[-M,M]}$, where $c$ is the constant from \eqref{eq:uniform:modulus} and $\omega_{\mG_{[-M,M]}}$ is the modulus of continuity associated to the integration class of their discrepancy $\disc$ for the interval $[-M,M]$.
\end{remark}

In the next two paragraphs, we show that MMD and the Sinkhorn divergence satisfy Assumption~\ref{ass:discrepancy} provided smoothness of the kernel or cost. Our results also apply to all discrepancies satisfying this assumption as it only relies on (bracketing-)entropy bounds of the class $\mG_I$.

\paragraph{MMD control.}
Let $\krnl$ be a continuous positive-definite kernel on a compact interval $I$, with RKHS $\mH_\krnl$. The feature map is bounded from boundedness of $\kappa$, so the Bochner embedding $\krnl\mu:=\int\krnl(\cdot,u)\,\rmd\mu(u)$ is defined for every finite signed measure on $I$. The reproducing property and Hilbert-space duality yield
\begin{equation}
\label{eq:MMD:class}
\begin{aligned}
\mmd_\krnl(\mu,\nu)
&=\|\krnl(\mu-\nu)\|_{\mH_\krnl}
=\sup_{\|h\|_{\mH_\krnl}\leq1}\int h\,\rmd(\mu-\nu)
=\sup_{g\in\mG}\int g\,\rmd(\mu\otimes\nu),\\
&\mG:=\{(u,v)\mapsto h(u)-h(v):\|h\|_{\mH_\krnl}\leq1\}.
\end{aligned}
\end{equation}
We point out that this formula concerns MMD rather than its square, and meets~\eqref{eq:star:property} with $(c_1,c_2,c_3)=(1,0,0)$. Continuity and compactness ensure that $\mG$ is uniformly bounded and equicontinuous. On a noncompact domain, continuity alone would not ensure integrability of the kernel embedding.

The next lemma places an RKHS ball in a smooth class with controlled entropy.
\begin{lemma}
\label{lem:RKHS:inclusion}
Let $U\subset\R^d$ be open, $\mK \subset U$ compact, and let $\kernel$ be a positive-definite kernel on $U$ with continuous $D^{\balpha,\balpha}\kernel$ for $|\balpha|\leq k$. Then every $f\in\RKHS$ has continuous derivatives up to order $k$, and
\begin{equation}
\label{eq:rkhs:derivative:bound}
\norm{f}_{k,\infty;\mK_0}\leq a \norm{f}_\RKHS,
\qquad a:=\max_{|\balpha|\leq k}\sup_{x\in \mK}
\bigl(D^{\balpha,\balpha}\kernel(x,x)\bigr)^{1/2}<\infty.
\end{equation}
Previous inequality directly provides $B_\RKHS(0,R)\subset C^k_{aR}(\mK)$.
\end{lemma}
\begin{proof}
Continuous differentiability follows from~\citet[Corollary~4.36]{steinwart2008SupportVector}. The derivative reproducing inequality is $|D^{\balpha}f(x)|\leq\norm{f}_\RKHS\bigl(D^{\balpha,\balpha}\kernel(x,x)\bigr)^{1/2}$~\citep[(4.24)]{steinwart2008SupportVector} for all $x\in \mK$. Then, maximizing over $x\in \mK$ and the finite set of indexes $|\balpha|\leq k$ proves the bound $a< \infty$.
\end{proof}

Consequently, if $\krnl$ is $q$-times continuously differentiable on a neighborhood of $I^2$, the MMD class $\mG$ in~\eqref{eq:MMD:class} is contained in $\mC^q_{2a}(I^2)$, with the corresponding neighborhood constant $a$ from Lemma~\ref{lem:RKHS:inclusion}. 

\paragraph{Sinkhorn control.}
We use the dual representation from~\citet{genevay2019EntropyRegularizedOptimal,delara2023diffeomorphic}. Fix $\varepsilon>0$ and a compact $\mK\subset\R^d$, and assume that the cost function $C$ has a $\mC^q$ extension to the fixed neighborhood used for the smoothness bounds. Uniformly over probabilities $\mu,\nu$ on $\mK$, normalized optimal potentials have $\mC^q$-norms upper bounded by $m=m(C,\mK,q,\varepsilon)$~\citep[Lemma~4.1]{delara2023diffeomorphic}. Reformulation of $\ot$ with potentials provide:
\begin{equation}
\begin{aligned}
\ot(\mu,\nu)=\sup_{\phi,\psi\in \mC^q_M(\mK)}\int_{\mK^2}h_\varepsilon^{\phi,\psi}\,\rmd(\mu\otimes\nu),
\\
h_\varepsilon^{\phi,\psi}(x,y):=\phi(x)+\psi(y)-\varepsilon e^{(\phi(x)+\psi(y)-C(x,y))/\varepsilon}+\varepsilon.
\end{aligned}
\end{equation}
The chain and product rules in~\citet[Proposition A.2]{delara2023diffeomorphic} provides the existence of a constant $M_\mK>0$ such that $\mG:=\{h_\varepsilon^{\phi,\psi}:\phi,\psi\in \mC^q_M(\mK)\}\subset \mC^q_{M_K}(\mK^2)$. Thus $\Sink(\mu,\nu):=\ot(\mu,\nu)-\tfrac12\ot(\mu,\mu)-\tfrac12\ot(\nu,\nu)$ satisfies~\eqref{eq:star:property} with $(c_1,c_2,c_3)=(1,-1/2,-1/2)$, in particular for $\mK=I$.

\subsection{Regression}
\label{appendix:asympt:res}

This section focuses on Theorems~\ref{thm:a.s.:conv:empiric:Loss} and \ref{thm:conv:asympt:sol}.

\subsubsection{Convergence of the risk} 

\begin{proof}[Proof of Theorem~\ref{thm:a.s.:conv:empiric:Loss}]
Suppose Assumptions~\ref{ass:data},  \ref{ass:target}, \ref{ass:discrepancy}, and \ref{ass:kernel:diff} hold. By Lemma~\ref{lem:RKHS:inclusion}, $\mF=B_\RKHS(0,R)\subset \mC^k_{aR}(\mX\times\{0,1\})$. We keep $\mF$ equal to the RKHS ball when bounding the penalty; and from Proposition~\ref{prop:Entropy:considerations}, we will use entropy bounds for the smooth class $\mC^k_{a R}(\mX)$ .
One can control the convergence of difference of the risks writing,
\begin{align*}
\sup_{f\in \mF}\acc{
\abs{
\mR_n(f)-\mR(f)
}}
\; \leq \; &
\abs{ \widehat \tau_n -\tau }R^2 \;+\; 
\underbrace{
\sup_{f\in \mF} \acc{
\abs{
n^{-1}\norm{f(\bz) - \by}^2_{\bI_n} - \Esp \cro{|f(Z)-Y|^2}
}}}_{A_n} \;+\; \\
&
\qquad \underbrace{
\sup_{f\in \mF} \acc{
\lambda 
\abs{ 
\disc (f_\sharp P^0_{n_0} , f_\sharp P^1_{n_1}) -
\disc \pat{f_\sharp P^0 , f_\sharp P^1}
}}}_{B_n},
\end{align*}
and control separately $A_n$ and $B_n$. 
For $f\in\mF$, $\norm{f}_\infty\leq aR$, so every $(f_s)_\sharp\mu$ is supported on $I =[-aR,aR]$.

\paragraph{Control of $A_n$.} We control $A_n$ through the following decomposition. Almost-sure convergence uses integrable brackets; applying Proposition~\ref{prop:mean:control} and classical inequalities. We can first write that for any $f \in \mF$
\begin{multline*}
\abs{n^{-1}\norm{f(\bz) - \by}^2_{\bI_n} - \Esp\cro{\abs{f(Z)-Y}^2}} \\
\begin{aligned}
&\leq
\abs{n^{-1}\sum_{i=1}^n \bigl(f(z_i)-f^\star(z_i)\bigr)^2  - \Esp\cro{\abs{f(Z)-f^\star(Z)}^2}}  + 2\abs{n^{-1}\sum_{i=1}^n \xi_i f(z_i) - \Esp\cro{\xi f(Z)}} \\
& \quad + 2\abs{n^{-1}\sum_{i=1}^n \xi_i f^\star(z_i) - \Esp\cro{\xi f^\star(Z)}} 
+ \abs{n^{-1}\sum_{i=1}^n \xi_i^2 - \Esp\cro{\xi^2}}
\end{aligned}
\end{multline*}
and get a control on each of these terms separatly. 

The last two terms do not depend on $f$. Both converge almost-surely to zero by the strong law, since $\xi f^\star(Z)$ and $\xi^2$ are integrable. For any $\zeta\in L^2$ and i.i.d. copies $\zeta_i$, Cauchy--Schwarz and independence give $\Esp|n^{-1}\sum_i\zeta_i-\Esp\zeta|\leq\sqrt{\var{\zeta}}/\sqrt n$. Apply this to $\zeta=\xi f^\star(Z)$ and $\zeta=\xi^2$: they have finite second moments because $f^\star$ is bounded and $\xi\in L^4(\Omega)$.

For the first two terms, call $\mF-f^\star := \acc{f - f^\star \;:\; f \in \mF}$ and $(\mF - f^\star)^2 := \acc{(f-f^\star)^2 \;:\; f \in \mF}$, we will show that there exists a constant $c := c(\mX; d; k )$ such that for all $\varepsilon >0$,
\[
\log \brcover{\varepsilon, (\mF-f^\star)^2, L_r(P_Z)} \leq c \varepsilon^{-d/k}, \qquad \forall i\in \acc{1,2}.
\]
For bounded classes, Proposition~\ref{prop:Glivenko-Cantelli-class} gives almost-sure convergence, and Proposition~\ref{prop:mean:control} gives a mean bound when $d/k<2$. 
First, as $\mF \subset \mC^k_{a R}(\mX\times\acc{0,1})$, \citep[Corollary 2.7.2]{van1996weak} together with Proposition~\ref{prop:Entropy:considerations}  provides a constant $c_1 := c_1(\mX, d, aR, k)$ such that
\[
\log \brcover{\varepsilon, \mF, \norm{\cdot}_\infty} \leq c_1 \varepsilon^{-d/k}.
\]
Now, because translation by $f^\star$ does not change $L_r(P_Z)$-distances, we have $\brcover{\varepsilon,\mF-f^\star,L_r(P_Z)} = \brcover{\varepsilon,\mF,L_r(P_Z)}$. Since $\mF \subset B_{\norm{\cdot}_\infty}(0,aR)$ and $f^\star$ is bounded: $\mF-f^\star \subset B_{\norm{\cdot}_\infty} \left(0,M\right)$, $M:= aR+\norm{f^\star}_\infty$. Finally, because $t\mapsto t^2$ is Lipschitz on
$\left[-M,M\right]$, for every
$g,h\in\mF-f^\star$ we have
\[
\norm{g^2-h^2}_{\infty}
\leq 
2M\norm{g-h}_{\infty}.
\]
Hence, the covering numbers of $(\mF-f^\star)^2$ are controlled by those of $\mF$:
\begin{equation}
\label{eq:br:cov:lipschitz:comp}
\brcover{\varepsilon,(\mF-f^\star)^2,\norm{\cdot}_\infty}
\leq
\brcover{\frac{\varepsilon}{4M},\mF,\norm{\cdot}_\infty}.
\end{equation}
Indeed, the Lipschitz constant $L:=2 M$ of the function $t \mapsto t^2$ on $[-M,M]$ provide that an $\varepsilon/2L$ bracket covering $[l_1,u_1], \cdots, [l_p, u_p]$ of $\mF'$ provides an $\varepsilon$-bracket covering of $(\mF')^2$ with $[l_1^2-\varepsilon/2,u_1^2+\varepsilon/2], \cdots, [l_p^2-\varepsilon/2
, u_p^2 + \varepsilon/2]$. Thus, $(\mF-f^\star)^2$ has the same order of entropy as $\mF$.

Finally, we control the term:
\[
\sup_\mF \abs{n^{-1}\sum_{i=1}^n \xi_i f(z_i) - \Esp\cro{\xi f(Z)}}.
\]
Set $\mG_1 := \acc{\R\times \mZ \ni (t, z) \mapsto t f(z)\; :\; f \in \mF}$. Let $f:\mZ \to \R$ be a function and $[u,l]$ a bracket containing $f$, for any $(t,z)\in \R\times \mZ$, setting $t^+ = \max(t,0)$, $t^- = \max(-t,0)$, such that $t=t^+-t^-$, define
\[
\widetilde{l}(t,z) = t^+ l(z) - t^- u(z), \quad \text{and} \quad  \widetilde{u}(t,z) := t^+ u(z) - t^- l(z), 
\]
then, the bracket $[\widetilde{l}, \widetilde{u}]$ contains the function $(t,z) \mapsto t f(z)$. The Hölder inequality provides for any $r\geq1$: 
\begin{equation}
\label{eq:br:cov:prod:Lr}
\norm{\widetilde{u}-\widetilde{l}}_{L_r(P_{(\xi, Z)})} \leq \norm{\xi}_{L_r} \norm{u-l}_{\infty},
\end{equation}
hence, $\log \brcover{\mG_1, \varepsilon, L_r(P_{(\xi, Z)})} \leq \brcover{\mF, \varepsilon/\norm{\xi}_{L_r}, \norm{\cdot}_{\infty}}$. The almost-sure convergence follows setting $r=1$ in~\eqref{eq:br:cov:prod:Lr} and from Proposition~\ref{prop:Glivenko-Cantelli-class}. While setting $r=2$ in~\eqref{eq:br:cov:prod:Lr} together with the fact that bracketing entropy number control entropy number and applying Proposition~\ref{prop:mean:control} whenever $d/k>2$ provide the mean control.
\end{proof}

\paragraph{Control of $B_n$.} From~\eqref{eq:star:property},
\[
B_n/\lambda \leq \Delta_n^{0,1}+\Delta_n^{0,0}+\Delta_n^{1,1},\qquad
\Delta_n^{s,s'}:=|c_{s,s'}|\,\|P^s_{n_s}\otimes P^{s'}_{n_{s'}}-P^s\otimes P^{s'}\|_{\mG\circ \mF},
\]
where $c_{0,1}=c_1$, $c_{0,0}=c_2$, $c_{1,1}=c_3$ and $\mG \circ \mF:=\{g \circ f \;:\; f\in\mF,\ g\in\mG_I\}$.  For a generic pair $(s,s')\in \acc{0,1}^2$, use the identity
\[
P^s_{n_s}\otimes P^{s'}_{n_{s'}}-P^s\otimes P^{s'}
=(P^s_{n_s}-P^s)\otimes P^{s'}+P^s_{n_s}\otimes(P^{s'}_{n_{s'}}-P^{s'}).
\]
Thus the product fluctuation is bounded by two one-sample section-class fluctuations.
Because $P_n$ is an empirical process of $P$, so are the processes $P^s_{n_s}$ of $P^s$ with $n_s$ following a Binomial distribution of parameters $\Bi(p_s, n)$, $s \in \acc{0,1}$. 
Applying the chain rule compositions in 
\citet[Proposition A.2]{delara2023diffeomorphic} provides the existence of a constant $m'>0$ such that $\mG\circ \mF \subset \mC^{\min(q,k)}_{m'} (\mX\times\mX)$ and because $n_s \convas{n} +\infty$, \citet[Theorem 2.4.1]{van1996weak} provides that $B_n \convas{n} 0$ on the intersections events of probability one $(n_s \conv{n}{} +\infty)$, $s\in \acc{0,1}$. Finally, for $(s,s')\in \acc{0,1}^2$ and $d/\min(q,k) < 2$, Proposition~\ref{prop:mean:control} provides the existence of an integer $n_0\in \N$ and constants $A^{s,s'} := A^{s,s'}(\mX, d, q, k, aR)$ such that
\[
\Esp \cro{\Delta^{s,s'}_n \mid n_s = l , n_{s'} = n-l} \leq A^{s,s'}/\sqrt{\min(l, n-l)}, \qquad  \forall l \in \acc{n_0, n_0+1, \ldots, n-n_0}.
\]
It follows that for any $\lambda \in (0,1)$ and $n$ satisfying $\lambda n \geq n_0$:
\begin{align*}
\Esp \cro{\Delta^{s,s'}_n} & =  \sum_{l=0}^n \Esp \cro{\Delta^{s,s'}_n \mid n_s = l,\, n_{s'} = n-l} \Prob(n_s=l) \\
& \leq  \sum_{l=\lambda n}^{n-\lambda n} \frac{A^{s,s'}\Prob(n_s=l)}{\sqrt{\min(l, n-l)}}  + m' \Prob(n_s < \lambda n \text{ or } n_{s'} < \lambda n)\\
& \leq \frac{A^{s,s'}}{\sqrt{\lambda n}} + m' \pat{\Prob(n_s < \lambda n) + \Prob( n_{s'} < \lambda n)}\\
&\leq \frac{A^{s,s'}}{\sqrt{\lambda n}} +
\exp \pat{-\pat{\frac{\lambda}{p_s}-1}^2 (p_s/2) n} + \exp \pat{-\pat{\frac{\lambda}{p_{s'}}-1}^2 (p_{s'}/2) n}
\end{align*}
where the bound of $\Prob(n_s < \lambda n) + \Prob( n_{s'} < \lambda n)$ is a consequence of Chernoff's inequality bound:
\[
\Prob(n_s \leq (1-\alpha) \Esp\cro{n_s}) \leq \exp\pat{- \frac{\alpha^2 \Esp \cro {n_s} }{2}}, \qquad \forall \alpha \in (0,1).
\]
For the binomial distribution $\Esp \cro{n_s}=p_sn$, the control follows from taking $p = \min(p_s,p_{s'})$ and $\lambda = p/2$, leading to inequality $\Prob(n_s < \lambda n) + \Prob(n_{s'} < \lambda n) \leq 2 e^{-\tfrac{1}{8} p n} = o(n^{-1/2})$. The previous results extends naturally to $B_n$ as it is bounded by a finite sum of the previous term.

\subsubsection{Convergence of the minimizers}
%Proof of Theorem~\ref{thm:conv:asympt:sol}
The following intermediary lemma will serve to prove Theorem~\ref{thm:conv:asympt:sol}.
\begin{lemma}
\label{lem:lsc:loss}
Let $\mZ=\mX\times\{0,1\}$ be compact metric, let $(Z,Y)$ have $Z\in\mZ$ and $Y\in L^2$, and let $P^0,P^1$ be probabilities on $\mX$. Suppose that $\disc$ is jointly continuous for weak convergence on $\mP(I)^2$ for every compact interval $I\subset\R$. Let $\RKHS$ be a RKHS of measurable functions on $\mZ$ with bounded measurable kernel $\kernel$. The loss $\mR$ defined for any $f$ as
\[
\mR(f) = \underbrace{\tau \norm{f}^2_{\RKHS}}_{\mR_1(f)} + 
\underbrace{\Esp \cro{|f(Z)-Y|^2}}_{\mR_2(f)} + 
\underbrace{\lambda \disc \pat{f_\sharp P^0 , f_\sharp P^1}}_{\mR_3(f)}
\]
is the sum of a weakly sequentially lower semicontinuous function\footnote{Here weak sequential lower semicontinuity means that if $f_n$ converges weakly to $f$ then $\mR(f)\leq\liminf_n\mR(f_n)$. This is the property used in the proofs.} $\mR_1:\RKHS\to\R$ and a weakly sequentially continuous function $\mR_2+\mR_3:\RKHS\to\R$.
\end{lemma}

\begin{proof}[Proof of Lemma~\ref{lem:lsc:loss}]
Consider $(f_n)_n$ a sequence weakly converging to $f$, i.e. $\scalar{f_n}{g} \conv{n}{} \scalar{f}{g} \forall g\in \RKHS$.

\paragraph{Lower-semi-continuity of $\mR_1$.} From Cauchy--Schwarz inequality:
\[
\norm{f}^2_\RKHS = \lim_n \scalar{f}{f_n}_\RKHS \leq \liminf_n \norm{f_n}_\RKHS \norm{f}_\RKHS,
\]
so $\norm{\cdot}_\RKHS$ is lower semicontinuous with respect to the weak topology. Now, as $t \mapsto t^2$ is continuous, non-decreasing on $\R_+$, $\norm{\cdot}^2_\RKHS$ is weakly lower semicontinuous as composition of a continuous non-decreasing function with a weakly lower semicontinuous function.

\paragraph{Sequential continuity of $\mR_2$.} As a consequence of the uniform-boundedness principle~\citep[Theorem 2.2]{brezis2011FunctionalAnalysis}:\footnote{This principle is also referred to as Banach-Steinhaus' Theorem.} $\sup_{n} \norm{f_n}_{\RKHS}\leq M < \infty$, hence, $\sup_{n} \norm{f_n}_{\infty} \leq M\sup_{z\in\mZ}\sqrt{\kernel(z,z)} <\infty$. Moreover, for any $x\in\mZ$, $|f_n(x)-f(x)|= \abs{\scalar{f_n-f}{\kernel(\cdot,x)}_\RKHS} \conv{n}{} 0$, and so, $f_n$ converges pointwise to $f$. The squared losses are bounded by $2M^2\sup_z\kernel(z,z)+2Y^2$, an integrable variable. Dominated convergence gives $\Esp|f_n(Z)-Y|^2\conv{n}{}\Esp|f(Z)-Y|^2$, so $\mR_2$ is weakly sequentially continuous.

\paragraph{Sequential continuity of $\mR_3$.} We first show that for any probability measure $\mu$, $(f_{n \sharp} \mu)_n$ weakly converges to $f_{\sharp} \mu$. In particular, we will show that for all functions $h: \R\to \R$, continuous and bounded, $\int h \, \rmd (f_{n \sharp} \mu) \conv{n}{} \int h\,  \rmd (f_{\sharp} \mu)$.
Using the push-forward change-of-variable formula, we can rewrite
$\int h \rmd (f_{n \sharp} \mu) = \int_\mX h\circ f_n (z) \, \rmd \mu(z)$ and $(f_{\sharp} \mu)h = \int_\mX h\circ f(z) \, \rmd \mu(z)$. 
As $f_n$ converges simply to $f$ and $h$ is continuous, $h\circ f_n$ converges simply to $h\circ f$. Moreover, because $h$ is bounded, $h\circ f_n$ is bounded. The dominated convergence theorem provides the convergence. 
Finally, as $\disc$ is jointly weakly continuous, the function $\mR_3$ is weakly sequentially continuous.
\end{proof}

We now turn to proving Theorem~\ref{thm:conv:asympt:sol}.

\begin{proof}[Proof of Theorem~\ref{thm:conv:asympt:sol}]
Suppose Assumptions~\ref{ass:data}, \ref{ass:discrepancy}, and \ref{ass:kernel:diff} hold. Because $\tau$ in front of the $\norm{\cdot}_{\RKHS}$ being positive, let $\epsilon_j \conv{j}{} 0$ and $f_j$ be such that $\mR(f_j) \leq \inf_{f\in \RKHS} \mR(f) + \epsilon_n$, then $\norm{f_j}_{\RKHS}$ are uniformly bounded.  Weak sequential compactness of bounded sets in a Hilbert space (Banach-Alaoglu's Theorem~\citep[Theorem 3.16]{brezis2011FunctionalAnalysis}), gives a further subsequence, denoted $f_{j_l}$, call $\bar f$ its weak limit. Because $\mR$ is weakly sequentially lower semicontinuous from Lemma~\ref{lem:lsc:loss}, $\bar f$ is a minimizer of $\mR$. The same argument holds for empirical losses and sets $\mG_n$, proving non-emptiness used below.

For any $n>0$, let $\widehat{f}_n$ be a solution of $\mG_n$, the optimality condition of $\pred_n$ implies $\mR_n(\pred_n)\leq \mR_n(0)$, again implying, $\|\pred_n\|^2_\RKHS \leq \norm{\by}^2_{\bI_n} / \widehat \tau_n$.
Since $n^{-1}\|\by\|_{\bI_n}^2\convas{n}\Esp Y^2$ and $\widehat \tau_n\conv{n}{}\tau>0$. Work on the common probability-one event on which the strong law hold and take $R^2 : = \max\; (\sup_n n^{-1}\|\by\|_{\bI_n}^2/\widehat \tau_n, \Esp\cro{Y^2}/\tau) <\infty$, then $B_{\norm{\cdot}_{\RKHS}}(0,R)$ contains all empirical and asymptotic minimizers $\mG_n$ and $\mG$.

Suppose, \emph{ad absurdum}, for a fixed outcome in this event, that the conclusion fails. There exists some $\varepsilon>0$, a subsequence $n_j\to\infty$, and $\pred_{n_j}\in\mG_{n_j}$ satisfy $d(\pred_{n_j},\mG^\star)>\varepsilon$. The sequence is almost-surely bounded in $\RKHS$. Weak sequential compactness of bounded sets in a Hilbert space, gives a further subsequence, denoted the same way, such that $\pred_{n_j}$ converges weakly to $\bar f\in\RKHS$.
On probabilities supported in a fixed compact interval, representation~\eqref{eq:star:property} with bounded equicontinuous $\mG_I$ implies weak continuity: approximate its compact uniform closure by finitely many functions and apply weak convergence to each product integral. Thus Lemma~\ref{lem:lsc:loss} applies. For $g^\star\in\mG^\star$, optimality gives $\mR_{n_j}(\pred_{n_j})\leq\mR_{n_j}(g^\star)$. Uniform convergence on a ball containing these functions, Theorem~\ref{thm:a.s.:conv:empiric:Loss} together with boundedness of $\norm{\widehat{f}_{n_j}}_{\RKHS}$ provide $|\mR_{n_j}(\pred_{n_j})-\mR(\pred_{n_j})|\convas{j} 0$. Consequently,
\[
\mR(\bar f)\leq\liminf_j\mR_{n_j}(\pred_{n_j})
\leq\limsup_j\mR_{n_j}(\pred_{n_j})\leq\mR(g^\star).
\]
So $\bar f\in\mG^\star$ and all inequalities are equalities, implying that $\mR(\pred_{n_j})\conv{j}{}\mR(\bar f)$. The weak sequential continuity of $\mR_2+ \mR_3$ in $\mR$ implies $\tau\|\pred_{n_j}\|_\RKHS^2\conv{j}{}\tau\|\bar f\|_\RKHS^2$. Since $\tau>0$, weak convergence and convergence of norms imply strong convergence in $\RKHS$: $f_{n_j} \conv{j}{\RKHS} \bar f$ contradicting $d_{\RKHS}(\pred_{n_j},\mG^\star)>\varepsilon$.
\end{proof}

\subsection{noise variance estimation}
\label{sec:asympt:tau:proof}
This section addresses the proof of Theorem~\ref{thm:consistency:tau}. Section~\ref{subsec:intermediary} proves intermediary results used in the demonstration (Lemma~\ref{prop:un:espn}, Propositions~\ref{prop:laplace}, \ref{prop:an:conv:tau}, \ref{prop:un:espn}), Section~\ref{subsec:scheme:proof} presents this demonstration, and Section~\ref{subapp:additional} proves additional results.

%Let $W \sim \mGP(0,\kernel)$ be a GP on $\mZ$, suppose that $W$ is  almost-surely continuous and write $\Pi$ for its law, which is a probability measure over $\mC(\mZ)$. Fix $\delta > 0$. We recall that $\B:=\supp\Pi=\overline{\RKHS}^{\,\|\cdot\|_\infty}$, with $\|\cdot\|_\B:=\|\cdot\|_\infty$, and that $\solset$ and $\solset_n$ are the sets of $\delta$-fair functions in the space of almost-sure realizations of the GP defined in~\eqref{eq:solset:Banach}. Suppose that assumptions \ref{ass:data}, \ref{ass:discrepancy}, \ref{ass:kernel:diff}, \ref{ass:min:localization},\ref{ass:strict:sublevelset:density} hold and that $\tau^\star$ defined in~\eqref{eq:a_n:tau:star} is positive.

\subsubsection{Intermediary results}\label{subsec:intermediary}

We prove a series of intermediary results employed in the proof of Theorem~\ref{thm:consistency:tau}, following the setting and notation from Section~\ref{subsec:asymptotic:consistency:tau}. Each of these result represents a step towards showing that the minimizers of the likelihood $L_n$ converge to $\tau^\star$ as $n$ tends to infinity. Throughout, $W \sim \mGP(0,\kernel)$ is a GP on $\mZ$ with law denoted by $\Pi$ for simplicity.

The first step consists in ensuring that the probability measures involved in the marginal likelihood, and therefore the marginal likelihood itself, are well-defined.

\begin{lemma}\label{lem:conditional_measures}
Under Assumption~\ref{ass:kernel:diff}, the sets $\solset$ and $\solset_n$ from \eqref{eq:solset:Banach} as well as the conditional probability measures $\Pi(\cdot|\solset)$ and $\Pi(\cdot|\solset_n)$ are well-defined.
\end{lemma}

\begin{proof}
As mentioned at the beginning of Section~\ref{subsec:asymptotic:consistency:tau}, the regularity on $\kernel$ guaranteed by Assumption~\ref{ass:kernel:diff} ensures that the realization of $W$ are almost-surely in $\mC(\mZ)$. This implies through \citet[Lemma~5.1]{vaart2008ReproducingKernel} that $\solset$ and $\solset_n$ are well-defined.

Next, we turn to the conditional probability measures. According to Proposition~\ref{prop:uniform:modulus}, for any compact interval $I:=[-M,M]\subset \R$, the modulus of continuity of both $\Phi$ and $\Phi_n$ on $B_{\B}(0,M)$ exist and equals $c \omega_{\mG_I}$, where $c$ and $\omega_{\mG_I}$ are the constants derived from the discrepancy as specified in the proposition. On this basis, we prove that $\Pi(\solset_n)$ and $\Pi(\solset)$ are positive. Since $\Phi_n(0)=\Phi(0)=0$, one can always choose $r_0$ such that $0<r_0<1$ with $c\omega_{\mG_{[-1,1]}}(r_0)<\delta$. The open ball $B_\B(0,r_0)$ is contained in $\solset$ and $\solset_n$, leading to $\Pi(\solset),\Pi(\solset_n)\geq \Pi(B_\B(0,r_0))>0$. This shows that $\Pi_{\solset}:=\Pi(\cdot\cap\solset)/\Pi(\solset)$ and $\Pi_{\solset_n}:=\Pi(\cdot\cap\solset_n)/\Pi(\solset_n)$ are well defined.
\end{proof}

The second step establishes bounds on the likelihood. This will serve to prove convergence by double inequality.

\begin{proposition}[Conditional Laplace bounds]
\label{prop:laplace}
Suppose that Assumption~\ref{ass:kernel:diff} holds so that $\Pi_{\solset_n}$ is well-defined. Let $\mQ_n$ and $a_n$ be defined as in, respectively, \eqref{eq:square:loss} and \eqref{eq:a_n:tau:star}, and write $\ell_n := n^{-} \log L_n$. Then, for every $n\in \N$, for any realized dataset $(\bz, \by)\in \mZ^n\times \R^n$, and for any $\tau>0$, 
\begin{equation}
\label{eq:tau:likelihood:integral}
L_n(\tau)=\int_\B(2\pi\tau)^{-n/2}\exp\pat{-n\mQ_n(f)/(2\tau)}\,\rmd\Pi_{\solset_n}(f).
\end{equation}
Moreover, for all $h\in\B$ and $r>0$,
\begin{align*}
\ell_n(\tau)&\leq -\frac12\log(2\pi\tau)-\frac{a_n}{2\tau},\tag{\eqref{eq:upper}}\\
\ell_n(\tau)&\geq -\frac12\log(2\pi\tau)-\frac{(\sqrt{\mQ_n(h)}+r)^2}{2\tau}
+\frac1n\log\Pi_{\solset_n}(B_\B(h,r)).\tag{\eqref{eq:lower}}
\end{align*}
The lower bound is interpreted with $\log0=-\infty$ when the displayed conditional ball probability is zero.
\end{proposition}

\begin{proof}
Define the density function $\varphi_\tau(\bv):=(2\pi\tau)^{-n/2}\exp(-\norm{\bv}^2_{\bI_n}/(2\tau))$. Given a function $f\in \B$, the auxiliary response $f(\bz)+\bepsilon_\tau$ has density $\bw \mapsto\varphi_\tau(\bw-f(\bz))$. Therefore, for every Borel $C\subset\R^n$, its mixture probability is $\int_\B\int_C\varphi_\tau(\bw-f(\bz))\,\rmd \bw\,\rmd\Pi_{\solset_n}(f)$.
Tonelli identifies its density as $\bw\mapsto\int_\B\varphi_\tau(\bw-f(\bz))\,\rmd\Pi_{\solset_n}(f)$. Evaluating it at the observed $\by$ gives~\eqref{eq:tau:likelihood:integral}, since $\norm{\by-f(\bz)}^2_{\bI_n}=n\mQ_n(f)$. In particular, $0<L_n(\tau)<\infty$. On $\solset_n$, $\mQ_n(f)\geq a_n$, and $\Pi_{\solset_n}(\solset_n)=1$; bounding the integrand by $(2\pi\tau)^{-n/2}e^{-na_n/(2\tau)}$ proves~\eqref{eq:upper}.
For $f\in B_\B(h,r)$, the triangle inequality gives
$\sqrt{\mQ_n(f)}=n^{-1/2}\norm{\by-f(\bz)}_{\bI_n}\leq n^{-1/2}\acc{\norm{\by-h(\bz)}_{\bI_n}+\norm{f(\by)-h(\by)}_{\bI_n}}\leq \sqrt{\mQ_n(h)}+r$.
Restricting the integral to $B_\B(h,r)$ and use that the exponential decreases with $\mQ_n(f)$ proves~\eqref{eq:lower}. 
\end{proof}

The following lemma reuses the qualitative bracket, multiplier and section-class arguments of the proof of Theorem~\ref{thm:a.s.:conv:empiric:Loss}. Compactness replaces its quantitative smoothness assumptions; the mean-rate estimates are not used.

\begin{lemma}[Uniform laws on a compact class]
\label{lem:compact:uniform:laws}
Let $\mK_0\subset \mC(\mZ)$ be nonempty and compact in the uniform norm. Let $(\Phi, \Phi_n)$ and $(\mQ,\mQ_n)$ be defined as in, respectively, \eqref{eq:Phi} and \eqref{eq:square:loss}. Under Assumptions~\ref{ass:data}, \ref{ass:discrepancy}, $\|\mQ_n-\mQ\|_{\mK_0} \convas{n}0$ and $\|\Phi_n-\Phi\|_{\mK_0}\convas{n}0$ . All four functions are continuous on $\mK_0$.
\end{lemma}

\begin{proof}
Fix $M:=\sup_{f\in K}\norm{f}_\infty$ and choose $I\supset[-M,M]$. Compactness implies $N_{[]}(\varepsilon,K,\|\cdot\|_\infty)<\infty$ for every $\varepsilon>0$: a finite cover by uniform balls gives brackets by subtracting and adding their radii. Clip their endpoints to $[-M,M]$.

For the squared risk $\mQ_n$ and $\mQ$, use exactly same decomposition of $A_n$ in the proof of Theorem~\ref{thm:a.s.:conv:empiric:Loss}, now with the decomposition $(Y-f(Z))^2=Y^2-2Yf(Z)+f(Z)^2$ and the decomposition of the empirical counterpart of $\mQ_n(f)$ and separate with the classical triangular inequality and follow exactly the same line of these of the proof for $A_n$ to prove $\|\mQ_n-\mQ\|_{\mK_0}\convas{n}0$. 

For the discrepancy, follow again the proof of the almost sure convergence of $B_n$. The class $\mG_I\circ \mK_0$ is bounded and equicontinuous: its modulus is bounded by $\omega_{\mG_I}$ in~\eqref{eq:uniform:modulus} composed with a common modulus of $\mK_0$ which exist as $K$ is a compact subset of  $\mC(\mZ)$ and $\mZ$ is compact. Then, Arzelà--Ascoli's Theorem provide finite entropy bounds. One can handle the empirical measures $P^0_{n_0}$ and $P^1_{n_1}$ as before.
Finally,~\eqref{eq:continuity:mQ} and its empirical version give continuity of the risks, and Proposition~\ref{prop:uniform:modulus} gives continuity of $\Phi,\Phi_n$.
\end{proof}

The above lemma serves to demonstrate the two following propositions, which imply the convergence of the bounds from Proposition~\ref{prop:laplace}, and thereby the convergence of the likelihood.

\begin{proposition}
\label{prop:an:conv:tau}
Let $a_n$ and $\tau^\star$ be defined as in \eqref{eq:a_n:tau:star}. Under Assumptions \ref{ass:data}, \ref{ass:discrepancy}, \ref{ass:kernel:diff}, and \ref{ass:min:localization}, $a_n \convas{n} \tau^\star$.
\end{proposition}
\begin{proof}
For $m\geq1$, set $S_{n,m}:=\solset_n\cap\mK_m$, $S_m:=\solset\cap\mK_m$, $a_{n,m}:=\min_{S_{n,m}}\mQ_n$ and $a_m:=\min_{S_m}\mQ$. These minima exist: the sets are closed subsets of a compact, contain zero, and the risks are continuous. Indeed, when $\norm{f}_\infty,\norm{g}_\infty\leq M$,
\begin{equation}
\label{eq:continuity:mQ}
|\mQ(f)-\mQ(g)|\leq2(M+\Esp|Y|)\|f-g\|_\infty,
\end{equation}
and the empirical version replaces $\Esp|Y|$ by $n^{-1}\sum_{i=1}^n|Y_i|$.

Fix $m$. Lemma~\ref{lem:compact:uniform:laws} gives $\|\mQ_n-\mQ\|_{\mK_m}\convas{n}0$ and $\|\Phi_n-\Phi\|_{\mK_m}\convas{n}0$. Theorem~\ref{thm:asympt:set:conv} applies: continuity of $\Phi$ follows from Proposition~\ref{prop:uniform:modulus}, uniform continuity of $\mQ$ has just been established in~\eqref{eq:continuity:mQ}, and strict-sublevel density is assumed. Hence $d_{\norm{\cdot}_\infty}(S_{n,m},S_m)\convas{n}0$. Proposition~\ref{prop:asympt:conv:constrained:loss} gives $a_{n,m}\convas{n}a_m$. Intersect these events over $m\geq1$ and call the resulting probability-one event $\Omega_0$.

Next, $a_m\conv{m}{}\tau^\star$. The sequence is non increasing and bounded below by $\tau^\star$. Given $\eta>0$, choose $f\in\solset$ with $\mQ(f)<\tau^\star+\eta$. Global strict-sublevel density and continuity of $\mQ$ give $h\in\B$ with $\Phi(h)<\delta$ and $\mQ(h)<\tau^\star+2\eta$. Continuity provides a neighborhood of $h$ consisting of strictly feasible functions with risk less than $\tau^\star+3\eta$. Density of $\bigcup_m\mK_m$ gives a point $g$ of this union in that neighborhood. Thus $\tau^\star\leq\lim_m a_m\leq\mQ(g)<\tau^\star+3\eta$, and $\eta \to 0$ proves the claim. Only density of the union is used here. 
 
On $\Omega_0$, $a_n\leq a_{n,m}$ implies $\limsup_n a_n\leq a_m$ for every $m$, hence $\limsup_n a_n\leq\tau^\star$. Intersect with the localization event. For each outcome, its single index $m_0$ gives $a_n\geq a_{n,m_0}-e_n$ almost-surely. Simultaneous convergence for every integer $m$ permits using this outcome-dependent $m_0$, and yields $\liminf_n a_n\geq a_{m_0}\geq\tau^\star$. Therefore $a_n\convas{n}\tau^\star$.
\end{proof}

\begin{proposition}
\label{prop:un:espn}
Under Assumptions \ref{ass:data}, \ref{ass:discrepancy}, \ref{ass:kernel:diff}, \ref{ass:min:localization}, and \ref{ass:strict:sublevelset:density}, there are nonnegative random sequences $u_n,\varepsilon_n\convas{n}0$, not depending on $\tau$, such that, almost-surely for all sufficiently large $n$, simultaneously for every $\tau>0$,
\begin{equation}
\label{eq:control:diff:h:ln}
|\ell_n(\tau)-\ell_\infty(\tau)|\leq u_n+\frac{\varepsilon_n}{\tau},
\end{equation}
where $\tau^\star$ is the minimum value defined in~\eqref{eq:a_n:tau:star} and $\ell_\infty$ the function defined in~\eqref{eq:ell:infty}
\end{proposition}
\begin{proof}
Let $\tau>0$. The almost sure convergence of the upper bound in~\eqref{eq:upper} to $\ell_\infty(\tau)$ is a direct consequence of Proposition~\ref{prop:an:conv:tau}.
We turn now to the almost sure convergence of the lower bound in~\eqref{eq:lower} to $\ell_\infty(\tau)$.
Fix a deterministic $h\in\B$ with $\Phi(h)<\delta$ and put $b_h:=\delta-\Phi(h)>0$. Choose $I_h:=[-\|h\|_\infty-1,\|h\|_\infty+1]$ and $0<r<1$ with $c\omega_{I_h}(r)<b_h/3$. Lemma~\ref{lem:compact:uniform:laws}, applied to the singleton $\{h\}$, gives $\Phi_n(h)\conv{n}{}\Phi(h)$ almost-surely. Once $\Phi_n(h)\leq\Phi(h)+b_h/3$, every $g\in B_\B(h,r)$ satisfies
$\Phi_n(g)\leq\Phi_n(h)+c\omega_{I_h}(r)<\Phi(h)+2b_h/3<\delta$.
The same modulus also gives $\Phi(g)<\delta$. Thus the fixed ball is contained in $\solset$ and, almost-surely, in $\solset_n$. almost-surely $\Pi_{\solset_n}(B_\B(h,r))=\Pi(B_\B(h,r))/\zeta_n \geq \Pi(B_\B(h,r)) > 0$ because $h\in\supp\Pi$. Hence,
$n^{-1}\log\Pi_{\solset_n}(B_\B(h,r))\conv{n}{}0$.

We now construct a single pair of errors valid for every $\tau>0$. By the global strict-sublevel density Assumption~\ref{ass:strict:sublevelset:density} and continuity of $\mQ$, choose deterministic $h_j\in\B$ with $\Phi(h_j)<\delta$ and $\tau^\star\leq\mQ(h_j)\leq\tau^\star+1/j$. Choose $0<r_j< 1/j$ with $c\omega_{I_{h_j}}(r_j)<b_{h_j}/3$. For every fixed $j$, Lemma~\ref{lem:compact:uniform:laws} gives $\mQ_n(h_j)\conv{n}{}\mQ(h_j)$ and $\Phi_n(h_j)\conv{n}{}\Phi(h_j)$ almost-surely. Intersect these events over $j$. On this event, define
\[
\begin{aligned}
j_n:=\max \{&j\in [n]\;:\;\abs{\mQ_n(h_j)-\mQ(h_j)}\leq1/j,
\Phi_n(h_j)-\Phi(h_j)\leq b_{h_j}/3,\\ 
& -n^{-1}\log\Pi(B_\B(h_j,r_j))\leq1/j\}.
\end{aligned}
\]
$j_n$ is almost-surely well-defined for $n$ large enough and $j_n\conv{n}{}\infty$ as each of the above values goes to zero for fixed $j$ when $n$ goes to infinity. 

Set $b_n:=(\sqrt{\mQ_n(h_{j_n})}+r_{j_n})^2$ and $u_n:=-n^{-1}\log\Pi(B_\B(h_{j_n},r_{j_n})) \geq0$. From definition of $j_n$, $b_n\conv{n}{}\tau^\star$ and $u_n\conv{n}{}0$, while the choice of $r_{j_n}$ ensures $B_\B(h_{j_n},r_{j_n})\subset\solset_n$ at that same $n$ and then $\Pi(B_\B(h_{j_n},r_{j_n})=\Pi_{\solset_n}(B_\B(h_{j_n},r_{j_n})$.  Injecting $h_{j_n}$ and $r_{j_n}$ in~\eqref{eq:lower} provide a subsequence almost-surely converging to $\ell_\infty(\tau)$.

\textbf{Construction of subsequences $\epsilon_n$ and $u_n$.} Previous sequence, together with~\eqref{eq:upper}, yields for any $n$,
\[
\label{eq:tau:final:sandwich}
-\frac{b_n-\tau^\star}{2\tau}-u_n
\leq\ell_n(\tau)-\ell_\infty(\tau)\leq\frac{\tau^\star-a_n}{2\tau}.
\]
And finally~\eqref{eq:control:diff:h:ln} holds for
$\varepsilon_n:=\tfrac12\max\{|a_n-\tau^\star|,|b_n-\tau^\star|\}\conv{n}{}0$ and $u_n$. Both these sequences converge almost-surely to zero.
\end{proof}

\subsubsection{Main result}\label{subsec:scheme:proof}

The proof simply consists of successively applying the intermediary results to demonstrate the convergence of the likelihood and then relating this convergence to the convergence of its minimizers.

\begin{proof}[Proof of Theorem~\ref{thm:consistency:tau}]
First of all, under Assumption~\ref{ass:kernel:diff}, the probability measures $\Pi_{\solset}$ and $\Pi_{\solset_n}$ are well posed, according to Lemma~\ref{lem:conditional_measures}. This allows us to write, for any $\tau>0$,
\[
L_n(\tau)=(2\pi\tau)^{-n/2}\int_{\B}\exp\left(-\frac{n\mQ_n(f)}{2\tau}\right)\,\rmd\Pi_{\solset_n}(f), \qquad \ell_n(\tau):=n^{-1}\log L_n(\tau),
\]
where the Pettis integral is correctly defined as $\B\subset \mC(\mZ)$, which is separable by compactness of $\mZ$ (Assumption~\ref{ass:data}).

Next, Proposition~\ref{prop:laplace} ensures that for any $n\in\N,\, h\in \B,\, r>0$:
\begin{align}
\ell_n(\tau)&\leq -\frac12\log(2\pi\tau)-\frac{a_n}{2\tau},\label{eq:upper}\\
\ell_n(\tau)&\geq -\frac12\log(2\pi\tau)-\frac{(\sqrt{\mQ_n(h)}+r)^2}{2\tau}
+\frac1n\log\Pi_{\solset_n}(B_\B(h,r)).\label{eq:lower}
\end{align}
where $\mQ_n$ is the empirical square loss in~\eqref{eq:square:loss} and $a_n := \inf_{\solset_n} \mQ_n$ the sequence from~\eqref{eq:a_n:tau:star}.

We then prove the convergence of these bounds. It follows from Assumptions~\ref{ass:data}, \ref{ass:discrepancy}, \ref{ass:kernel:diff},\ref{ass:min:localization}, and Proposition~\ref{prop:an:conv:tau} that $a_n \convas{n} \tau^\star$. This directly implies that the upper bound in~\eqref{eq:upper} converges to 
\begin{equation}\label{eq:ell:infty}
\ell_\infty(\tau):=-\frac12\log(2\pi\tau)-\frac{\tau^\star}{2\tau}.
\end{equation}
Moreover, it follows from Assumption~\ref{ass:strict:sublevelset:density} through Proposition~\ref{prop:un:espn} that the lower bound in~\eqref{eq:lower} almost-surely converges to $\ell_\infty(\tau)$. This result, together with Proposition~\ref{prop:an:conv:tau}, guarantees the existence of nonnegative random sequences $u_n,\varepsilon_n\convas{n}0$, not depending on $\tau$, such that, almost-surely for all sufficiently large $n$, simultaneously for every $\tau>0$
\[
|\ell_n(\tau)-\ell_\infty(\tau)|\leq u_n+\frac{\varepsilon_n}{\tau}.
\]

The final step amounts to relating the convergence of the likelihood to the convergence of its minimizers. We carry out the subsequent computations on the common probability-one event of the convergence $a_n\conv{n}{}\tau^\star$ and the bounds in~\eqref{eq:control:diff:h:ln}. For all sufficiently large $n$, $a_n\geq b:=\tau^\star/2>0$. Proposition~\ref{prop:laplace} gives $\ell_n(\tau)\leq H_b(\tau):=-\tfrac12\log(2\pi\tau)-b/(2\tau)$. Since $H_b(\tau)\to-\infty$ at both endpoints of $(0,\infty)$, choose fixed $0<\alpha<\tau^\star<\beta<\infty$ such that $H_b(\tau)<h(\tau^\star)-2$ outside $[\alpha,\beta]$. Meanwhile~\eqref{eq:control:diff:h:ln} gives $\ell_n(\tau^\star)>\ell_\infty(\tau^\star)-1$ almost-surely. Thus all values outside this interval are smaller than the value at $\tau^\star$.
For each such $n$, the integral formula in Proposition~\ref{prop:laplace} shows that $L_n$ is positive and continuous on $[\alpha,\beta]$: the integrand is continuous in $\tau$ and bounded by $(2\pi\alpha)^{-n/2}$. Dominated convergence applies to the probability $\Pi_{\solset_n}$. The maximum on $[\alpha,\beta]$ is attained, and the preceding strict comparison makes it a global maximum. Its set of maximizers is a closed subset of that compact interval.
Put $\eta_n:=u_n+\varepsilon_n/\alpha\conv{n}{}0$. Then $\sup_{\tau\in[\alpha,\beta]}|\ell_n(\tau)-\ell_\infty(\tau)|\leq\eta_n$. Since $\ell_\infty'(\tau)=(\tau^\star-\tau)/(2\tau^2)$, $h$ has its unique maximum at $\tau^\star$. Integrating this derivative between $\tau$ and $\tau^\star$, and using $\tau^2\leq\beta^2$ on the interval, gives $\ell_\infty(\tau^\star)-\ell_\infty(\tau)\geq|\tau-\tau^\star|^2/(4\beta^2)$. For any $\widehat\tau\in T_n$, optimality and the two uniform error bounds give
\begin{align*}
\frac{|\widehat\tau-\tau^\star|^2}{4\beta^2}
&\leq \ell_\infty(\tau^\star)-\ell_\infty(\widehat\tau) \leq \abs{\ell_\infty(\tau^\star)- \ell_n (\widehat \tau) +\ell_n (\widehat \tau) - \ell_\infty\widehat\tau)}  \\
&\leq  \abs{\max_{[\alpha,\beta]}h - \max_{[\alpha,\beta]}\ell_n} +\abs{\ell_n (\widehat \tau) - \ell_\infty\widehat\tau)} \leq \max_{[\alpha, \beta]} \abs{\ell_\infty- \ell_n} + \eta_n \leq 2\eta_n.
\end{align*}
Consequently $\sup_{\widehat\tau\in T_n}|\widehat\tau-\tau^\star|\leq\sqrt{8\beta^2\eta_n}\conv{n}{}0$, which concluded the proof.
\end{proof}

\subsubsection{Additional results}\label{subapp:additional}

We finish by proving the arguments we used in Remarks~\ref{rem:localization}, \ref{rem:sublevel} and the two asymptotic regimes in Section~\ref{subsec:UQ:methodology}.

\begin{proposition}[Dense bounded Lipschitz compacts]
\label{prop:GP:compacts}
Let $\mX=\overline D$, where $D\subset\R^d$ is a nonempty bounded Lipschitz domain, set $\mZ=\overline D\times\{0,1\}$.
For each $m\in \N$ define:
\begin{equation}
\label{eq:lipschitz:compacts}
\mK_m:=\{f\in\B:\norm{f}_\infty\leq m,\ \mathrm{Lip}_1(f)\leq m\},
\end{equation}
where $\mathrm{Lip}_1(f) = \sup_{x,y \in \mX} |f(x)-f(y)|/\norm{x-y}$. Then, $\mK_m$ is compact, convex and symmetric. Whenever $k\geq 1$, the increasing family $(\mK_m)_m$ is dense in $\mH_\kernel$ (hence in $\B$). 
\end{proposition}
\begin{proof}
The set $\mK_m$ are clearly convex and symmetric, they are compact by Arzel\`a--Ascoli argument using equicontinuity and boundedness of the family of functions $f\in \mK_m$. Under the standing $k\geq1$, RKHS smoothness assumption on the fixed extension neighborhood, Lemma~\ref{lem:RKHS:inclusion} gives $\RKHS\subset\operatorname{Lip}(\mZ)$, where Lipschitz regularity is understood separately in the two spatial blocks. Indeed, for any $f\in \mH_\kernel$ the bounded first derivatives of each extension give $\mathrm{Lip}_1(f)\leq\sqrt d\,a\norm{f}_\RKHS$ and $\norm{f}_{\infty}\leq a \norm{f}_{\RKHS}$, hence $f$ belongs to some $\mK_m$ for some $m$ large enough. 
\end{proof}

\begin{lemma}[Almost everywhere inferior continuity]
\label{lem:a.e.:inf:cont}
Let $\mK_0$ be a compact subset of $\mC(\mX)$, and $\Phi$ a real function on $\mC(\mX)$. Then, the condition 
\begin{equation}
\label{eq:inf:cont}
\Phi^{-1}((-\infty,\delta)]\subset\overline{\Phi^{-1}(-\infty, \delta)}^{\,\mK_0},
\end{equation}
might fail for at most countably many $\delta$.
\end{lemma}
\begin{proof}[Proof Lemma~\ref{lem:a.e.:inf:cont}]
Because $\mK_0$ is compact, there exists is a countable basis $\acc{U_m}_{m\in \N}$ that generates its neighborhoods. Assume that \eqref{eq:inf:cont} does not hold, it means that there exist a function $f$ such that $\Phi(f)=\delta$ and a neighborhood $V$ of $f$ in $\mC(\mX)$ such that $\inf_V \Phi = \delta$. It comes that 
$\delta \in \acc{\inf_{U_m} \Phi \;:\; m \in \N}$, which concludes the proof.  
\end{proof}

\begin{lemma}[Large- and small-noise limits of the constrained posterior]
\label{lem:constrained-posterior-noise-limits}
Fix $(\bz,\by)\in\mZ^n\times\R^n$. Let $W\sim (0, K)$, $\B:= \supp \mL(W)$, and $\mathfrak{F}$ be a constraint set such that $\Prob\pat{W \in \mathfrak{F}}>0$. Recall the prior and the posterior distributions defined in Section~\ref{subsec:UQ:methodology}:
\[
\Pi_{\mathfrak{F}}
:= 
\mL\bigl(W(\cdot)\mid W\in\mathfrak{F}\bigr), \qquad
\widehat{\Pi}_{\mathfrak{F}} := \mL\bigl(W(\cdot)\mid W(\bz)+\bepsilon=\by,\, W\in\mathfrak{F}\bigr),
\]
where $\bepsilon \sim \mN(0, \tau \bI_n)$ is independent of $W$. Define
\[
S:=\operatorname{supp}\mL\bigl(W(\bz)\mid W\in\mathfrak{F}\bigr),
\qquad
S^\star:=\underset{\bw\in S}{\argmin} \sum_{i=1}^n (w_i - y_i)^2.
\]
Then the following statements hold.
\begin{enumerate}
\item As $\tau\to\infty$, the posterior converges to the constrained
prior in total variation.
% \[
% \widehat{\Pi}_{\mathfrak{F}}
% \;\conv{\tau \to \infty}{\norm{\cdot}_{\mathrm{TV}}} \; \Pi_{\mathfrak{F}}.
% \]
\item As $\tau\to0^+$, the posterior concentrates on trajectories
whose values at the training inputs approach the set $S^\star$ of best
admissible fits. More precisely, for every open neighborhood $O$ of
$S^\star$ in $\R^n$,
\[
\widehat{\Pi}_{\mathfrak{F}} \bigl(\{f \in \B \;:\; f(\bz)\in O\}\bigr)\conv{\tau \to 0^+}{} 1.
\]
\end{enumerate}
\end{lemma}

\begin{proof}
Write $\nu:=\mL(W(\bz)\mid W\in\mathfrak{F})$. By independence of the Gaussian noise and Bayes' formula,
\[
\frac{\rmd\widehat{\Pi}_{\mathfrak{F}}}
     {\rmd\Pi_{\mathfrak{F}}}(f)
=
\frac{\exp\pat{-\|f(\bz)-\by\|_2^2/(2\tau)}}{\int_{\R^n}\exp\pat{-\|\bw-\by\|_2^2/(2\tau)}\, \rmd \nu(\bw)}.
\]
For $f(\bz) \neq \by$, as $\tau\to\infty$, the numerator is bounded by one and converges pointwise to one. Dominated convergence gives the convergence of the denominator to one. The normalized density therefore also converges to one in $L^1(\Pi_{\mathfrak{F}})$, proving the first assertion.

For the second assertion, $S^\star$ is well defined since $S$ is nonempty and closed, and the function $\bw \mapsto \norm{\bw - \by}^2_2$ is continuous and coercive. Set $r: = \min_{\bw\in S}\norm{\bw-\by}^2_2$. Let $O$ be an open neighborhood of $S^\star$. If $S\subseteq O$, the posterior probability in the statement equals one for every $\tau>0$. Otherwise, set $a:={\min_{\bw\in S\setminus O}\norm{\bw-\by}^2_2- r} >0$.
The set $B:=\{\bw \;:\; \norm{\bw-\by}^2_2 <r+a/2\}$ is open and contains $S^\star$ therefore $\nu(B)>0$ by definition of the support. It follows that
\begin{align*}
\widehat{\Pi}_{\mathfrak{F}}\bigl(\{f \;:\; f(\bz)\notin O\}\bigr)
&=
\frac{\int_{S\setminus O}
\exp\pat{-\|\bw-\by\|_2^2/(2\tau)}\,\rmd \nu(\bw)}{\int_{\R^n}\exp\pat{-\|\bw-\by\|_2^2/(2\tau)}\, \rmd \nu(\bw)}\\
&\leq 
\frac{\exp\pat{-(r+a)/(2\tau)}\nu(S\setminus 0)}{\exp\pat{-(r+a/2)/(2\tau)} \nu(B)}\\
&\leq
\frac{\exp\pat{-a/(4\tau)}}{\nu(B)} \;\conv{\tau \to 0^+}{} \; 0.
\end{align*}
This proves the claimed concentration.
\end{proof}

\section{Uncertainty Quantification with Reflected Hamiltonian Monte-Carlo}\label{app:sampling_posterior}

\def\levelset {\mathscr{L}_\delta}

The estimation of the noise variance parameter in the constrained framework (Section \ref{subsec:UQ:methodology}) allows us to derive interpretable credible intervals by drawing from the posterior distribution $\cGP$.
These intervals are meant to cover the optimal regression functions under fairness constraints $f^*_{\delta}:=\argmin_{f \in \solset} \E\cro{\pat{Y-f(Z)}^2}$.
However, exploring the full finite-dimensional posterior under fairness constraints is challenging, notably due to its multimodality. Instead, we present a method for sampling from the posterior $\pat{\cGP(\bt),\cGP(\bz)}$ locally around a mode $\bw^\star_\bt \in \modSol$ defined in~\eqref{eq:mod:set}. Here, \emph{locally} must be understood as the connected component of the support of $\pat{\cGP(\bt),\cGP(\bz)}$ containing $\bw^\star_\bt$ and enclosed by high potential barriers induced by the log-likelihood. Strategies to overcome these restrictions are discussed below.

First, Equation \eqref{eq:kernel_disintegration} suggests that one can readily generate a sample from $\pat{\cGP(\bt),\cGP(\bz)}$ from samples $(\bw_k)_k$ drawn from $\cGP(\bz)$ by independently sampling the conditional Gaussian distribution $(W(\bt) \mid W(\bz) = \bw_k)$ for each $\bw_k$. Note also that all conditional distributions share the same covariance matrix, making this step computationally inexpensive.

Equation \eqref{eq:density:RdP:T:X} shows that $\cGP(\bz)$ is a multivariate Gaussian distribution restricted to the sublevel set $\levelset := \Psi_n^{-1}([0,\delta]) \subset \R^n$, where $\Psi_n$ is defined in~\eqref{eq:Psi}.
The sublevel set $\levelset$ is non-convex and becomes increasingly thin as $\delta$ decreases, which rules out rejection-based methods. 
When $\disc$ is the MMD distance, the gradient $\nabla \disc$ is accessible at low computational cost. A Reflected Hamiltonian Monte Carlo (RHMC) algorithm is therefore particularly well-suited for a local exploration of the mode.

RHMC \citep{MohaselAfshar2015ReflectionRefraction,Chalkis2023TruncatedLogconcave} is an extension of Hamiltonian Monte Carlo \citep{Duane1987HybridMonte,Neal2011MCMCUsing} in which trajectories are reflected at the boundary of the support. 
Because the gradient of the MMD distance is smooth outside the set $\equalizvect$ of outcome realizations $\wbw \in \R^n$ yielding equal empirical measures $\emP{\bw^0}$ and $\emP{\bw^1}$, the boundary of $\levelset$ is smooth whenever $\delta > 0$, and the reflected Hamiltonian dynamics is shown in \citet{Chalkis2023TruncatedLogconcave} to preserve volume.
Moreover, since every proposal remains within the feasible region, the Metropolis acceptance probability is theoretically equal to one.

\noindent\paragraph{Simulation with MMD discrepancy.}

\begin{figure}[htbp]
	\centering
	
	\begin{subfigure}{0.45\textwidth}
		\centering
		\includegraphics[width=\textwidth]{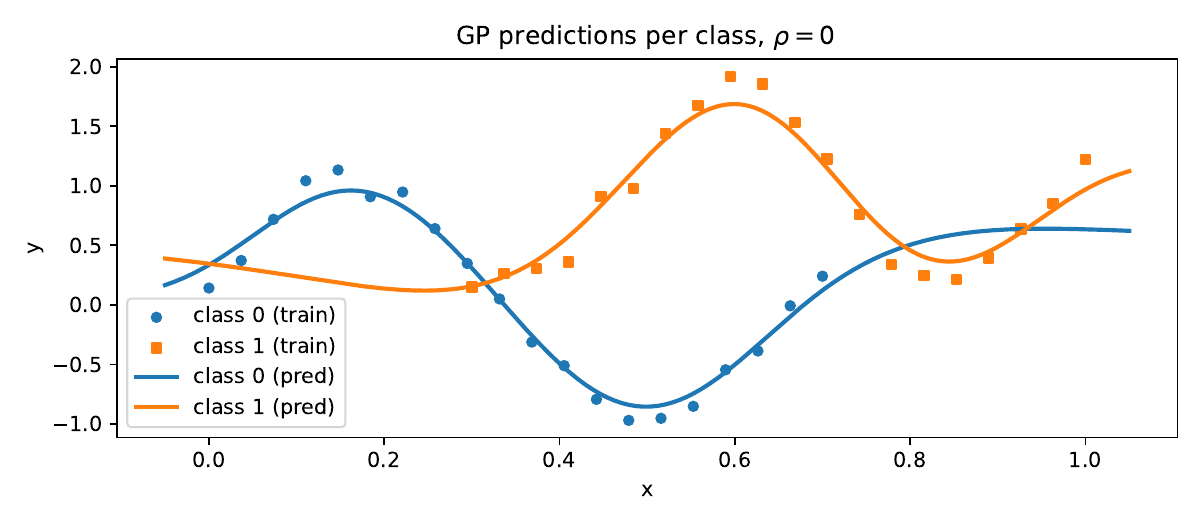}
		\caption{}
		\label{fig:image1}
	\end{subfigure}
	%\hfill
	\begin{subfigure}{0.45\textwidth}
		\centering
		\includegraphics[width=\textwidth]{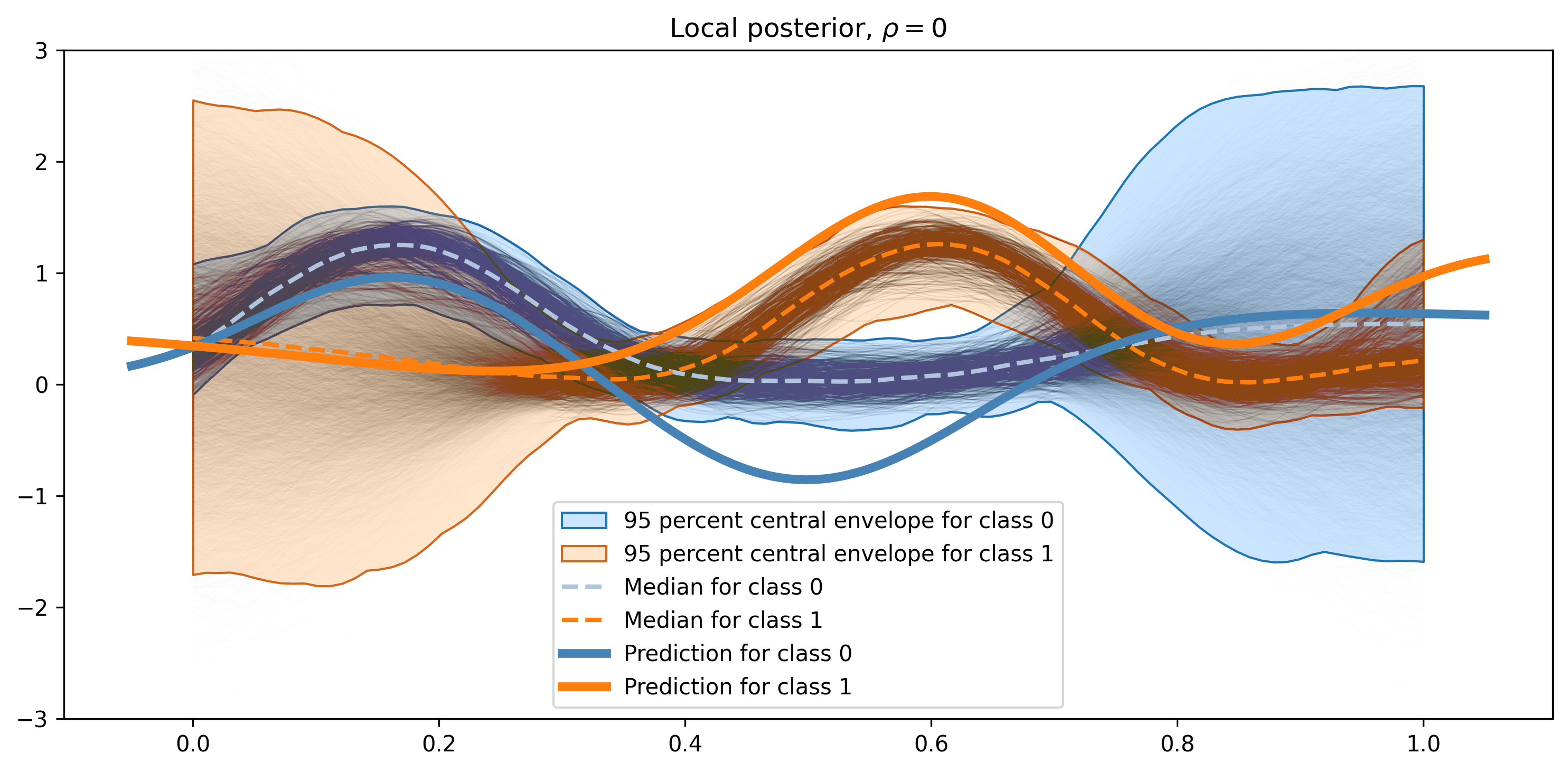}
		\caption{}
		\label{fig:image2}
	\end{subfigure}
	
	\vspace{0.3cm}
	
	\begin{subfigure}{0.45\textwidth}
		\centering
		\includegraphics[width=\textwidth]{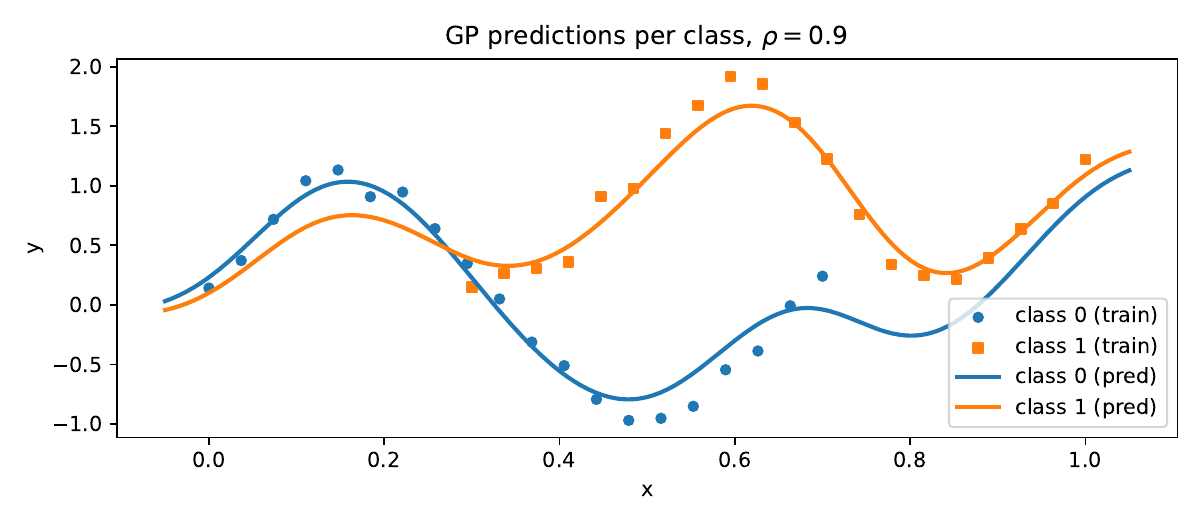}
		\caption{}
		\label{fig:image3}
	\end{subfigure}
	%\hfill
	\begin{subfigure}{0.45\textwidth}
		\centering
		\includegraphics[width=\textwidth]{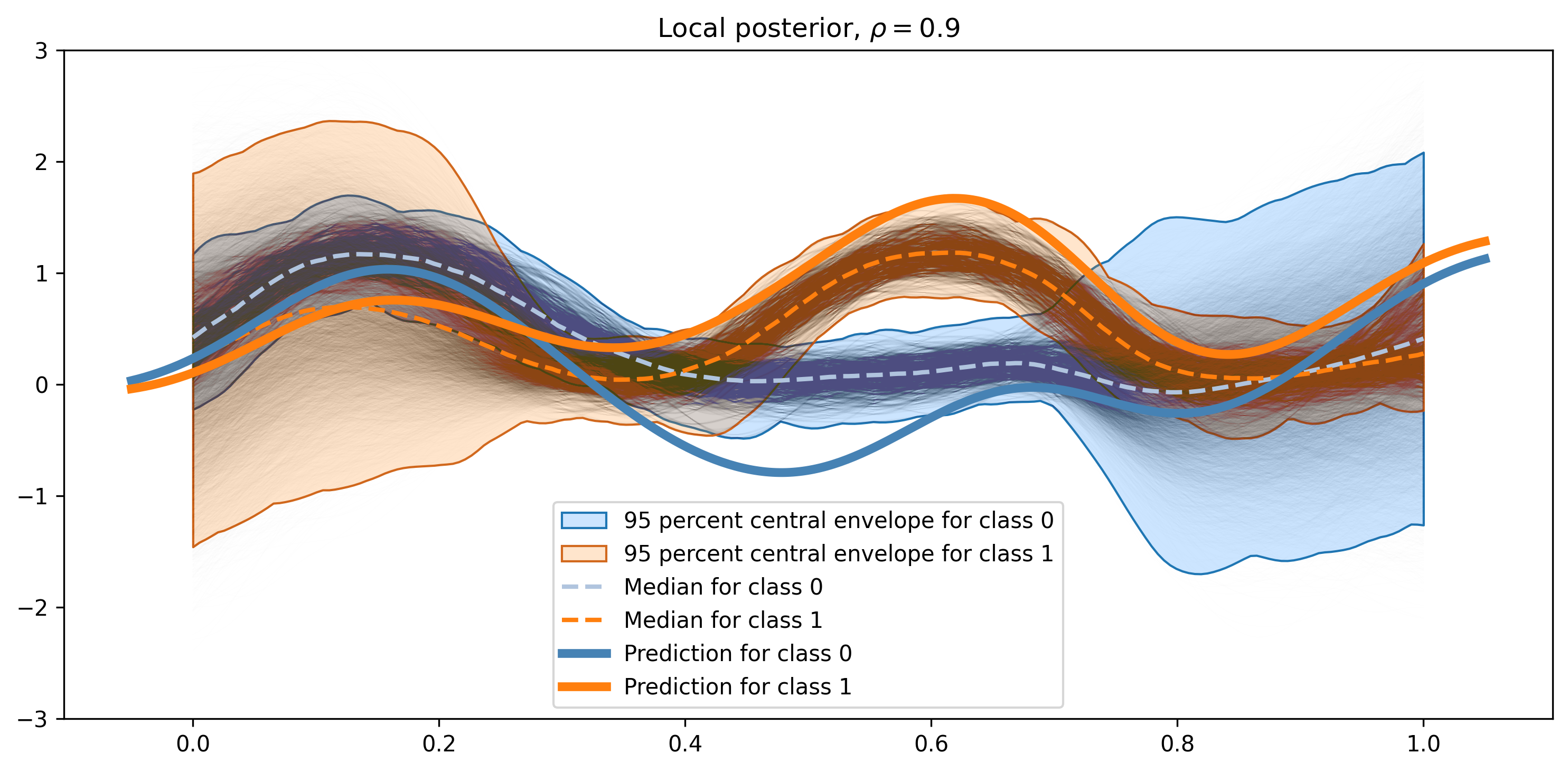}
		\caption{}
		\label{fig:image4}
	\end{subfigure}
	
	\vspace{0.3cm}
	
	\begin{subfigure}{0.45\textwidth}
		\centering
		\includegraphics[width=\textwidth]{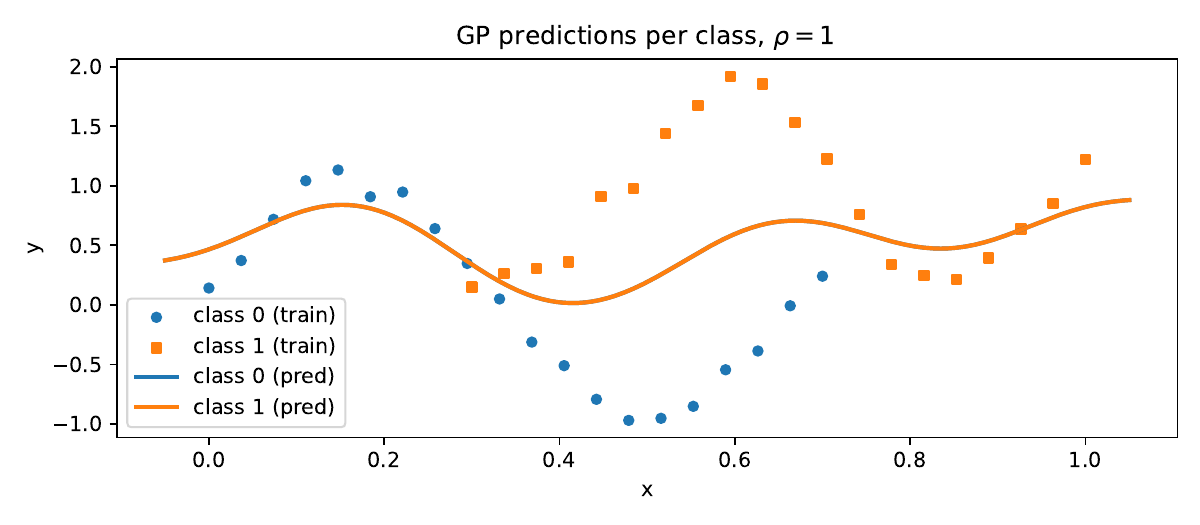}
		\caption{}
		\label{fig:image5}
	\end{subfigure}
	%\hfill
	\begin{subfigure}{0.45\textwidth}
		\centering
		\includegraphics[width=\textwidth]{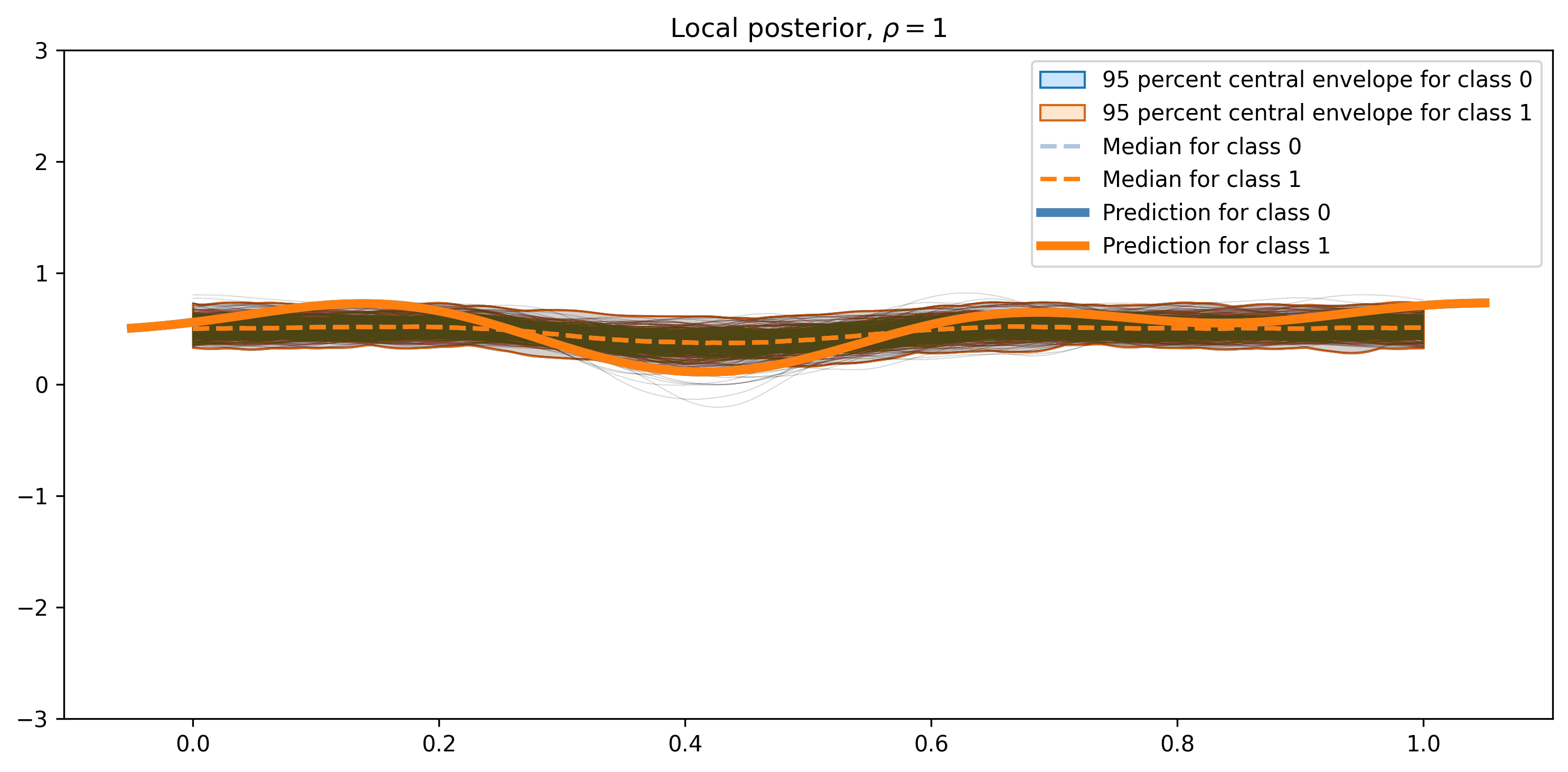}
		\caption{}
		\label{fig:image6}
	\end{subfigure}
	
	\caption{On the left column, the training points for each classes and their unconstrained predictions for $\rho = 0$ (\ref{fig:image1}), $\rho = 0.9$ (\ref{fig:image3}) and $\rho = 1$ (\ref{fig:image5}).
	On the right, the associated local posterior simulation for $\delta = 10^{-4}$.}
	\label{fig:comparaison}
\end{figure}

We perform a simulation using a synthetic one-dimensional toy model, in which the predictors follow a uniform distribution on $[0, 0.7]$ for class 0 and a uniform distribution on $[0.3, 1]$ for class 1. The response (conditional expectation of $Y$ given $X,S$) is defined as $y^0 = \sin(3\pi x^0) + \epsilon$ and $y^1 = 1 + 0.8 \cos(4\pi (x^1 - 0.1)) + \epsilon$ where $\epsilon \sim \mN(0, 0.08^2)$ represents the observation noise. To illustrate the impact of disparate treatment, we run the simulation with three different correlation parameters: $\rho = 0$ (Figure \ref{fig:image1}), $\rho = 0.9$ (Figure \ref{fig:image3}), and $\rho = 1$ (Figure  \ref{fig:image5}).

We proceed as follows.
First, we perform $m$ optimization steps on the grid $\lambda_1, \ldots, \lambda_m$ using the MMD discrepancy to identify the modes at different levels of $\delta$, as discussed previously.
We then impose a lower bound of $10^{-4}$ on $\delta$ and select the minimization point with the highest likelihood among those satisfying this threshold, provided such a point exists. Otherwise, we select the point with the smallest discrepancy.
This lower bound is introduced because simulating trajectories over very narrow domains can be extremely inefficient.

Next, we perform a 200-iteration burn-in with adaptive step size, starting from the selected point, %, as described in the previous section. We retain the last 100 step sizes as candidate values for the subsequent simulation.
and finally, we draw a sample of size 500 from $\cGP(\bz)$ and use it to generate a sample of $\pat{\cGP(\bt),\cGP(\bz)}$, as explained earlier.
Figures \ref{fig:image2}, \ref{fig:image4}, and \ref{fig:image6} show the median trajectories and their corresponding 95 percent central envelopes.
We observe that the median trajectories deviate from the unconstrained prediction in order to satisfy the equalizing constraint. When disparate treatment is entirely ruled out (Figures \ref{fig:image5} and \ref{fig:image6}), the model loses expressivity and is reduced to almost constant functions.
Also note that the large confidence bands at the boundaries in Figures \ref{fig:image2} and \ref{fig:image4} are due to the lack of samples of $x$ under $s=0$ or $s=1$ in these regions.

\begin{remark}
One may wonder why we only run the simulation on a toy model rather than on a real-world dataset. The reason is that, somewhat surprisingly, our algorithm fails to achieve a satisfactory acceptance rate in the latter setting. In particular, we observe substantial energy drops during random reflections steps, possibly due to the complex geometry of the domain. This prevents us from obtaining reliable results within a reasonable computational time, despite using exactly the same integrator as in \citet{MohaselAfshar2015ReflectionRefraction} and \citet{Chalkis2023TruncatedLogconcave}. We believe that investigating the underlying causes of this issue is beyond the scope of the present paper.

We also note that we do not perform sampling under the Sinkhorn divergence, as evaluating it at every step of the sampling trajectory would incur a prohibitive computational cost.
\end{remark}

\begin{figure}[t]
	\centering
	\includegraphics[width=\linewidth]{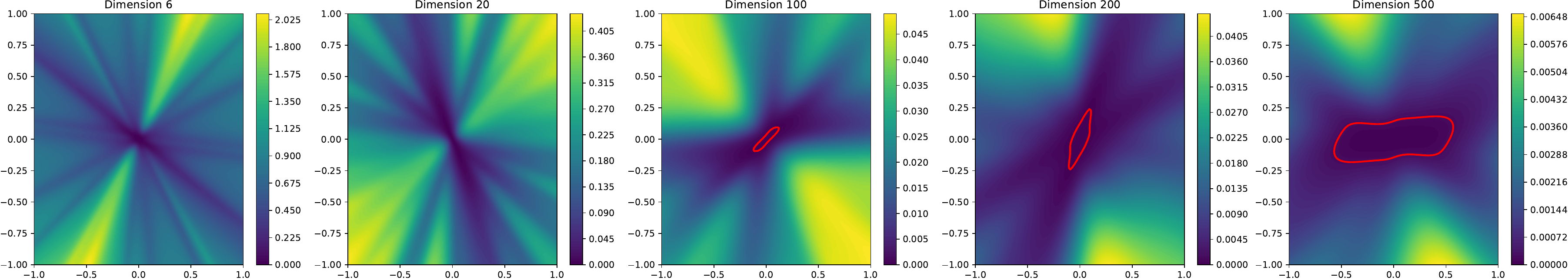}

	\caption{MMD between $\emP{\bw^0}$ and $\emP{\bw^1}$ evaluated on a two-dimensional grid centered at $v = (1, \ldots, 1)$ and spanned by two orthonormal random vectors orthogonal to $v$. The experiments are performed in dimensions $n = 6$, 20, 100, 200 and 500 with $n_0 + n_1 = n$ and $n_0 = n_1$. The red contour delineates the region where the MMD is smaller than 0.0002. While the section is barely visible in dimension 6 and 20, its diameter becomes substantial in dimension 500.}
	\label{fig:almost_equalizing_volume}
\end{figure}

\noindent\paragraph{Discussion.}
%According to Lemma \ref{lem:equiv:dist2} and Remark \ref{rk:equaliz:cup:vec}, the structure of $\equalizvect$ is well understood, leading to an exact sampling procedure for the posterior distribution conditioned on this set. However, empirical evidence suggests that the region of outcome realizations yielding nearly identical empirical measures grows with the dimension (see Figure \ref{fig:almost_equalizing_volume}).
%The exact procedure then becomes increasingly inaccurate in high dimensions, thereby motivating the more general approach used in this work.
A potential limitation of the method is that small values of $\delta$ may result in very thin domains, thereby restricting its practical applicability.
However, empirical evidence suggests that the region of outcome realizations yielding nearly identical empirical measures grows with the dimension (see Figure \ref{fig:almost_equalizing_volume}). This suggests that domain thickness is not the main bottleneck to the applicability of the method.

Because of the non-convexity of the constraint, the restricted distribution $\pat{\cGP(\bt),\cGP(\bz)}$ may be multimodal and RHMC chain can remain trapped for a very long time within regions enclosed by high potential barriers.
A natural way to alleviate this limitation is to run several chains in parallel, each initialized near a different mode. Secondary modes can be identified by solving the optimization problem \eqref{eq:prob:lambda} from multiple initializations. However, owing to the complex geometry of $\levelset$, estimating the relative probability mass explored by each chain remains a challenging problem.
Methods such as Sequential Monte Carlo are known to perform well on highly constrained problems and may provide more effective exploration of the posterior. We leave the investigation of such approach for future works. 

\section{Additional Figures}\label{app:figures}
Here we gather the results obtained for the Sinkhorn divergence, they are pretty comparable with those obtained with MMD in Section~\ref{sec:Numeric}.

\begin{figure}[ht]
\centering
\includegraphics[width=\textwidth]{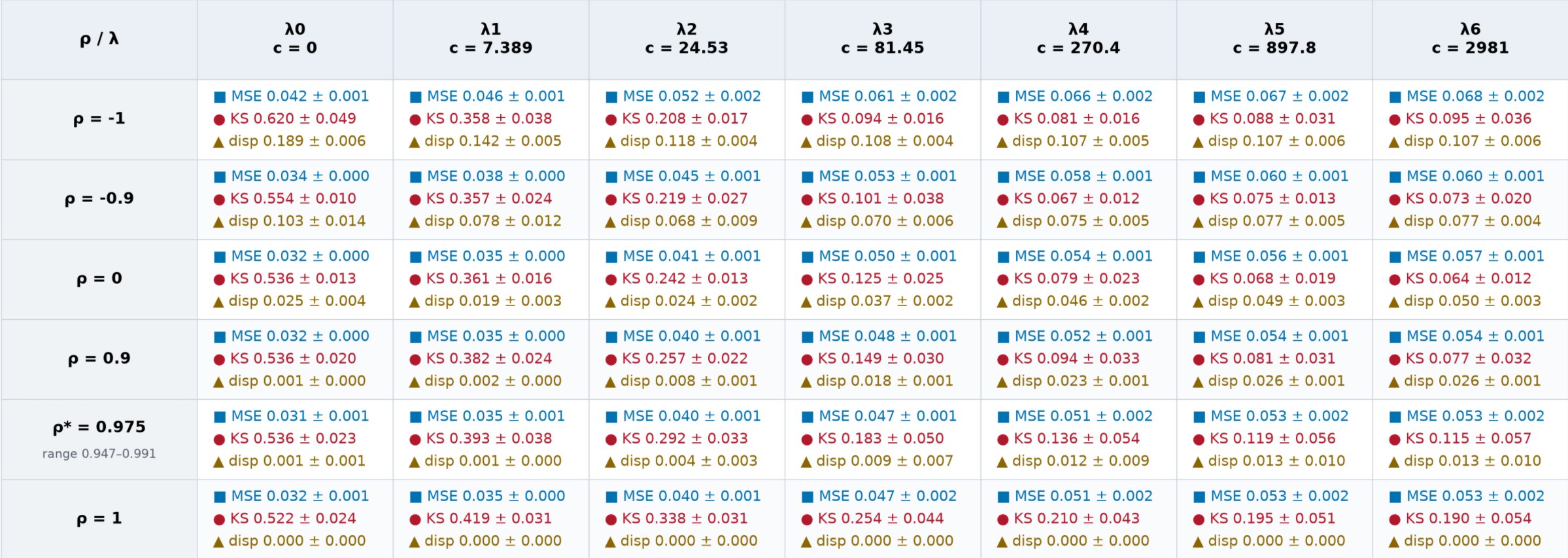}

\caption{(CRIME). Averaged $\MSE$, $\KS$, and $\disp$ plus standard deviation for the Sinkhorn-penalized MAP predictor on crossed values of $\rho$ and $\lambda_j$.  The columns correspond to $c_0=0$ and $c_j=\exp(t_j)$ for $t_j \in [2,8]_6$.}
\label{fig:CRIME:sink}
\end{figure}

\begin{figure}[ht]
\centering
\includegraphics[width=\textwidth]{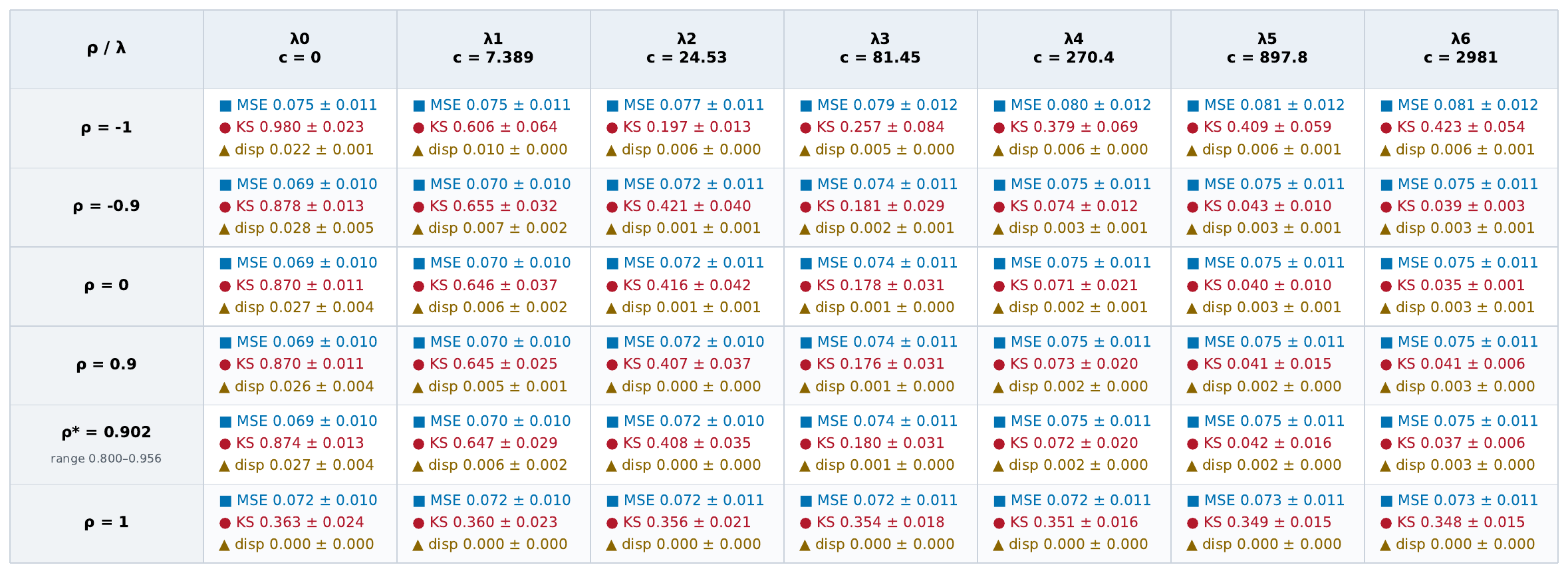}

\caption{(LAW). Averaged $\MSE$, $\KS$, and $\disp$ plus standard deviation for the Sinkhorn-penalized MAP predictor on crossed values of $\rho$ and $\lambda_j$.  The columns correspond to $c_0=0$ and $c_j=\exp(t_j)$ for $t_j \in [2,8]_6$.}
\label{fig:LAW:sink}
\end{figure}

\begin{figure}[ht]
\centering
\includegraphics[width=\textwidth]{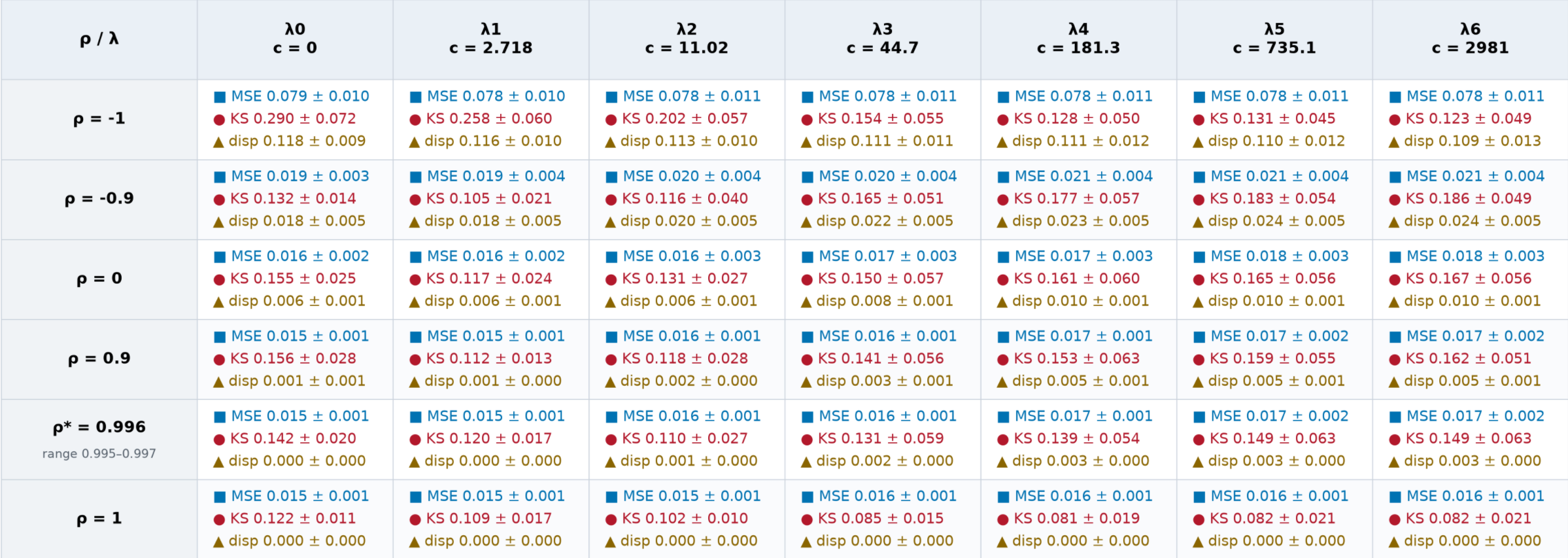}

\caption{(STUD). Averaged $\MSE$, $\KS$, and $\disp$ plus standard deviation for the Sinkhorn-penalized MAP predictor on crossed values of $\rho$ and $\lambda_j$.  The columns correspond to $c_0=0$ and $c_j=\exp(t_j)$ for $t_j \in [2,8]_6$.}
\label{fig:STUD:sink}
\end{figure}

\begin{figure}[ht]
\centering
\includegraphics[width=\textwidth]{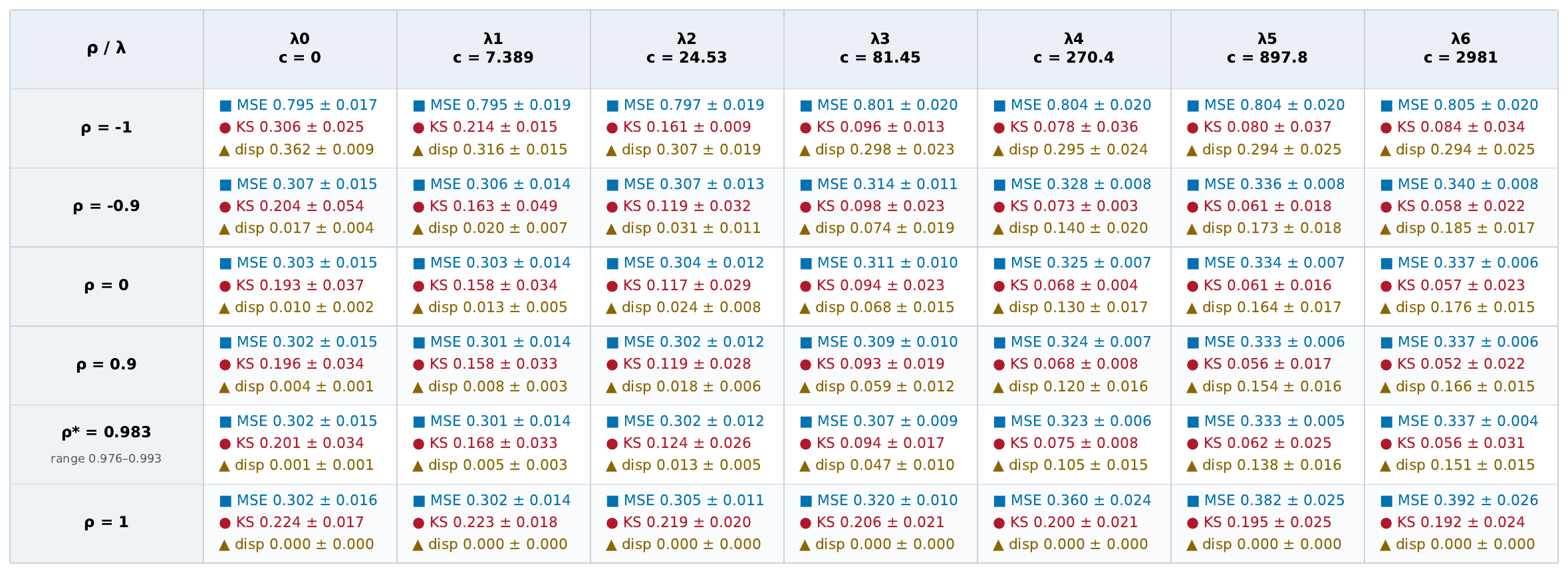}

\caption{(COMPAS). Averaged $\MSE$, $\KS$, and $\disp$ plus standard deviation for the Sinkhorn-penalized MAP predictor on crossed values of $\rho$ and $\lambda_j$.  The columns correspond to $c_0=0$ and $c_j=\exp(t_j)$ for $t_j \in [2,8]_6$.}
\label{fig:COMPAS:sink}
\end{figure}

\bibliography{mabib}

\end{document}